\documentclass[journal]{IEEEtran}
\IEEEoverridecommandlockouts
\usepackage[T1]{fontenc}
\usepackage{cite}
\usepackage{amsmath,amssymb,amsfonts,amsthm}
\usepackage{algorithm}
\usepackage{algorithmic}
\usepackage{float}
\usepackage{graphicx}
\usepackage{url}
\usepackage{booktabs}
\usepackage{textcomp}
\usepackage{xcolor}
\usepackage{colortbl}
\usepackage{soul}
\sethlcolor{yellow}
\soulregister\ref7
\soulregister\eqref7
\soulregister\cite7
\usepackage{tikz}
\usetikzlibrary{arrows.meta,calc,backgrounds}
\usepackage{threeparttable}
\usepackage{capt-of}
\usepackage{booktabs}
\usepackage{threeparttable}
\usepackage[table]{xcolor}
\usepackage{tcolorbox}
\usepackage{multirow}
\tcbuselibrary{breakable}

\definecolor{cameofill}{HTML}{F2EFFB}
\definecolor{cameoframe}{HTML}{DED8F0}
\definecolor{cameoblue}{HTML}{005BB5}
\definecolor{cameotint}{HTML}{EDF5FF}
\definecolor{cameogreen}{HTML}{357A4D}
\definecolor{cameored}{HTML}{B94A48}
\definecolor{cameopurple}{HTML}{7955A3}
\definecolor{palegreen}{HTML}{EAF5EC}
\definecolor{palered}{HTML}{FCEBEC}
\definecolor{palepurple}{HTML}{F2EFFB}

\newtcolorbox[
  use counter=algorithm,
  list inside=loa,
  list type=algorithm
]{cameoalgorithm}[2]{%
  breakable,
  colback=cameofill,
  colbacktitle=cameofill,
  colframe=cameoframe,
  coltitle=black,
  boxrule=0.45pt,
  titlerule=0.3pt,
  arc=2mm,
  boxsep=0pt,
  left=6pt, right=6pt,
  top=5pt, bottom=5pt,
  toptitle=4pt, bottomtitle=4pt,
  title={\textbf{Algorithm~\thetcbcounter.} #1},
  label={#2},
  list text={#1}
}

\newtheorem{lemma}{Lemma}
\newtheorem{remark}{Remark}
\newtheorem{theorem}{Theorem}

\renewenvironment{remark}
{\refstepcounter{remark}\par\noindent\textbf{Remark~\theremark.}\ \itshape}
{\par}

\def\BibTeX{{\rm B\kern-.05em{\sc i\kern-.025em b}\kern-.08em
    T\kern-.1667em\lower.7ex\hbox{E}\kern-.125emX}}

\tcolorboxenvironment{remark}{
  breakable,
  colback=blue!2!white,
  colframe=blue!45!black,
  boxrule=0.5pt,
  arc=2pt
}

\usetikzlibrary{arrows.meta,calc}

\providecommand{\col}{\operatorname{col}}

\let\citep\cite

\begin{document}

\title{CAMEO: Context-Aware Multimodal End-to-End Optimal Control\\

}

\author{
Tianyu Zhou$^{1*}$, Zihao Liang$^{2*}$, Zehui Lu$^{3}$, Shunan Yin$^{1}$ and Shaoshuai Mou$^{1}$
\thanks{$^{1}$T. Zhou, S. Yin and S. Mou are with the School of Aeronautics and Astronautics, Purdue University, IN 47907, USA {\tt\small \{zhou1043, yin249, mous\}@purdue.edu}}
\thanks{$^{2}$Z. Liang is an independent researcher, West Lafayette, IN 47906, USA {\tt\small danlzh@outlook.com}}
\thanks{$^{3}$Z. Lu is an independent researcher, Fremont, CA 94538, USA {\tt\small zehuilu789@gmail.com}}
\thanks{\textsuperscript{*}Equal contribution.}
}

\IEEEaftertitletext{%
\noindent\begin{minipage}{\textwidth}
\centering
\includegraphics[width=\linewidth]{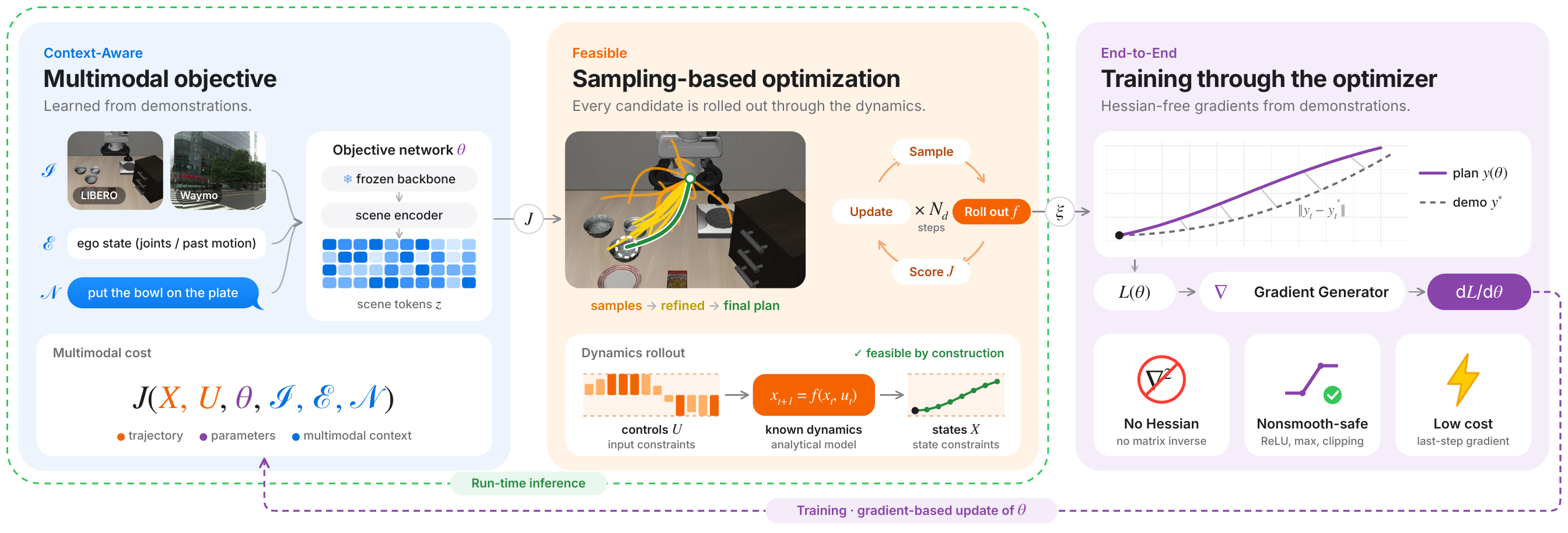}
\captionof{figure}{Overview of Context-Aware Multimodal End-to-End Optimal Control (CAMEO). A learned multimodal objective scores candidate trajectories (left). A sampling-based optimizer refines control sequences using model rollouts and objective evaluations (center). During training, the Gradient Generator computes the gradient of the demonstration loss with respect to the objective parameters without computing Hessians (right).}
\label{fig:cameo_overview}
\end{minipage}\par\medskip
}

\maketitle

\begin{abstract}

This paper proposes Context-Aware Multimodal End-to-End Optimal Control (CAMEO), a framework that learns task objective functions from demonstrations while embedding them within a model-based solver that rigidly preserves analytical system dynamics and explicit constraints. The learned objective evaluates trajectories conditioned on visual observations, task context, and system information.
Sampling-Based Optimization generates control sequences through model rollouts and objective evaluations, avoiding repeated differentiation of the multimodal objective during trajectory optimization. To train the objective end-to-end, we develop a Gradient Generator that efficiently computes analytical trajectory gradients without Hessian computations or a control-Hessian invertibility requirement. The proposed framework is validated on the LIBERO benchmark and the Waymo Open Dataset.
The run-time inference frequency is 27.6 Hz for manipulation and 221 Hz for autonomous driving. The experiments also demonstrate zero-shot adaptability to varying constraints and obstacle avoidance without retraining.

\end{abstract}

\section{Introduction}

A context-aware multimodal system integrates information from multiple modalities to generate actions based on the task and environment~\citep{black2024pi_0,kim2024openvla}. Context awareness enables the system to understand contextual information, such as language instructions, and use it to guide decision-making. 
The necessity of this capability can be illustrated by a household robot assisting humans with tasks such as sorting objects. The robot must understand which object to handle and where to place it, while adapting its actions to the object and surrounding scene. For example, objects with different physical properties may require different grasping forces, while nearby obstacles affect the motion needed to reach the destination. Such decisions depend on complementary inputs: camera images show the scene, a language instruction identifies the task, and joint measurements describe the robot configuration. Interpreting these inputs together connects the task requirements with the physical situation where the robot must act. As new observations become available during execution, the system must also be able to update its plan in real time. This motivates real-time decision-making that incorporates contextual information and multimodal observations into motion planning and action execution.

To make such context-aware decisions, policy learning methods learn a direct mapping from multimodal observations and contextual information to actions or trajectories, typically by imitating demonstrations.
Diffusion Policy~\citep{chi2025diffusion} uses
camera images and robot measurements to generate action sequences by
iteratively denoising an initial noise sequence. Vision-language-action
(VLA) models integrate visual observations and language instructions
with action generation. For example, $\pi_0$~\citep{black2024pi_0} and its
later variant $\pi_{0.5}$~\citep{black2025pi05} use flow matching to
generate continuous action sequences, while
OpenVLA-OFT~\citep{kim2025fine} predicts several future actions together
in a single forward pass. World action models such as
DreamZero~\citep{ye2026world} jointly predict future images and actions.
By encoding high-dimensional inputs and combining information across
modalities, deep neural networks allow these methods to learn complex
task behaviors from demonstrations without manually specifying a
control objective. However, policy learning methods generally do not
guarantee constraint compliance, and successful task completion does
not necessarily imply compliance with safety
constraints~\citep{romer2024diffusion,zhang2025vla}. 
These guarantees are
critical for physical systems: generated actions must remain within
actuator and motion limits, and their execution must satisfy specified
safety requirements. Violations can prevent the system from following
the intended motion or cause collisions and damage, even when the task
goal is reached. Reliable deployment therefore requires both effective
task behavior and constraint compliance throughout execution.

On the other hand, optimal control (OC) offers a model-based approach to motion generation, which requires explicit, analytical constraint formulation. Such methods typically guarantee constraint compliance if the solution converges, and the explicit formulation also provides good interpretability.
Model predictive control (MPC)~\citep{mayne2000constrained} and
control-limited differential dynamic programming
(DDP)~\citep{tassa2014control} optimize control sequences using system
models, while minimum-snap trajectory
optimization~\citep{mellinger2011minimum} and contact-implicit trajectory
optimization~\citep{posa2014direct} incorporate motion requirements and
physical interactions into trajectory generation. OC explicitly
includes dynamics equations and state and control constraints in the
optimization, allowing it to generate trajectories that follow the
modeled dynamics and satisfy the specified constraints. However,
conventional OC typically uses a manually designed analytical objective function. Expressing
task requirements from images, language instructions, and other
contextual information in these analytical objective functions can be
challenging~\citep{hewing2020learning,finn2016guided,ravichandar2020recent}.

Hybrid methods such as Pontryagin Differentiable Programming
(PDP)~\citep{jin2020pontryagin} and Safe PDP~\citep{jin2021safe} enable
end-to-end objective learning through the OC problem by differentiating
optimality conditions to compute trajectory gradients. Training
compares the trajectory produced by the OC solver with demonstrations,
so the objective is learned according to behavior generated under the
specified dynamics and constraints. Subsequent work extends this
approach to online parameter
updates~\citep{liang2024online,zhou2025safe}. However, extending such
learning to large multimodal objectives can be computationally expensive
and memory-intensive. Gradient-based trajectory optimization can require
repeated differentiation of the objective network. PDP-based training
additionally requires second-order derivatives of the Hamiltonian,
including mixed derivatives involving the objective parameters.
The standard PDP recursion also requires an invertible Hamiltonian
Hessian with respect to control inputs at each time step, which is not
guaranteed for a learned multimodal objective.

The discussion above highlights two connected challenges. The first is
to learn context-aware behavior from multimodal information while
generating trajectories that satisfy the system dynamics and prescribed
constraints. The second is to make both trajectory optimization and
end-to-end learning computationally practical for large multimodal
objectives. Repeated differentiation and second-order derivatives can
impose substantial computation and memory costs, while the
control-Hessian invertibility required by the standard PDP recursion
is not guaranteed for these learned objectives.

To address these challenges, we propose Context-Aware Multimodal
End-to-End Optimal Control (CAMEO), which learns a multimodal objective
from trajectory demonstrations while embedding them within a model-based solver that rigidly preserves analytical system dynamics and explicit constraints. The objective evaluates candidate trajectories
using visual observations, task context, and system information.
Sampling-Based Optimization (SBO) generates control sequences through
model rollouts and objective evaluations, avoiding repeated
differentiation of the multimodal network during trajectory
optimization. To train the objective end-to-end, we derive an analytical
trajectory gradient by differentiating the sampling-based updates efficiently,
without computing Hessians or requiring an invertible control Hessian.
For contact-involved manipulation tasks, a learned contact-aware head adds a joint-velocity
correction to the controller input, helping the robot follow the
planned motion when contact forces resist its movement.
The main contributions are:
\begin{enumerate}
    \item We incorporate a multimodal objective into an optimal control
    framework and train it end-to-end from trajectory demonstrations,
    retaining analytical dynamics and explicit constraints for feasible
    trajectory generation.

    \item We derive an analytical and efficient trajectory gradient formulation for
    end-to-end objective learning without Hessian computations or the
    control-Hessian invertibility assumption required by the standard
    PDP recursion.

    \item We demonstrate manipulation success rates comparable to
    well-known methods with fewer trainable parameters, lower
    inference time, and lower peak GPU memory usage. The run-time
    inference frequency is $27.6$~Hz for manipulation and $221$~Hz
    for autonomous driving.

    \item We experimentally demonstrate CAMEO's zero-shot adaptability to varying constraints, including tighter control limits and obstacle avoidance, without retraining the learned objective.
\end{enumerate}

Notations. Vectors and matrices are written in bold.
The symbols $\mathbb{R}^{n}$ and $\mathbb{R}^{m\times n}$
denote real vector and matrix spaces, respectively, and
$(\cdot)^{\top}$ denotes transpose.
The operator $\col\{\cdot\}$ stacks its arguments vertically,
and $\operatorname{diag}\{\cdot\}$ constructs a diagonal or
block-diagonal matrix.
The symbols $\boldsymbol{I}_n$ and $\boldsymbol{1}_n$ denote
the $n\times n$ identity matrix and the $n$-dimensional all-ones
vector, respectively.
The symbol $\boldsymbol{0}$ denotes a zero vector or matrix
of appropriate dimensions.
$\|\cdot\|_2$ denotes the
Euclidean norm.
Given an arbitrary finite set $\mathcal{A}$, $|\mathcal{A}|$ denotes its cardinality.
The operators $\odot$ and $\oslash$ denote elementwise
multiplication and division, respectively.
Vector inequalities are interpreted elementwise.
For scalar bounds $a\leq b$, clipping is defined by
$\operatorname{clip}_{[a,b]}(z) =\min\bigl(b,\max(a,z)\bigr)$.
For vector bounds, clipping is applied elementwise.
The operator $\operatorname{sign}(\cdot)$ denotes the sign function.
$\mathcal{N}(\boldsymbol{0},\boldsymbol{I}_n)$ denotes the
$n$-dimensional standard Gaussian distribution.

\section{Problem Formulation}\label{sec:problem}

Consider a parameterized OC problem
$\boldsymbol{\Sigma}(\boldsymbol{\theta})$ defined in~\eqref{eq:optiOC}, with learnable
objective parameter $\boldsymbol{\theta}\in\mathbb{R}^{p}$:
\begin{subequations}\label{eq:optiOC}
\begin{align}
\{\boldsymbol{X},\boldsymbol{U}\}
\in 
&\arg\min_{\boldsymbol{x}_{1:T},\,\boldsymbol{u}_{0:T-1}}
J(\boldsymbol{X},\boldsymbol{U},\boldsymbol{\theta},
  \mathcal{I},\mathcal{E},\mathcal{N}),
\label{eq:optiOC_objective}\\
\text{s.t.}\quad
&\boldsymbol{x}_{t+1}
=\boldsymbol{f}(\boldsymbol{x}_t,\boldsymbol{u}_t),
\quad \boldsymbol{x}_0 \text{ given},
\label{eq:optiOC_dynamics}\\
&\boldsymbol{g}_t(\boldsymbol{x}_t,\boldsymbol{u}_t)
\leq\boldsymbol{0}, \ \forall t=0,\ldots,T-1,
\label{eq:optiOC_constraints}\\
&\boldsymbol{g}_T(\boldsymbol{x}_T)
\leq\boldsymbol{0}.
\label{eq:optiOC_terminal_constraints}
\end{align}
\end{subequations}
Let $\boldsymbol{x}_t\in\mathbb{R}^{n}$ and
$\boldsymbol{u}_t\in\mathbb{R}^{m}$ denote the system state
and control input at time $t$, respectively. For an arbitrary
$\boldsymbol{\theta}$, solving~\eqref{eq:optiOC} gives
the optimal states $\boldsymbol{x}_t(\boldsymbol{\theta})$
and optimal controls $\boldsymbol{u}_t(\boldsymbol{\theta})$,
which form an optimal trajectory
\[
\begin{aligned}
\boldsymbol{X}
&\triangleq
\operatorname{col}\{\boldsymbol{x}_0(\boldsymbol{\theta}),
\ldots,\boldsymbol{x}_T(\boldsymbol{\theta})\},\\
\boldsymbol{U}
&\triangleq
\operatorname{col}\{\boldsymbol{u}_0(\boldsymbol{\theta}),
\ldots,\boldsymbol{u}_{T-1}(\boldsymbol{\theta})\},
\end{aligned}
\]
where $T$ is the planning horizon, and
$\boldsymbol{x}_0(\boldsymbol{\theta}) \equiv \boldsymbol{x}_0$.

The scalar objective function $J$ evaluates state and control
trajectories conditioned on camera images
$\mathcal{I}\in\mathbb{R}^{N_c\times C\times H\times W}$,
an ego-information vector $\mathcal{E}\in\mathbb{R}^{d_E}$,
and a context input vector $\mathcal{N}\in\mathbb{R}^{d_N}$.
Here, $N_c$, $C$, $H$, and $W$ denote the number of cameras,
image channels, image height, and image width, respectively.


The function
$\boldsymbol{f}:\mathbb{R}^{n}\times\mathbb{R}^{m}
\rightarrow\mathbb{R}^{n}$ describes the system dynamics.
The functions
$\boldsymbol{g}_t:\mathbb{R}^{n}\times\mathbb{R}^{m}
\rightarrow\mathbb{R}^{q_t}$ and
$\boldsymbol{g}_T:\mathbb{R}^{n}\rightarrow\mathbb{R}^{q_T}$
define the stage and terminal inequality constraints,
respectively, where $q_t$ and $q_T$ are the numbers of
these constraints.
The stage constraints \eqref{eq:optiOC_constraints} and terminal constraints \eqref{eq:optiOC_terminal_constraints} enforce
$\boldsymbol{x}_t\in\mathcal{X}$ and
$\boldsymbol{u}_t\in\mathcal{U}$, where
$\mathcal{X}\subseteq\mathbb{R}^{n}$ and
$\mathcal{U}\subseteq\mathbb{R}^{m}$ are the admissible
state and control sets.

With the initial state $\boldsymbol{x}_0$ and multimodal inputs $\mathcal{I},\mathcal{E},\mathcal{N}$ fixed,
$\boldsymbol{X}$ is dependent on $\boldsymbol{U}$ by solving \eqref{eq:optiOC} with dynamics constraint \eqref{eq:optiOC_dynamics}: $\boldsymbol{x}_{t+1}
=\boldsymbol{f}(\boldsymbol{x}_t,\boldsymbol{u}_t)$. We therefore use the shorthand
\[
J(\boldsymbol{\theta},\boldsymbol{U})
\triangleq
J(\boldsymbol{X},\boldsymbol{U},\boldsymbol{\theta},
  \mathcal{I},\mathcal{E},\mathcal{N}).
\]
Define the OC trajectory as
\[
\boldsymbol{\xi}(\boldsymbol{\theta})
\triangleq
\operatorname{col}\{\boldsymbol{X},\boldsymbol{U}\}
\in\mathbb{R}^{(T+1)n+Tm}.
\]
Let $\boldsymbol{h}:\mathbb{R}^{n}\rightarrow\mathbb{R}^{o}$
denote the system output function. The corresponding system outputs are
\[
\boldsymbol{y}_t(\boldsymbol{\theta})
=\boldsymbol{h}\bigl(\boldsymbol{x}_t(\boldsymbol{\theta})\bigr)
\in\mathbb{R}^{o},
\qquad t=0,\ldots,T.
\]

The demonstration dataset
\begin{equation}\label{eq:training_set}
\mathcal{D}
=
\left\{
\left(
\mathcal{I}^{(s)},
\mathcal{E}^{(s)},
\mathcal{N}^{(s)},
\boldsymbol{x}_0^{(s)},
\boldsymbol{y}_{1:T}^{*(s)}
\right)
\right\}_{s=1}^{S}
\end{equation}
includes $S$ scenes. Each scene includes images, ego information, context information, the initial state, and demonstration output
\[
\boldsymbol{y}_{1:T}^{*(s)}
\triangleq
\operatorname{col}\bigl(
\boldsymbol{y}_1^{*(s)},\ldots,\boldsymbol{y}_T^{*(s)}\bigr)
\in\mathbb{R}^{To},
\]
where 
$\boldsymbol{y}_t^{*(s)}\in\mathbb{R}^{o}$ denotes the demonstration output at time $t$.
Let $\boldsymbol{y}_t^{(s)}(\boldsymbol{\theta})$ denote
the outputs obtained from OC~\eqref{eq:optiOC} using the parameter $\boldsymbol{\theta}$, and the
inputs and initial state from scene $s$. At scene $s$, the discrepancy
between the demonstration $\boldsymbol{y}_t^{*(s)}$ and the output $\boldsymbol{y}_t^{(s)}(\boldsymbol{\theta})$ from OC is defined by
\begin{equation}\label{eq:loss}
\ell^{(s)}(\boldsymbol{\theta})
\triangleq
\frac{1}{T}\sum_{t=1}^{T}
\left\|
\boldsymbol{y}_t^{(s)}(\boldsymbol{\theta})
-\boldsymbol{y}_t^{*(s)}
\right\|_2^2.
\end{equation}
Given the OC system~\eqref{eq:optiOC} and training dataset
$\mathcal{D}$, the problem of interest is to tune the objective parameter
$\boldsymbol{\theta}$ such that the discrepancy between
$\boldsymbol{y}_{0:T}(\boldsymbol{\theta})$ from the OC system and demonstrated trajectories is minimized:

\begin{equation}\label{eq:learning_problem}
\begin{aligned}
\min_{\boldsymbol{\theta}}\quad
& L(\boldsymbol{\theta})
\triangleq
\frac{1}{S}\sum_{s=1}^{S}
\ell^{(s)}(\boldsymbol{\theta})\\
\text{s.t.}\quad
& \boldsymbol{y}_t^{(s)}(\boldsymbol{\theta})
\text{ is obtained from OC \eqref{eq:optiOC}}.\\
\end{aligned}
\end{equation}

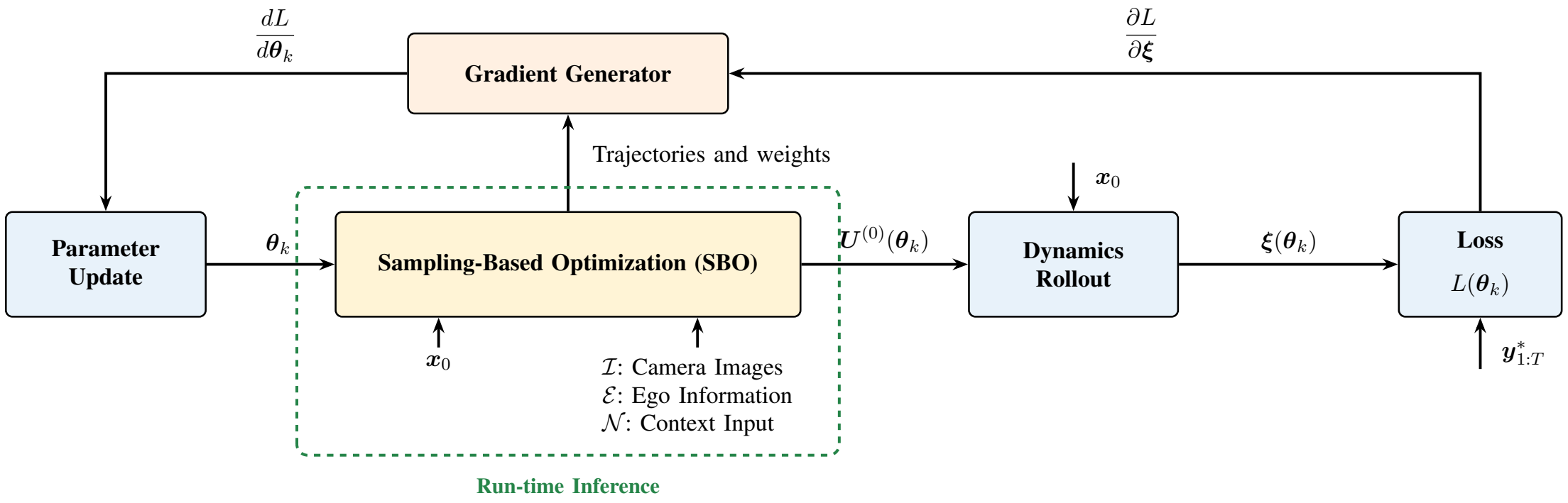
\begin{figure*}
    \centering
\begingroup
\definecolor{bluebg}{HTML}{E8F2FA}
\definecolor{orangebg}{HTML}{FFF0E2}
\definecolor{safebg}{HTML}{FFF4D6}
\definecolor{runtimegreen}{HTML}{258448}
\resizebox{0.8\textwidth}{!}{%
\begin{tikzpicture}[
 font=\fontsize{11}{13}\selectfont,
 outer/.style={draw=black,fill=bluebg,rounded corners=3pt,
   line width=.85pt,align=center,inner sep=7pt,minimum height=1.70cm},
 flow/.style={-{Stealth[length=2.5mm]},draw=black,line width=1.25pt},
 note/.style={align=center,inner sep=3pt},
 signal/.style={align=center,inner sep=2pt}
]

\node[outer,text width=4.7cm,minimum height=1.3cm,fill=orangebg]
  (gradient) at (9.2,5.0) {\textbf{Gradient Generator}};
\node[outer,text width=2.75cm] (adam) at (1.7,1.9)
  {\textbf{Parameter Update}};
\node[outer,text width=7.05cm,fill=safebg] (sbo) at (9.2,1.9)
  {\textbf{Sampling-Based Optimization (SBO)}};
\node[outer,text width=2.9cm] (finalrollout) at (17.4,1.9)
  {\textbf{Dynamics Rollout}};
\node[outer,text width=2.15cm] (loss) at (24,1.9)
  {\textbf{Loss}\\[7pt]$L(\boldsymbol{\theta}_k)$};

\draw[flow] (gradient.west) -- (1.7,5.0) -- (adam.north);
\node[signal] at (4.45,5.62)
  {$\displaystyle\frac{dL}{d\boldsymbol{\theta}_k}$};

\draw[flow] (loss.north) -- (24,5.0) -- (gradient.east);
\node[signal] at (18.5,5.62)
  {$\displaystyle\frac{\partial L}{\partial\boldsymbol{\xi}}$};

\draw[flow] (sbo.north) -- (gradient.south);
\node[signal,anchor=west,align=left] at (9.52,3.65)
  {Trajectories and weights};

\draw[flow] (adam.east) -- (sbo.west);
\node[signal] at (4.5,2.23) {$\boldsymbol{\theta}_k$};

\coordinate (controlmid) at ($(sbo.east)!.5!(finalrollout.west)$);
\draw[flow] (sbo.east) -- (finalrollout.west);
\node[signal] at ($(controlmid)+(0,.40)$)
  {$\boldsymbol{U}^{(0)}(\boldsymbol{\theta}_k)$};

\draw[flow] (finalrollout.east) -- (loss.west);
\node[signal] at (20.9,2.26)
  {$\boldsymbol{\xi}(\boldsymbol{\theta}_k)$};

\draw[flow] (17.4,3.55) -- (finalrollout.north);
\node[signal,anchor=west] at (17.68,3.26)
  {$\boldsymbol{x}_0$};

\draw[flow] (24,.20) -- (loss.south);
\node[signal,anchor=west] at (24.27,.46)
  {$\boldsymbol{y}_{1:T}^{*}$};

\draw[flow] (7.1,.55) -- ($(sbo.south)+(-2.1,0)$);
\node[signal] at (7.1,.30)
  {$\boldsymbol{x}_0$};

\draw[flow] (11.3,.55) -- ($(sbo.south)+(2.1,0)$);
\node[signal,anchor=north,align=left] at (11.3,.45)
  {$\mathcal I$: Camera Images\\
   $\mathcal E$: Ego Information\\
   $\mathcal N$: Context Input};

\draw[draw=runtimegreen,dashed,line width=1.3pt,rounded corners=5pt]
  (4.8,-1.20) rectangle (13.6,3.15);
\node[note,font=\bfseries,text=runtimegreen]
  at (9.2,-1.70) {Run-time Inference};

\end{tikzpicture}%
}
\endgroup
    \caption{CAMEO framework. The green dashed box identifies
    the module used for run-time inference.}
    \label{fig:algorithm_overview}
\end{figure*}

\section{Context-Aware Multimodal End-to-End Optimal
Control Framework}

Solving the problem of interest \eqref{eq:learning_problem} presents two challenges. First, generating trajectories under a large multimodal objective can require solving a nonsmooth optimization problem (i.e., the optimization problem \eqref{eq:optiOC}), where repeatedly computing objective gradients with respect to parameters introduces substantial burden for gradient-based solvers such as IPOPT \citep{wachter2006implementation}. 
Second, updating the tunable parameter $\boldsymbol{\theta}$ requires complying with system constraints (i.e., \eqref{eq:optiOC_dynamics} - \eqref{eq:optiOC_terminal_constraints}). This requires the gradient of the generated trajectory with respect to these parameters, and even the Hessian. State-of-the-art methods such as PDP \citep{jin2020pontryagin} require this gradient, second-order derivatives, and a control-Hessian invertibility condition. 

To address these challenges, the proposed framework combines two modules: Sampling-Based Optimization and a Gradient Generator. Sampling-Based Optimization searches for control sequences through parallel model rollouts and objective evaluations, avoiding repeatedly computing derivatives of large multimodal networks (i.e., $J(\boldsymbol{X},\boldsymbol{U},\boldsymbol{\theta},\mathcal{I},\mathcal{E},\mathcal{N})$ in \eqref{eq:optiOC_objective}). This method ensures dynamics feasibility and constraint compliance. The proposed Gradient Generator efficiently computes the gradient without heavy Hessian computations or the strict control-Hessian invertibility requirement. 

Fig.~\ref{fig:algorithm_overview} shows the proposed CAMEO framework. During
training or run-time inference, SBO solves the OC problem \eqref{eq:optiOC} given current or trained parameters, respectively. The resulting control sequence is rolled out through the dynamics
to compute the trajectory and loss. The Gradient Generator uses the loss
gradient with respect to the trajectory, together with the trajectories and
weights from SBO, to compute the gradient for the
parameter update. The green dashed box highlights the run-time inference with the Sampling-Based Optimization module given the trained parameters.

\subsection{Sampling-Based Optimization}
\label{sec:sbo}

\begin{figure}
    \centering
\begingroup
\definecolor{sboblue}{HTML}{2E6D9F}
\definecolor{sbocandidate}{HTML}{E3F1FA}
\definecolor{sbored}{HTML}{B54848}
\definecolor{sboupdate}{HTML}{FBE7E7}
\resizebox{0.7\linewidth}{!}{%
\begin{tikzpicture}[
  font=\fontsize{9}{10.5}\selectfont,
  block/.style={draw=black!75, rounded corners=2.5pt,
    line width=.55pt, text width=4.5cm, align=center,
    inner xsep=4pt, inner ysep=3.5pt, outer sep=0pt},
  candidate/.style={block,fill=sboupdate},
  update/.style={block,fill=sboupdate},
  arrow/.style={-{Stealth[length=1.7mm]},draw=black,
    text=black,line width=.75pt},
  signal/.style={font=\fontsize{8}{9.5}\selectfont,
    text=black,inner sep=1.7pt,align=left}
]
\node[font=\bfseries\fontsize{10}{12}\selectfont] (title) at (0,.92)
  {Sampling-Based Optimization at Optimization Step $i$};
\node[candidate] (current) at (0,0)
  {\textbf{Current control sequence}\\
   $\boldsymbol{U}^{(i)}(\boldsymbol{\theta})$};
\node[candidate] (sample) at (0,-1.60)
  {\textbf{Sample candidate controls}\\[2pt]
   Control saturation~\eqref{eq:small_u_sample}\\
   Dynamics rollout~\eqref{eq:optiOC_dynamics}\\
   State clipping~\eqref{eq:clip_dynamics}};
\node[candidate] (objective) at (0,-3.32)
  {\textbf{Multimodal objective}\\
   Evaluate costs~\eqref{eq:Jj}};
\node[update] (weight) at (0,-4.77)
  {\textbf{Weight candidate controls by cost}\\
   \eqref{eq:weights}, \eqref{eq:mean}};
\node[update] (direction) at (0,-6.22)
  {\textbf{Compute update direction}\\
   \eqref{eq:sbo_score}};
\node[update] (next) at (0,-7.67)
  {\textbf{Update controls}\\
   $\boldsymbol{U}^{(i-1)}(\boldsymbol{\theta})$\quad
   \eqref{eq:sbo_score_ascent}};

\draw[arrow] (current.south) -- (sample.north);
\draw[arrow] (sample.south) --
  node[signal,right]{Candidate trajectories} (objective.north);
\draw[arrow] (objective.south) --
  node[signal,right]{Candidate costs} (weight.north);
\draw[arrow] (weight.south) -- node[signal,right]
  {$\bar{\boldsymbol{U}}^{(i)}(\boldsymbol{\theta})$}
  (direction.north);
\draw[arrow] (direction.south) -- node[signal,right]
  {$\boldsymbol{d}^{(i)}(\boldsymbol{\theta})$} (next.north);

\node[signal,anchor=west] (initial) at ($(sample.east)+(.34,0)$)
  {$\boldsymbol{x}_0$};
\node[signal,anchor=west] (scene) at ($(objective.east)+(.34,0)$)
  {$(\mathcal I,\mathcal E,\mathcal N)$};
\draw[arrow] (initial.west) -- (sample.east);
\draw[arrow] (scene.west) -- (objective.east);

\coordinate (bus) at ($(current.west)+(-.58,0)$);
\node[signal,rotate=90] (bussignal) at (bus |- objective.west)
  {$\boldsymbol{U}^{(i)}(\boldsymbol{\theta})$};
\draw[draw=black,line width=.65pt]
  (current.west) -- (bus) -- (bussignal.east);
\draw[draw=black,line width=.65pt]
  (bussignal.west) -- (bus |- next.west);
\draw[arrow] (bus |- direction.west) -- (direction.west);
\draw[arrow] (bus |- next.west) -- (next.west);
\fill[black] (bus |- direction.west) circle (1pt);
\end{tikzpicture}%
}
\endgroup
    \caption{One optimization step of SBO. Candidate controls
    are saturated and rolled out with state clipping before cost evaluation.
    The costs determine the candidate weights, the update direction, and the
    control update from
    $\boldsymbol{U}^{(i)}(\boldsymbol{\theta})$ to
    $\boldsymbol{U}^{(i-1)}(\boldsymbol{\theta})$.}
    \label{fig:sbo_step}
\end{figure}
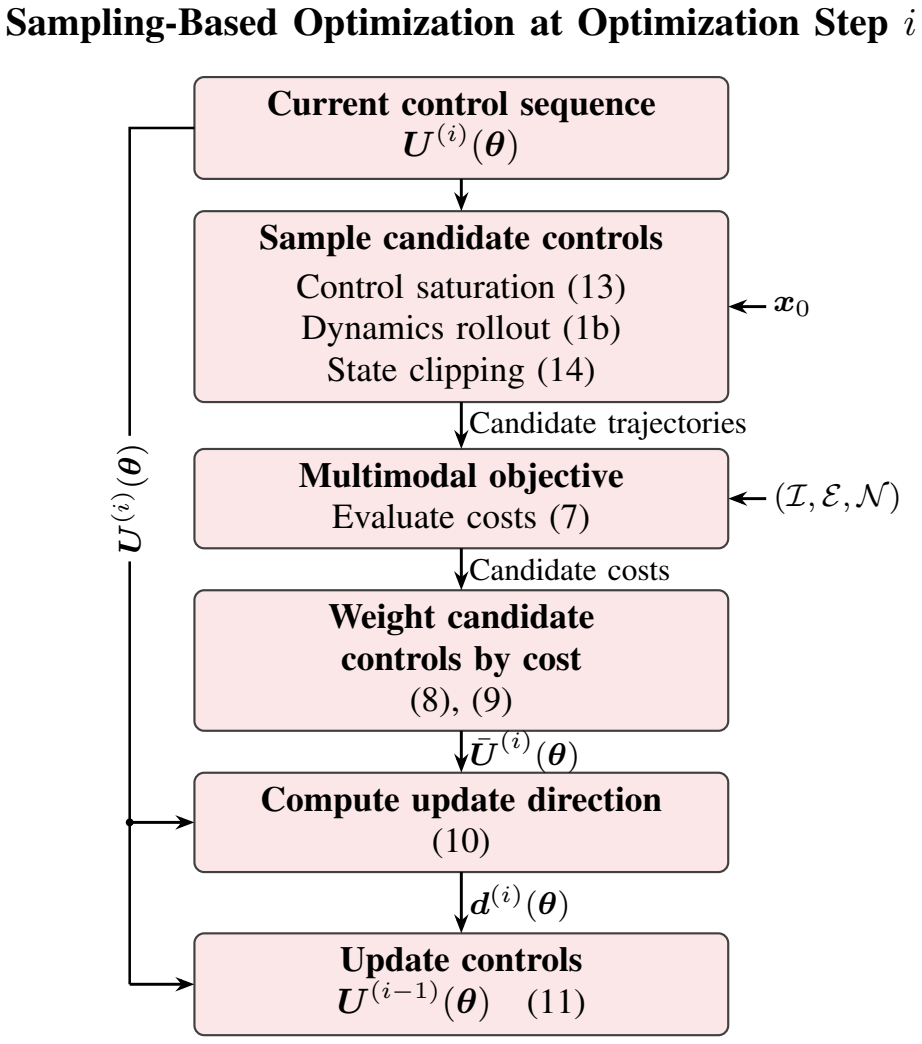

Sampling-Based Optimization, which is widely applied in robotics, e.g., \citep{pan2024mbd,xue2025full}, solves the OC problem by sampling and progressively refining candidate control sequences without computing the heavy gradient of multimodal representations. 
Fig.~\ref{fig:sbo_step} and Algo.~\ref{alg:oc_solver} summarize the procedure. Let $N_d$ denote the number of optimization steps. At each optimization step $i=N_d-1,\ldots,1$,  the solver samples candidate controls with saturation, rolls them out through the dynamics with state clipping, and evaluates their costs with the multimodal
objective. Based on the candidate costs, it computes the cost weights, the cost-weighted control
sequence, and the update direction before updating the controls.
Repeating this process yields the final control sequence at step $0$.

\begin{cameoalgorithm}{Sampling-Based Optimization}{alg:oc_solver}
\linespread{1.35}\small

\renewcommand{\algorithmicfor}{\textcolor{cameoblue}{\textbf{for}}}
\renewcommand{\algorithmicdo}{\textcolor{cameoblue}{\textbf{do}}}
\renewcommand{\algorithmicendfor}{\textcolor{cameoblue}{\textbf{end for}}}
\renewcommand{\algorithmicreturn}{\textcolor{cameoblue}{\textbf{return}}}

\begin{algorithmic}[1]
\STATE \textbf{Input:}
       $\mathcal{I}, \mathcal{E}, \mathcal{N},
        \boldsymbol{x}_0, \boldsymbol{\theta}$.

\STATE \textbf{Parameters:}
       $N_s, N_d, \lambda, \{\alpha_i\}_{i=1}^{N_d-1}$.

\STATE Compute $\bar{\alpha}_i \leftarrow \prod_{r=1}^{i}\alpha_r$
       for $i=1,\ldots,N_d-1$.

\STATE\label{line:sbo_init}
       Initialize $\boldsymbol{U}^{(N_d-1)}$.

\FOR{$i=N_d-1,\ldots,1$}
    \STATE\label{line:sbo_sample}
           Sample $N_s$ candidate sequences using
           \eqref{eq:small_u_sample}.

    \STATE\label{line:sbo_rollout}
           Roll out each candidate from $\boldsymbol{x}_0$
           using \eqref{eq:optiOC_dynamics}.

    \STATE\label{line:sbo_cost}
           Evaluate the costs $J_j^{(i)}(\boldsymbol{\theta})$
           using \eqref{eq:Jj}.

    \STATE\label{line:sbo_weights}
           Compute the weights $w_j^{(i)}(\boldsymbol{\theta})$
           using \eqref{eq:weights}.

    \STATE\label{line:sbo_mean}
           Compute the cost-weighted control
           $\bar{\boldsymbol{U}}^{(i)}(\boldsymbol{\theta})$
           using \eqref{eq:mean}.

    \STATE\label{line:sbo_direction}
           Compute the update direction
           $\boldsymbol{d}^{(i)}(\boldsymbol{\theta})$
           using \eqref{eq:sbo_score}.

    \STATE\label{line:sbo_update}
           Update $\boldsymbol{U}^{(i-1)}(\boldsymbol{\theta})$
           using \eqref{eq:sbo_score_ascent}.
\ENDFOR

\STATE\label{line:sbo_final_rollout}
       Roll out $\boldsymbol{U}^{(0)}(\boldsymbol{\theta})$
       using \eqref{eq:optiOC_dynamics} to obtain
       $\boldsymbol{X}^{(0)}(\boldsymbol{\theta})$.

\STATE Construct $\boldsymbol{\xi}(\boldsymbol{\theta})$
       using \eqref{eq:sbo_output}.

\STATE \algorithmicreturn{}
       $\boldsymbol{U}^{(0)}(\boldsymbol{\theta}),
        \boldsymbol{\xi}(\boldsymbol{\theta})$.
\end{algorithmic}
\end{cameoalgorithm}

Let $N_s$ be the
number of candidates sampled at each step. At step $i$, define
the control sequence as
\[
\boldsymbol{U}^{(i)}(\boldsymbol{\theta})
\triangleq
\operatorname{col}\left\{
\boldsymbol{u}_0^{(i)}(\boldsymbol{\theta}),\ldots,
\boldsymbol{u}_{T-1}^{(i)}(\boldsymbol{\theta})
\right\},
\]
where $\boldsymbol{u}_t^{(i)}(\boldsymbol{\theta})
\in\mathbb{R}^{m}$ is its control input at time $t$. 
At line~\ref{line:sbo_init} of Algo.~\ref{alg:oc_solver}, the initial control sequence is sampled from a standard Gaussian distribution~\citep{pan2024mbd}. The solver then updates
$\boldsymbol{U}^{(i)}(\boldsymbol{\theta})$ to
$\boldsymbol{U}^{(i-1)}(\boldsymbol{\theta})$
for $i=N_d-1,\ldots,1$.
The initial sequence is independent of
$\boldsymbol{\theta}$; subsequent sequences depend on
$\boldsymbol{\theta}$ through the learned objective.

Let a positive constant $0 < \alpha_i \leq 1$ denote the noise level at step $i$, and 
$\bar{\alpha}_i=\prod_{r=1}^{i}\alpha_r$. Details of the noise are specified in Appendix~\ref{app:noise_schedule}.
At line~\ref{line:sbo_sample} of Algo.~\ref{alg:oc_solver}, the $j$th candidate control sequence at step $i$ is
\begin{equation}\label{eq:big_u_sample}
\tilde{\boldsymbol{U}}_j^{(i)}(\boldsymbol{\theta})
=
\operatorname{col}\left\{
\tilde{\boldsymbol{u}}_{j,0}^{(i)}(\boldsymbol{\theta}),
\ldots,
\tilde{\boldsymbol{u}}_{j,T-1}^{(i)}(\boldsymbol{\theta})
\right\},
\end{equation}
for $j=1,\ldots,N_s$, where
$\tilde{\boldsymbol{u}}_{j,t}^{(i)}(\boldsymbol{\theta})
\in\mathbb{R}^{m}$ is sampled as 
\begin{equation}\label{eq:unclipped_u_sample}
\tilde{\boldsymbol{u}}_{j,t}^{(i)}(\boldsymbol{\theta})
=
\frac{\boldsymbol{u}_t^{(i)}(\boldsymbol{\theta})}{\sqrt{\bar{\alpha}_i}}
+
(1-\bar{\alpha}_i)\,
\boldsymbol{\varepsilon}_{j,t}^{(i)},
\end{equation}
with $t=0,\ldots,T-1$.
Here,
$\boldsymbol{\varepsilon}_{j,t}^{(i)}
\sim\mathcal{N}(\boldsymbol{0},\boldsymbol{I}_m)$
is standard Gaussian noise, and $\boldsymbol{I}_m$ is the
$m\times m$ identity matrix.

The noise is sampled independently of $\boldsymbol{\theta}$, and the perturbation scales and control bounds are fixed.
Thus, each candidate inherits its parameter dependence
through $\boldsymbol{U}^{(i)}(\boldsymbol{\theta})$.
Each candidate is rolled out through the dynamics
\eqref{eq:optiOC_dynamics} at line~\ref{line:sbo_rollout} of Algo.~\ref{alg:oc_solver}, and its cost is evaluated at line~\ref{line:sbo_cost}. Let
\begin{equation}\label{eq:Jj}
J_j^{(i)}(\boldsymbol{\theta})
\triangleq
J\bigl(\boldsymbol{\theta},
\tilde{\boldsymbol{U}}_j^{(i)}(\boldsymbol{\theta})\bigr).
\end{equation}
This cost depends on $\boldsymbol{\theta}$ both directly
through the learned objective and indirectly through
the candidate trajectory.
To guide the search toward lower-cost controls,
line~\ref{line:sbo_weights} converts the evaluated costs into normalized weights:
\begin{equation}\label{eq:weights}
w_j^{(i)}(\boldsymbol{\theta})
=
\frac{
\exp(-J_j^{(i)}(\boldsymbol{\theta})/\lambda)
}{
\sum_{r=1}^{N_s}
\exp(-J_r^{(i)}(\boldsymbol{\theta})/\lambda)
}.
\end{equation}
The fixed parameter $\lambda$ controls this preference: smaller values concentrate the weights on lower-cost samples, while larger values distribute them more evenly.
Line~\ref{line:sbo_mean} computes the cost-
weighted control sequence
\begin{equation}\label{eq:mean}
\bar{\boldsymbol{U}}^{(i)}(\boldsymbol{\theta})
=
\sum_{j=1}^{N_s}
w_j^{(i)}(\boldsymbol{\theta})
\tilde{\boldsymbol{U}}_j^{(i)}(\boldsymbol{\theta}).
\end{equation}
The sampled control candidates explore perturbations around the current
sampling center $\boldsymbol{U}^{(i)}(\boldsymbol{\theta})$. Cost weighting
gives greater influence to perturbations that produce lower costs.
Consequently, the displacement from the sampling center
$\boldsymbol{U}^{(i)}(\boldsymbol{\theta})$ to the cost-weighted control
sequence $\bar{\boldsymbol{U}}^{(i)}(\boldsymbol{\theta})$ provides the
update direction computed at line~\ref{line:sbo_direction}:
\begin{equation}
\label{eq:sbo_score}
\boldsymbol{d}^{(i)}(\boldsymbol{\theta})
=
\frac{
-\boldsymbol{U}^{(i)}(\boldsymbol{\theta})
+\sqrt{\bar{\alpha}_i}\bar{\boldsymbol{U}}^{(i)}(\boldsymbol{\theta})
}{
1-\bar{\alpha}_i
}.
\end{equation}
Line 12 updates the control sequence using this direction:
\begin{equation}
\label{eq:sbo_score_ascent}
\boldsymbol{U}^{(i-1)}(\boldsymbol{\theta})
=
\frac{1}{\sqrt{\alpha_i}}
\left(
\boldsymbol{U}^{(i)}(\boldsymbol{\theta})
+
(1-\bar{\alpha}_i)\boldsymbol{d}^{(i)}(\boldsymbol{\theta})
\right).
\end{equation}
After the final update, line 14 rolls out
$\boldsymbol{U}^{(0)}(\boldsymbol{\theta})$ from the fixed
initial state $\boldsymbol{x}_0$ to obtain
\[
\boldsymbol{X}^{(0)}(\boldsymbol{\theta})
\triangleq
\operatorname{col}\left\{
\boldsymbol{x}_0^{(0)}(\boldsymbol{\theta}),\ldots,
\boldsymbol{x}_T^{(0)}(\boldsymbol{\theta})
\right\}.
\]
The resulting trajectory is
\begin{equation}\label{eq:sbo_output}
\boldsymbol{\xi}(\boldsymbol{\theta})
=
\operatorname{col}\left\{
\boldsymbol{X}^{(0)}(\boldsymbol{\theta}),
\boldsymbol{U}^{(0)}(\boldsymbol{\theta})
\right\}.
\end{equation}

\begin{remark}[Dynamics Feasibility and Constraint Compliance]

The modeled dynamics are preserved through rollouts by applying controls via dynamics \eqref{eq:optiOC_dynamics}. The control bounds are enforced by applying
$\operatorname{clip}_{\mathcal{U}}$ to the control sampling \eqref{eq:small_u_sample}:
\begin{equation}\label{eq:small_u_sample}
\tilde{\boldsymbol{u}}_{j,t}^{(i)}(\boldsymbol{\theta})
=
\operatorname{clip}_{\mathcal{U}}\left(
\frac{\boldsymbol{u}_t^{(i)}(\boldsymbol{\theta})}{\sqrt{\bar{\alpha}_i}}
+
(1-\bar{\alpha}_i)\,
\boldsymbol{\varepsilon}_{j,t}^{(i)}
\right).
\end{equation}
The operator $\operatorname{clip}_{\mathcal{U}}$
clips the perturbed control to the admissible control bounds.
Since $\mathcal{U}$ is convex and the candidate weights
are nonnegative and sum to one, the weighted update also
preserves these bounds:
\[
\tilde{\boldsymbol{u}}_{j,t}^{(i)}\in\mathcal{U}
\quad\Longrightarrow\quad
\boldsymbol{u}_t^{(i-1)}
=\sqrt{\frac{\bar{\alpha}_i}{\alpha_i}} \sum_{j=1}^{N_s}
w_j^{(i)}\tilde{\boldsymbol{u}}_{j,t}^{(i)}
\in\mathcal{U}.
\]
The state constraints are enforced by applying
$\operatorname{clip}_{\mathcal{X}}$ to the dynamics \eqref{eq:optiOC_dynamics} in the rollout:
\begin{equation}\label{eq:clip_dynamics}
\boldsymbol{x}_{t+1}
=\operatorname{clip}_{\mathcal{X}}\big(\boldsymbol{f}(\boldsymbol{x}_t,\boldsymbol{u}_t)\big),
\end{equation}
which clips the propagated state to the feasible set, i.e., $\boldsymbol{x}_t\in\mathcal{X}$, $t=1,\ldots, T$.

\end{remark}

\subsection{Gradient Generator}\label{sec:grad_full}

Gradient-based optimization solvers that assume smooth functions, such as IPOPT, cannot directly accommodate the nonsmooth representation (e.g., ReLU and max function) in the multimodal objective or clipping functions under their standard assumptions. 
Optimizing the parameter $\boldsymbol{\theta}$ in \eqref{eq:learning_problem} requires the loss gradient
$\frac{dL(\boldsymbol{\theta})}{d\boldsymbol{\theta}}$.
Since $\boldsymbol{\theta}$ affects the loss through
the generated trajectory, this requires the trajectory
gradient $\frac{d\boldsymbol{\xi}(\boldsymbol{\theta})}{d\boldsymbol{\theta}}$.
PDP~\citep{jin2020pontryagin} computes this gradient using a
Riccati recursion involving second-order derivatives and an invertible control Hessian of the Hamiltonian. Deep nonsmooth representations in the multimodal objective make the required derivatives undefined at their nonsmooth points, while deep complex multimodal objectives make their computation costly and do not guarantee the required Hessian invertibility. To address these challenges, we propose a Gradient Generator (Algo.~\ref{alg:gradient_generator}) that efficiently computes the gradient without Hessian computations or the associated invertibility requirement. As indicated in line~\ref{line:if} and line~\ref{line:elif}, this algorithm contains two different ways to compute the required gradient: line~\ref{line:if} - line~\ref{line:exact_return} compute the exact gradient; line~\ref{line:elif} - line~\ref{line:approx_return} compute the approximated gradient with significantly better computational efficiency.

\begin{cameoalgorithm}{Gradient Generator}{alg:gradient_generator}
\linespread{1.35}\small

\renewcommand{\algorithmicfor}{\textcolor{cameoblue}{\textbf{for}}}
\renewcommand{\algorithmicdo}{\textcolor{cameoblue}{\textbf{do}}}
\renewcommand{\algorithmicendfor}{\textcolor{cameoblue}{\textbf{end for}}}
\renewcommand{\algorithmicreturn}{\textcolor{cameoblue}{\textbf{return}}}
\renewcommand{\algorithmicif}{\textcolor{cameoblue}{\textbf{if}}}
\renewcommand{\algorithmicthen}{\textcolor{cameoblue}{\textbf{then}}}
\renewcommand{\algorithmicelsif}{\textcolor{cameoblue}{\textbf{else if}}}
\renewcommand{\algorithmicendif}{\textcolor{cameoblue}{\textbf{end if}}}

\begin{algorithmic}[1]
\STATE \textbf{Input:}
       $\boldsymbol{\theta}$, $\boldsymbol{y}_{1:T}^{*}$,
       and candidate controls $\tilde{\boldsymbol{U}}_j^{(i)}$
       from Algo.~\ref{alg:oc_solver}.

\STATE\label{line:dldxi} Compute
       $\frac{\partial \ell(\boldsymbol{\theta})}
              {\partial \boldsymbol{\xi}(\boldsymbol{\theta})}$
       from the loss $\ell(\boldsymbol{\theta})$.

\STATE\label{line:dxidu} Compute
       $\frac{\partial \boldsymbol{\xi}(\boldsymbol{\theta})}
              {\partial \boldsymbol{U}^{(0)}(\boldsymbol{\theta})}$
       from the dynamics rollout.

\IF{Compute Exact Gradient}\label{line:if}

\STATE\label{line:init_dudtheta} Initialize
       $\frac{d\boldsymbol{U}^{(N_d-1)}}{d\boldsymbol{\theta}}
        \leftarrow \boldsymbol{0}$.

\FOR{$i=N_d-1,\ldots,1$}\label{line:for_exact}
    \STATE Compute
           $\frac{d\boldsymbol{U}^{(i-1)}}{d\boldsymbol{\theta}}$
           using \eqref{eq:G_recursion}.
\ENDFOR\label{line:endfor_exact}

\STATE\label{line:dldtheta} Compute
       $\frac{d\ell(\boldsymbol{\theta})}{d\boldsymbol{\theta}}$
       using the chain rule in \eqref{eq:full_loss_gradient}.

\STATE\label{line:exact_return} \algorithmicreturn{}
exact gradient $\frac{d\ell(\boldsymbol{\theta})}{d\boldsymbol{\theta}}$.

\ELSIF{Compute Approximated Gradient}\label{line:elif}

\STATE\label{line:hatdldtheta} Compute $\widehat{\frac{d\ell(\boldsymbol{\theta)}}{d\boldsymbol{\theta}}}$ by \eqref{eq:last_step_loss_gradient_expanded}.

\STATE\label{line:approx_return} \algorithmicreturn{}
approximated gradient $\widehat{\frac{d\ell(\boldsymbol{\theta})}{d\boldsymbol{\theta}}}$.

\ENDIF

\end{algorithmic}
\end{cameoalgorithm}



%

For completeness, this subsection first presents Algorithm~\ref{alg:gradient_generator} with the exact gradient.
At training iteration $k$, the Gradient Generator computes
$\displaystyle \frac{d\ell^{(s)}}{d\boldsymbol{\theta}_k}$ for each scene, which can be used for any arbitrary gradient-based method, e.g.,
\begin{equation}\label{eq:gradient_descent}
    \boldsymbol{\theta}_{k+1}=\boldsymbol{\theta}_k - \eta_k \frac{dL(\boldsymbol{\theta})}{d\boldsymbol{\theta}} | _{\boldsymbol{\theta} = \boldsymbol{\theta}_k},
\end{equation}
where $\eta_k>0$ is the
learning rate, and
\begin{equation}\label{eq:grad_sum}
    \frac{dL(\boldsymbol{\theta})}{d\boldsymbol{\theta}}=\frac{1}{S}\sum_{s=1}^{S}\frac{d\ell^{(s)}(\boldsymbol{\theta})}{d\boldsymbol{\theta}}.
\end{equation}
For simplicity, we omit the
iteration index $k$ and the scene index $s$ throughout the remainder of this section.



Repeating the control update in Fig.~\ref{fig:sbo_step}, the complete
Sampling-Based Optimization defines a sequence of parameter-dependent control
updates:
\begin{equation}\label{eq:sequence}
\begin{aligned}
\boldsymbol{U}^{(N_d-1)}(\boldsymbol{\theta})=\boldsymbol{0}
&\xrightarrow{\boldsymbol{\theta}}
\boldsymbol{U}^{(N_d-2)}(\boldsymbol{\theta})
\xrightarrow{\boldsymbol{\theta}}
\cdots \\
&\xrightarrow{\boldsymbol{\theta}}
\boldsymbol{U}^{(0)}(\boldsymbol{\theta})
\longrightarrow
\boldsymbol{\xi}(\boldsymbol{\theta})
\longrightarrow \ell(\boldsymbol{\theta}).
\end{aligned}
\end{equation}
Accordingly, the loss gradient is obtained by the chain rule as
\begin{equation}
\label{eq:full_loss_gradient}
\frac{d\ell(\boldsymbol{\theta})}{d\boldsymbol{\theta}}
=
\frac{\partial \ell(\boldsymbol{\theta})}{\partial\boldsymbol{\xi}(\boldsymbol{\theta})}
\frac{\partial\boldsymbol{\xi}(\boldsymbol{\theta})}
{\partial\boldsymbol{U}^{(0)}(\boldsymbol{\theta})}
\frac{d\boldsymbol{U}^{(0)}(\boldsymbol{\theta})}
{d\boldsymbol{\theta}}.
\end{equation}
Line~\ref{line:dldxi} in Algo.~\ref{alg:gradient_generator} computes $\frac{\partial \ell}{\partial\boldsymbol{\xi}(\boldsymbol{\theta})}$ from the loss function. Line~\ref{line:dxidu} computes $\frac{\partial\boldsymbol{\xi}(\boldsymbol{\theta})}
{\partial\boldsymbol{U}^{(0)}(\boldsymbol{\theta})}$ through dynamics rollout. The only unknown is the total derivative of the final control sequence with respect to the parameters  $\frac{d\boldsymbol{U}^{(0)}(\boldsymbol{\theta})}
{d\boldsymbol{\theta}}$.
To compute this total derivative, Algo.~\ref{alg:gradient_generator} starts from the initial control sequence, which is independent of the objective parameters. Its total derivative is therefore initialized to zero at line~\ref{line:init_dudtheta}:
\begin{equation}\label{eq:initial_gradient}
\frac{d\boldsymbol{U}^{(N_d-1)}(\boldsymbol{\theta})}
{d\boldsymbol{\theta}}=\boldsymbol{0}.
\end{equation}
In line~\ref{line:for_exact} - line~\ref{line:endfor_exact}, the total derivative $\frac{d\boldsymbol{U}^{(0)}(\boldsymbol{\theta)}}{d\boldsymbol{\theta}}$ is through recursion from optimization step $i = N_d-1, \cdots, 1$, which is a backward pass of \eqref{eq:sequence}:
\begin{equation}
\label{eq:G_recursion}
\frac{d\boldsymbol{U}^{(i-1)}(\boldsymbol{\theta})}
{d\boldsymbol{\theta}}
=
\textcolor{black}{
\underbrace{
\textcolor{black}{
\frac{\partial \boldsymbol{U}^{(i-1)}(\boldsymbol{\theta})}
{\partial\boldsymbol{\theta}}
}
\vphantom{
\frac{\partial \boldsymbol{U}^{(i-1)}(\boldsymbol{\theta})}
{\partial\boldsymbol{U}^{(i)}(\boldsymbol{\theta})}
}
}_{\text{Term 1}}
}
+
\textcolor{black}{
\underbrace{
\textcolor{black}{
\frac{\partial \boldsymbol{U}^{(i-1)}(\boldsymbol{\theta})}
{\partial\boldsymbol{U}^{(i)}(\boldsymbol{\theta})}
}
}_{\text{Term 2}}
}
\frac{d\boldsymbol{U}^{(i)}(\boldsymbol{\theta})}
{d\boldsymbol{\theta}},
\end{equation}
which combines two terms: the partial derivative with respect to the parameters, $\displaystyle \frac{\partial\boldsymbol{U}^{(i-1)}}{\partial\boldsymbol{\theta}}$,
which measures the parameter dependence with
$\boldsymbol{U}^{(i)}$ held fixed, and the partial derivative with respect to the current control sequence $\displaystyle \frac{\partial\boldsymbol{U}^{(i-1)}}{\partial\boldsymbol{U}^{(i)}} \frac{d\boldsymbol{U}^{(i)}}{d\boldsymbol{\theta}}$,
which propagates the parameter dependence through the preceding optimization steps with $\boldsymbol{\theta}$ fixed. The following remark summarizes this chain-rule decomposition. The complete derivation is in Appendix~\ref{app:remark2}.

\begin{remark}[Exact Gradient] \label{remark:exact_grad}
The partial derivative with respect to the parameters (Term 1 in \eqref{eq:G_recursion}) is:
\begin{equation}
\label{eq:dFdtheta}
\begin{aligned}
&\frac{\partial \boldsymbol{U}^{(i-1)}(\boldsymbol{\theta})}{\partial\boldsymbol{\theta}}=-\frac{1}{\lambda}\sqrt{\frac{\bar{\alpha}_i}{\alpha_i}} \cdot\\
&\quad 
\sum_{j=1}^{N_s}
w_j^{(i)}(\boldsymbol{\theta})
\left(
\tilde{\boldsymbol{U}}_j^{(i)}(\boldsymbol{\theta})
-
\bar{\boldsymbol{U}}^{(i)}(\boldsymbol{\theta})
\right)
\frac{\partial J_j^{(i)}(\boldsymbol{\theta})}
{\partial\boldsymbol{\theta}}.
\end{aligned}
\end{equation}

The partial derivative with respect to the current control sequence (Term 2 in \eqref{eq:G_recursion}) is given by:
\begin{equation}
\label{eq:dFdU}
\begin{aligned}
&\frac{\partial \boldsymbol{U}^{(i-1)}(\boldsymbol{\theta})}
{\partial\boldsymbol{U}^{(i)}(\boldsymbol{\theta})}
={}
\sqrt{\frac{\bar{\alpha}_i}{\alpha_i}}
\sum_{j=1}^{N_s}
w_j^{(i)}(\boldsymbol{\theta})
\frac{\partial
\tilde{\boldsymbol{U}}_j^{(i)}(\boldsymbol{\theta})}
{\partial
\boldsymbol{U}^{(i)}(\boldsymbol{\theta})}
\\
&\quad -
\frac{1}{\lambda}\sqrt{\frac{\bar{\alpha}_i}{\alpha_i}}
\sum_{j=1}^{N_s}
w_j^{(i)}(\boldsymbol{\theta})
\left(
\tilde{\boldsymbol{U}}_j^{(i)}(\boldsymbol{\theta})
-
\bar{\boldsymbol{U}}^{(i)}(\boldsymbol{\theta})
\right)
\\
&\quad \times
\frac{\partial J_j^{(i)}(\boldsymbol{\theta})}
{\partial\tilde{\boldsymbol{U}}_j^{(i)}(\boldsymbol{\theta})}
\frac{\partial
\tilde{\boldsymbol{U}}_j^{(i)}(\boldsymbol{\theta})}
{\partial
\boldsymbol{U}^{(i)}(\boldsymbol{\theta})}.
\end{aligned}
\end{equation}
\end{remark}

At each optimization step $i$, \eqref{eq:G_recursion} is computed until $\displaystyle \frac{d\boldsymbol{U}^{(0)}(\boldsymbol{\theta})}
{d\boldsymbol{\theta}}$. Line~\ref{line:dldtheta} then compute the gradient $\displaystyle  \frac{d\ell(\boldsymbol{\theta)}}{d\boldsymbol{\theta}}$ using \eqref{eq:full_loss_gradient}.

To reduce the computational burden for repeatedly computing the exact gradient during training, we propose a way to compute an approximated gradient $\widehat{\frac{d\ell(\boldsymbol{\theta})}{d\boldsymbol{\theta}}}$ as a second approach, as in line~\ref{line:hatdldtheta}, which is shown in Remark~\ref{remark:approx_gradient}. 

\begin{remark}[Approximated Gradient]\label{remark:approx_gradient}
     The approximated gradient $\widehat{\frac{d\ell(\boldsymbol{\theta})}{d\boldsymbol{\theta}}}$ is obtained by differentiating the final cost-weighted control sequence $\boldsymbol{U}^{(0)}$ with respect to $\boldsymbol{\theta}$, while holding the candidate control sequences $\tilde{\boldsymbol{U}}_j^{(1)}$ sampled at the final optimization step $i=1$ fixed. This omits iterating the gradient term $\displaystyle  \frac{\partial\boldsymbol{U}^{(i-1)}(\boldsymbol{\theta})}{\partial\boldsymbol{U}^{(i)}(\boldsymbol{\theta})}
    \frac{d\boldsymbol{U}^{(i)}(\boldsymbol{\theta})}{d\boldsymbol{\theta}}$ of \eqref{eq:G_recursion} from optimization step $i = N_d - 1$ to $1$. The partial derivative $\frac{\partial \boldsymbol{U}^{(i-1)}(\boldsymbol{\theta})}{\partial\boldsymbol{\theta}}$ is calculated by \eqref{eq:dFdtheta}, where $i = 1$, without any iteration. 
    The approximated gradient is computed from
    \begin{equation}
    \widehat{\frac{d\ell(\boldsymbol{\theta})}{d\boldsymbol{\theta}}}
    =
    \frac{\partial \ell(\boldsymbol{\theta})}{\partial\boldsymbol{\xi}(\boldsymbol{\theta})}
    \frac{\partial\boldsymbol{\xi}(\boldsymbol{\theta})}
    {\partial\boldsymbol{U}^{(0)}(\boldsymbol{\theta})}
        \frac{\partial \boldsymbol{U}^{(0)}(\boldsymbol{\theta})}{\partial\boldsymbol{\theta}}.
    \end{equation}
    The resulting expression is therefore an
    approximation to the exact gradient. 
    Since $\bar{\alpha}_1 \equiv \alpha_1$, the approximated gradient is 
    \begin{equation}
    \label{eq:last_step_loss_gradient_expanded}
    \begin{aligned}
    &\widehat{\frac{d\ell(\boldsymbol{\theta})}{d\boldsymbol{\theta}}}
    =
    -\frac{1}{\lambda}
    \frac{\partial \ell}{\partial\boldsymbol{\xi}(\boldsymbol{\theta})}
    \frac{\partial\boldsymbol{\xi}(\boldsymbol{\theta})}
    {\partial\boldsymbol{U}^{(0)}(\boldsymbol{\theta})}\cdot
    \\
    &\ 
    \sum_{j=1}^{N_s}
    w_j^{(1)}(\boldsymbol{\theta})
    \left(
    \tilde{\boldsymbol{U}}_j^{(1)}(\boldsymbol{\theta})
    -
    \boldsymbol{U}^{(0)}(\boldsymbol{\theta})
    \right)
    \frac{\partial J_j^{(1)}(\boldsymbol{\theta})}
    {\partial\boldsymbol{\theta}}.
    \end{aligned}
    \end{equation}
    The process of calculating the approximated gradient is summarized in line~\ref{line:hatdldtheta} in Algo.~\ref{alg:gradient_generator}.
    The complete derivation is in Appendix~\ref{app:final_step}.
\end{remark}

\begin{figure}
    \centering
    \includegraphics[width=\columnwidth]{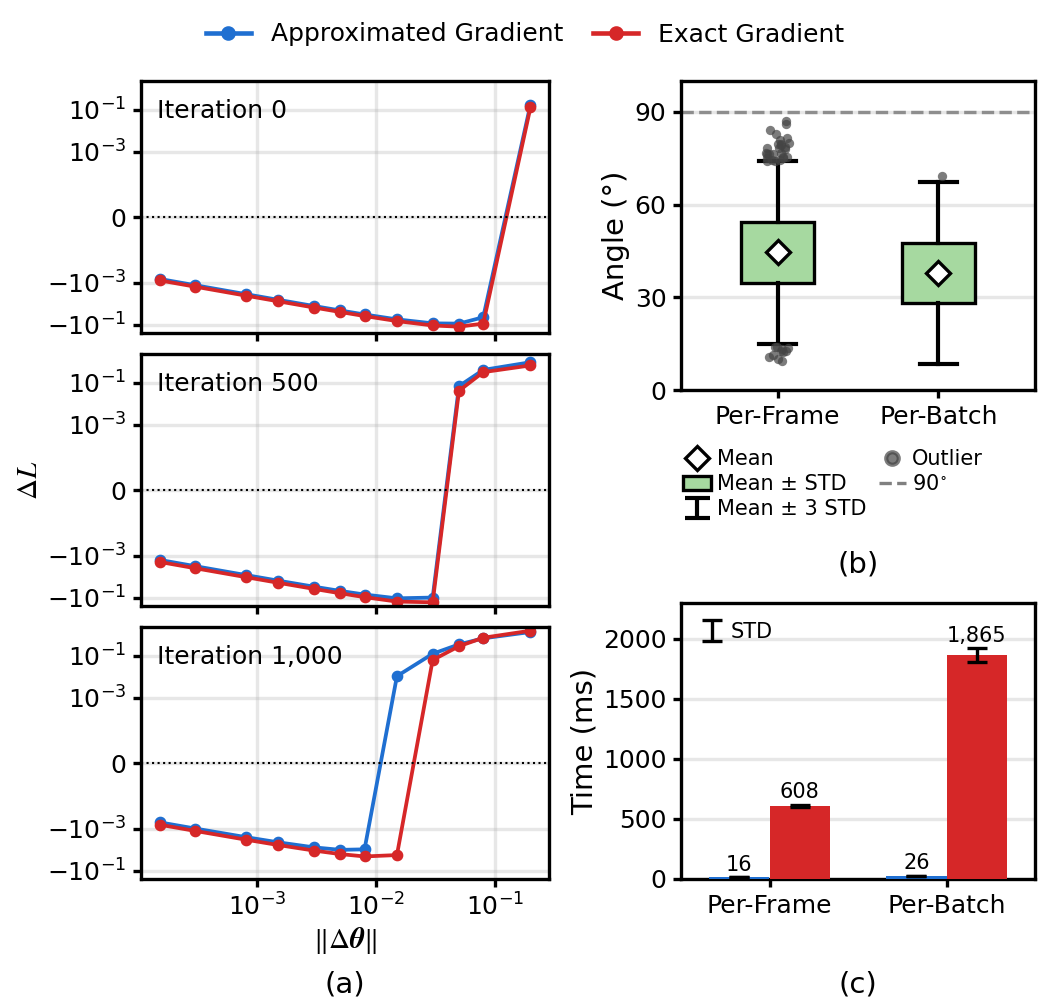}
    \caption{(a) compares changes in loss for parameter updates of equal magnitude, measured by $\|\Delta\boldsymbol{\theta}\|_2:=\|\boldsymbol{\theta}_{k+1}-\boldsymbol{\theta}_k\|_2$. (b) compares the angle between the approximated gradient \eqref{eq:last_step_loss_gradient_expanded} and the exact gradient \eqref{eq:full_loss_gradient}. STD: standard deviation.
    (c) compares the computation time for the Gradient Generator using the approximated gradient and the exact gradient.}
    \label{fig:grad_compare}
\end{figure}

To verify the effectiveness and efficiency of the approximated gradient, we compared it with exact gradient over $1{,}000$ training iterations in terms of loss reduction under equal-magnitude parameter updates, alignment of descent directions, and gradient computation time.
\subsubsection{Effects on loss descent} 

We compared the loss reductions produced by the exact and approximated gradients using parameter updates with equal $\ell_2$ norms,
$\|\Delta\boldsymbol{\theta}\|_2
=\|\boldsymbol{\theta}_{k+1}-\boldsymbol{\theta}_k\|_2$,
to isolate the effect of the update direction from that of its magnitude.
As shown in Fig.~\ref{fig:grad_compare}(a), the approximated gradient
achieves loss reductions comparable to those of the exact gradient.
\subsubsection{Descent directions}
To ensure the approximated gradient has a similar descent direction to the exact gradient, we compared their directions by measuring their angle. An angle below $90^\circ$ indicates the similarity of the descent direction. Fig.~\ref{fig:grad_compare} (b) shows the angle differences per frame and per batch (average of a certain number of frames). The angle is below $90^\circ$ for all tested batches and all tested frames. 
This angle alignment indicates that the approximated gradient is a descent direction for the corresponding loss.
\subsubsection{Computation time}
We compared the computation time to generate the approximated gradient and the exact gradient.
Fig.~\ref{fig:grad_compare} (c) compares the computation time for the Gradient Generator using the approximated gradient and the exact gradient for a single frame or for a batch of frames. The approximated gradient is more computationally efficient, $38\times$ faster than the exact gradient per frame and $72\times$ faster per batch.

Together, these results show that the approximated gradient achieves loss reductions comparable to those of the exact gradient while substantially reducing computation time by omitting differentiation through preceding optimization steps. The details of the test setups are provided in Appendix~\ref{app:grad_check}.


\subsection{End-to-End Training}
\label{sec:e2e_training}

This section introduces end-to-end training using the block Parameter Update described in Fig.~\ref{fig:algorithm_overview}. When performing the training for a large dataset, computing the gradient over the entire dataset (i.e., $\frac{dL(\boldsymbol{\theta})}{d\boldsymbol{\theta}_k}$ in \eqref{eq:grad_sum}) would require solving an OC problem for every training example at each iteration, which is computationally expensive. On the other hand, the gradient from a single scene--demonstration pair (i.e., $\displaystyle\frac{d\ell^{(s)}(\boldsymbol{\theta)}}{d\boldsymbol{\theta}_k}$) can vary substantially across scenes, leading to noisy parameter updates.
We therefore use mini-batches to reduce the variability of the gradient while keeping the computational cost manageable.
Algo.~\ref{alg:training} summarizes the end-to-end training by using the loss and gradients from the mini-batch.

\begin{cameoalgorithm}{End-to-end training of CAMEO}{alg:training}

\linespread{1.35}\small

\renewcommand{\algorithmicfor}{\textcolor{cameoblue}{\textbf{for}}}
\renewcommand{\algorithmicdo}{\textcolor{cameoblue}{\textbf{do}}}
\renewcommand{\algorithmicendfor}{\textcolor{cameoblue}{\textbf{end for}}}
\renewcommand{\algorithmicreturn}{\textcolor{cameoblue}{\textbf{return}}}

\begin{algorithmic}[1]
\STATE \textbf{Input:}
       $\mathcal{D}, \boldsymbol{\theta}_0, B, N_{\mathrm{train}},
        \{\eta_k\}_{k=0}^{N_{\mathrm{train}}-1}$
\STATE \textbf{Parameters:}
       $N_s, N_d, \lambda, \{\alpha_i\}_{i=1}^{N_d-1}$
\STATE \textbf{Initialization:} $\boldsymbol{\theta}_0$

\FOR{$k=0,\ldots,N_{\mathrm{train}}-1$}
    \STATE Sample a minibatch $\mathcal{B}_k$ of $B$ scene indices
           from $\{1,\ldots,S\}$.
    \FOR{each $s\in\mathcal{B}_k$}
        \STATE\label{line:read} Read $(\mathcal{I},\mathcal{E},\mathcal{N},
               \boldsymbol{x}_0)$ for scene $s$ from $\mathcal{D}$.
        \STATE\label{line:solve_u0} Solve for $\boldsymbol{U}^{(0,s)}(\boldsymbol{\theta}_k)$
               using Algo.~\ref{alg:oc_solver}.
        \STATE\label{line:rollout_xi} Roll out $\boldsymbol{\xi}^{(s)}(\boldsymbol{\theta}_k)$
               using \eqref{eq:optiOC_dynamics}.
        \STATE\label{line:evaluate_l} Evaluate $\ell^{(s)}(\boldsymbol{\theta}_k)$
               using \eqref{eq:loss}.
        \STATE\label{line:compute_dldtheta} Compute $\frac{d\ell^{(s)}(\boldsymbol{\theta}_k)}{d\boldsymbol{\theta}_k}$ or $\widehat{\frac{d\ell^{(s)}(\boldsymbol{\theta}_k)}{d\boldsymbol{\theta}_k}}$
               with the Gradient Generator in Algo.~\ref{alg:gradient_generator}.
    \ENDFOR
    \STATE\label{line:sum_grad} Aggregate the minibatch gradient
           $\frac{dL_{\mathcal{B}_k}}{d\boldsymbol{\theta}_k}$
           using \eqref{eq:minibatch_gradient}.
    \STATE Update $\boldsymbol{\theta}_{k+1}$ using $\frac{dL_{\mathcal{B}_k}}{d\boldsymbol{\theta}_k}$
           and step size $\eta_k$ as in \eqref{eq:gradient_descent}.
\ENDFOR
\STATE \algorithmicreturn{} $\boldsymbol{\theta}_{N_{\mathrm{train}}}$
\end{algorithmic}
\end{cameoalgorithm}

Training starts from the initial objective parameters
$\boldsymbol{\theta}_0$ and performs $N_{\mathrm{train}}$ parameter update iterations.
Let $B$ denote the mini-batch size. At training iteration $k$,
$B$ scene--demonstration pairs are sampled from the training dataset
$\mathcal{D}$. Let $\mathcal{B}_k$ denote the corresponding set of dataset
indices, where
\begin{equation}
\mathcal{B}_k\subseteq\{1,\ldots,S\},
\qquad
|\mathcal{B}_k|=B.
\end{equation}
For each $s\in\mathcal{B}_k$, line~\ref{line:read} in Algo.~\ref{alg:training} retrieves camera information $\mathcal{I}$, ego information $\mathcal{E}$, context input $\mathcal{N}$, and initial state $\boldsymbol{x}_0$.
Line~\ref{line:solve_u0} applies Algo.~\ref{alg:oc_solver} to scene $s$ using $\boldsymbol{\theta}_k$ to generate the control sequence $\boldsymbol{U}^{(0,s)}(\boldsymbol{\theta}_k)$ (Sampling-Based Optimization in Fig.~\ref{fig:algorithm_overview}). Line~\ref{line:rollout_xi} rolls out the trajectory
$\boldsymbol{\xi}^{(s)}(\boldsymbol{\theta}_k)$ using dynamics \eqref{eq:optiOC_dynamics} (Dynamics Rollout in Fig.~\ref{fig:algorithm_overview}).
Line~\ref{line:evaluate_l} computes the loss of scene $s$ by comparing the output trajectory with the corresponding demonstration using
\eqref{eq:loss} (Loss in Fig.~\ref{fig:algorithm_overview}). Line~\ref{line:compute_dldtheta} computes the gradient $\frac{d\ell^{(s)}(\boldsymbol{\theta}_k)}{d\boldsymbol{\theta}_k}$ for scene $s$ using the Gradient Generator.
The mini-batch loss is
\begin{equation}
\label{eq:minibatch_loss}
L_{\mathcal{B}_k}(\boldsymbol{\theta}_k)
=
\frac{1}{B}
\sum_{s\in\mathcal{B}_k}
\ell^{(s)}(\boldsymbol{\theta}_k).
\end{equation}

As in line~\ref{line:sum_grad}, the mini-batch gradient used for the parameter update
is computed as follows, where 
$\displaystyle \frac{dL_{\mathcal{B}_k}(\boldsymbol{\theta}_k)}{d\boldsymbol{\theta}_k}$
denotes either the exact gradient or its approximation,
\begin{equation}
\label{eq:minibatch_gradient}
\frac{dL_{\mathcal{B}_k}(\boldsymbol{\theta}_k)}
     {d\boldsymbol{\theta}_k}
=
\begin{cases}
\displaystyle
\frac{1}{B}\sum_{s\in\mathcal{B}_k}
\frac{d\ell^{(s)}(\boldsymbol{\theta}_k)}
     {d\boldsymbol{\theta}_k},
& \text{exact}, \\[10pt]
\displaystyle
\frac{1}{B}\sum_{s\in\mathcal{B}_k}
\widehat{\frac{d\ell^{(s)}(\boldsymbol{\theta}_k)}
             {d\boldsymbol{\theta}_k}},
& \text{approximated}.
\end{cases}
\end{equation}
This gradient is substituted for $\frac{dL(\boldsymbol{\theta_k})}{d\boldsymbol{\theta}_k}$ in the the gradient descent 
\eqref{eq:gradient_descent} to obtain $\boldsymbol{\theta}_{k+1}$, as shown in line 14 (Parameter Update in Fig.~\ref{fig:algorithm_overview}). Repeating this procedure over the training mini-batches jointly optimizes all components of the multimodal objective parameterized by $\boldsymbol{\theta}$ using the trajectory demonstrations.

To validate the proposed framework, Section~\ref{sec:app_manip} and Section~\ref{sec:app_driving} present how to deploy CAMEO in two applications: language-conditioned robotic manipulation and autonomous driving, respectively.

\section{Robotic Manipulation}
\label{sec:applications}
\label{sec:app_manip}

This section presents the application of CAMEO to language-conditioned robotic manipulation on the LIBERO benchmark \citep{liu2023libero}.
All experiments run on a workstation with an Intel Core i9-14900K CPU and 64~GB of memory. The training is on an RTX 5090 and deployments are on an RTX 4090 GPU.

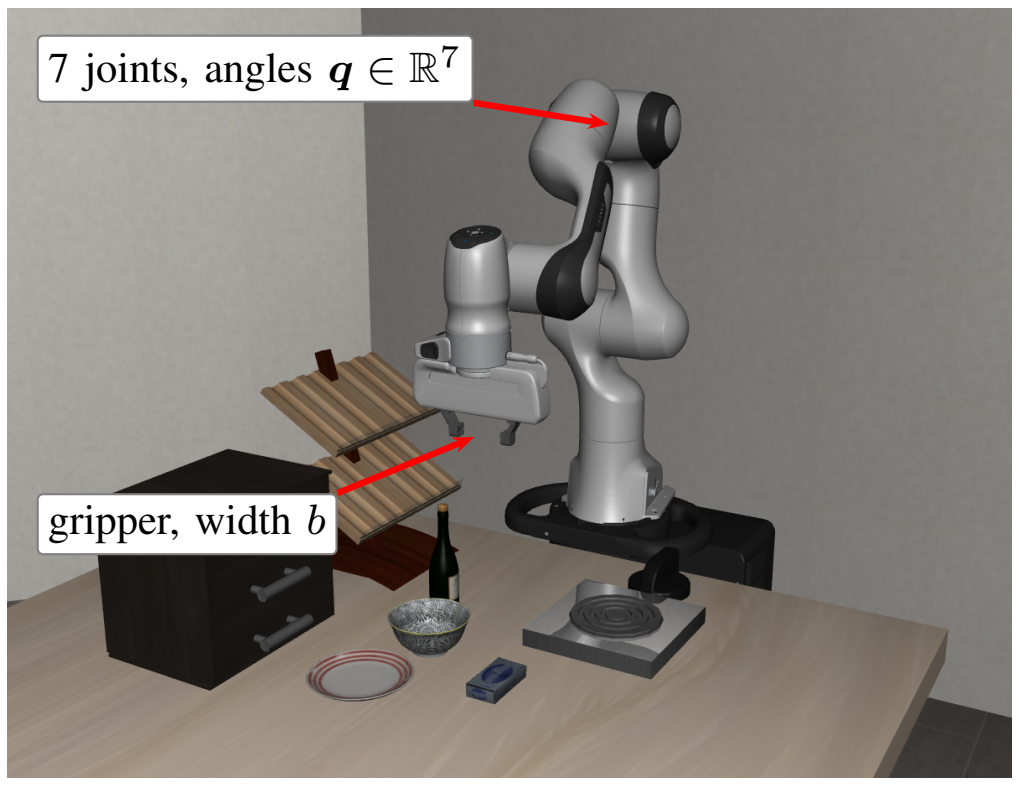
\begin{figure}
    \centering
    \begin{tikzpicture}
        \node[anchor=south west,inner sep=0] (img)
            {\includegraphics[
                width=0.75\columnwidth,
                trim={100bp 60bp 100bp 70bp},
                clip
            ]{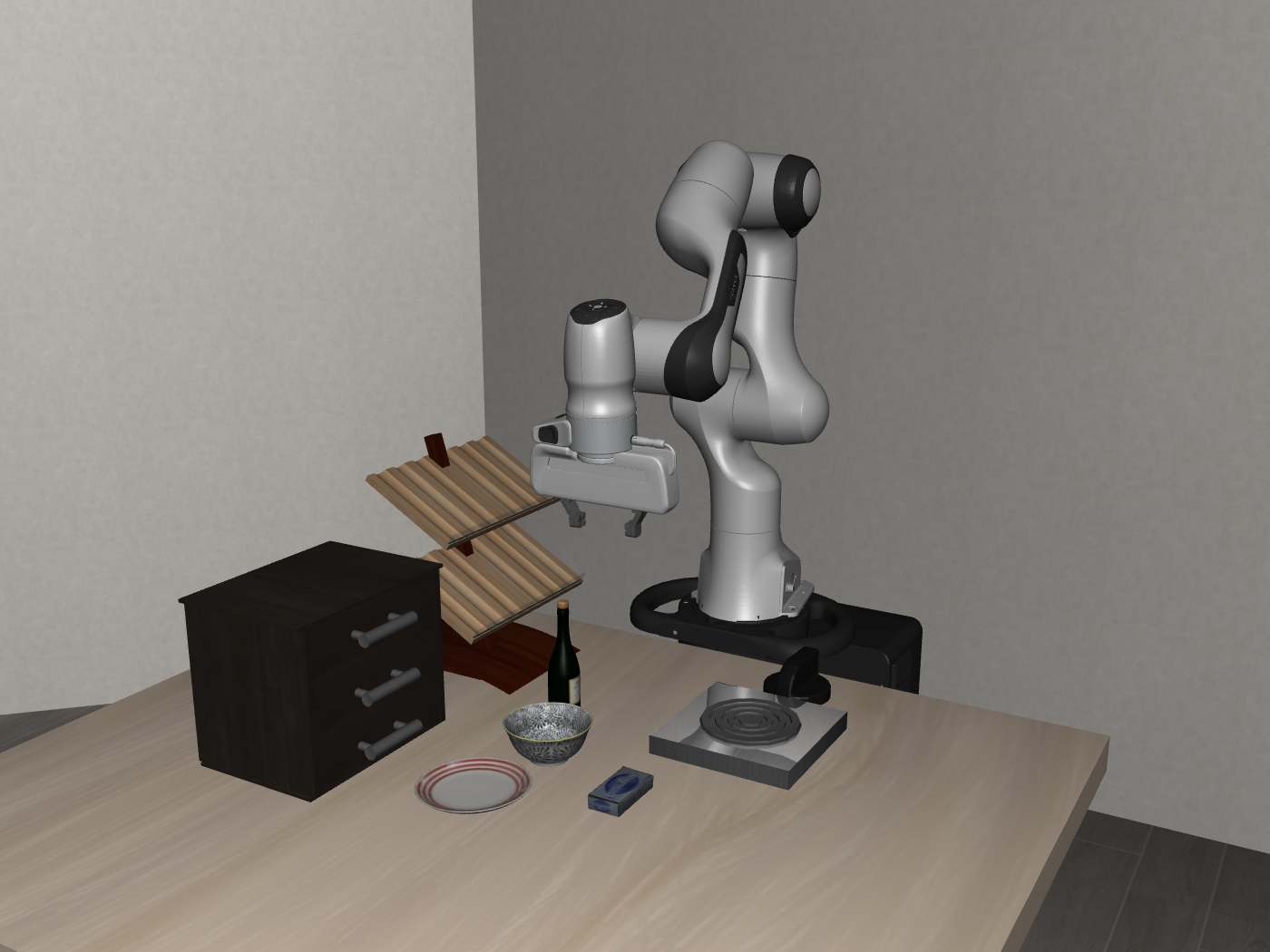}};
        \begin{scope}[x={(img.south east)},y={(img.north west)},
            lab/.style={draw=black!50,fill=white,rounded corners=1pt,
                inner sep=2pt,font=\footnotesize},
            arr/.style={-{Stealth[length=4pt]},
                line width=1.2pt,draw=red}]
            \node[lab,anchor=west] (q) at (0.03,0.92)
                {7 joints, angles $\boldsymbol{q}\in\mathbb{R}^{7}$};
            \draw[arr] (q.south east) -- (0.599,0.848);
            \node[lab,anchor=west] (b) at (0.03,0.33)
                {gripper, width $b$};
            \draw[arr] (b.north east) -- (0.465,0.443);
        \end{scope}
    \end{tikzpicture}
    \caption{A 7-degree-of-freedom Franka Panda arm.}
    \label{fig:arm_env}
\end{figure}

\providecommand{\expbox}[2]{%
  \par\smallskip\noindent
  \fcolorbox{red!60!black}{red!4}{\parbox{\dimexpr\linewidth-2\fboxsep-2\fboxrule\relax}{%
  \footnotesize\sffamily\textbf{\textcolor{red!60!black}{potential experiments: #1}}\\[1pt]#2}}%
  \par\smallskip}

\subsection{Experiment Setup}
The robot is a 7-degree-of-freedom Franka Emika Panda arm with a parallel-jaw
gripper, as shown in Fig.~\ref{fig:arm_env}.
We simulate the robot and its manipulation environment in
robosuite~\citep{zhu2020robosuite}, using MuJoCo~\citep{todorov2012mujoco}
as the physics engine. The camera images $\mathcal{I}$ are from two RGB
views from a third-person camera and a wrist-mounted camera; the
ego-information vector $\mathcal{E}$ contains the current joint
angles and gripper opening width; and the context input vector $\mathcal{N}$
represents a natural-language instruction. 

We use the four LIBERO datasets: LIBERO-Spatial,
LIBERO-Object, LIBERO-Goal, and LIBERO-10, each with $10$ tasks and $50$
teleoperated demonstrations per task. 

\begin{itemize}
    \item LIBERO-Spatial: focuses on spatial relationships, requiring the robot to select the correct object based on its location relative to other objects.
    \item LIBERO-Object: focuses on object identity, requiring the robot to recognize and manipulate different target objects while performing similar pick-and-place actions. 
    \item LIBERO-Goal: focuses on different task goals with the same objects and spatial arrangement, requiring the robot to perform different actions according to the instruction.
    \item LIBERO-10: focuses on longer manipulation tasks, requiring the robot to coordinate multiple skills and complete several stages of a task.
\end{itemize}
Demonstrations $0$--$47$ of every task are used for training and $48$--$49$ for
validation.

\subsection{Optimal Control System Definition}
The following kinematic model is used for the robotic arm. Let
$\boldsymbol{q}_t\in\mathbb{R}^{7}$ be the joint angle and $b_t$ the gripper
opening width. The end-effector pose relative to the robot's base is
described by the homogeneous transformation matrix
$\boldsymbol{T}_{E}(\boldsymbol{q})\in \mathrm{SE}(3)$, obtained
through forward kinematics~\citep{spong2020robot}:
\begin{equation}\label{eq:fk}
    \boldsymbol{T}_{E}(\boldsymbol{q})
    = \Big(\prod_{j=1}^{7}\boldsymbol{A}_{j}(q_{j})\Big)\boldsymbol{A}_{E}
    = \begin{bmatrix}
        \boldsymbol{R}_{E}(\boldsymbol{q})
        & \boldsymbol{p}_{E}(\boldsymbol{q})\\
        \boldsymbol{0}_{1\times 3} & 1
    \end{bmatrix},
\end{equation}
where $\boldsymbol{A}_{j}(q_j)\in \mathrm{SE}(3)$ maps coordinates
from link $j$ to link $j-1$.
The fixed transform $\boldsymbol{A}_{E}\in\mathrm{SE}(3)$ is a translation along the
axis of joint $7$ from link $7$ to the grasp point of the gripper, between the finger pads.
The rotation matrix $\boldsymbol{R}_{E}\in \mathrm{SO}(3)$ and
position vector $\boldsymbol{p}_{E}\in\mathbb{R}^{3}$
describe the end-effector orientation and position
relative to the robot's base, respectively. Assuming zero-order-hold is applied to control with time interval $\Delta t$, the discrete-time dynamics in 
\eqref{eq:optiOC_dynamics} are
\begin{equation}\label{eq:armdyn}
\begin{gathered}
    \boldsymbol{x}_t=\col\{\boldsymbol{q}_t,\,b_t\},
    \ 
    \boldsymbol{u}_t=\col\{\dot{\boldsymbol{q}}_t,\,u_{b,t}\},\\
    \boldsymbol{x}_{t+1}
    = \operatorname{clip}_{\mathcal{X}}\big(\boldsymbol{x}_t+\boldsymbol{B}\boldsymbol{u}_t\big),
    \boldsymbol{B}=\operatorname{diag}\{\Delta t\,\boldsymbol{I}_7,\,-c_b\},
\end{gathered}
\end{equation}
where $\dot{\boldsymbol{q}}_t$ is the joint-velocity control input, $u_{b,t}$ is the normalized gripper control input, and $c_b$ is a fixed gripper gain. The constraints
\eqref{eq:optiOC_constraints} and \eqref{eq:optiOC_terminal_constraints} are
\begin{equation}\label{eq:arm_constraints}
\begin{aligned}
    -\dot{\boldsymbol{q}}_{\max} \leq{}& \dot{\boldsymbol{q}}_t \leq \dot{\boldsymbol{q}}_{\max},
    & -1 \leq{}& u_{b,t} \leq 1, && t=0,\ldots,T-1,\\
    \boldsymbol{q}_{\min} \leq{}& \boldsymbol{q}_t \leq \boldsymbol{q}_{\max},
    & 0 \leq{}& b_t \leq b_{\max}, && t=1,\ldots,T,
\end{aligned}
\end{equation}
where $\dot{\boldsymbol{q}}_{\max},\boldsymbol{q}_{\min},\boldsymbol{q}_{\max}\in\mathbb{R}^{7}$
are the joint-velocity, minimum joint-angle, and maximum joint-angle limits, respectively; $b_{\max}$ is the maximum gripper
width. The vector inequalities hold element-wise. The first row of \eqref{eq:arm_constraints} defines
$\mathcal{U}$ and the second row defines $\mathcal{X}$.

In the LIBERO benchmark, the robot performs
language-conditioned manipulation tasks such as picking and placing
objects, opening drawers, and turning on a stove. These tasks involve
end-effector translation and rotation together with gripper control. To represent these motions in the objective, we define a seven-dimensional motion increment vector
$\boldsymbol{\zeta}_t\in\mathbb{R}^{7}$, which describes the pose difference
between consecutive end-effector configurations
$\boldsymbol{T}_{E}(\boldsymbol{q}_t)$ and
$\boldsymbol{T}_{E}(\boldsymbol{q}_{t+1})$ in $\mathrm{SE}(3)$,
together with the gripper control input:
\begin{equation}\label{eq:zeta}
    \boldsymbol{\zeta}_t
    =\begin{bmatrix}
      \big(\boldsymbol{p}_{E}(\boldsymbol{q}_{t+1})
      -\boldsymbol{p}_{E}(\boldsymbol{q}_{t})\big)
      \oslash\boldsymbol{c}_{p}\\
      \mathrm{Log}\big(
      \boldsymbol{R}_{E}^{\top}(\boldsymbol{q}_{t})
      \boldsymbol{R}_{E}(\boldsymbol{q}_{t+1})\big)
      \oslash\boldsymbol{c}_{r}\\
      u_{b,t}
    \end{bmatrix}.
\end{equation}
Here, $\boldsymbol{c}_{p},\boldsymbol{c}_{r}\in\mathbb{R}^{3}$
contain fixed normalization coefficients, and $\oslash$ denotes elementwise division.
The first three elements represent normalized translational displacement, and the next three represent normalized rotational error. The last element is the normalized gripper control input $u_{b,t}$, whose sign and magnitude specify the
direction and strength of the desired gripper actuation. In particular,
$\mathrm{Log}\big(\boldsymbol{R}_{E}^{\top}(\boldsymbol{q}_{t})
\boldsymbol{R}_{E}(\boldsymbol{q}_{t+1})\big)$
expresses the relative rotation between the two consecutive orientations
$\boldsymbol{R}_{E}(\boldsymbol{q}_t)$ and
$\boldsymbol{R}_{E}(\boldsymbol{q}_{t+1})$ on $\mathrm{SO}(3)$
as a three-dimensional rotation vector.

\begin{figure*}
    \centering
\includegraphics[width=\textwidth]{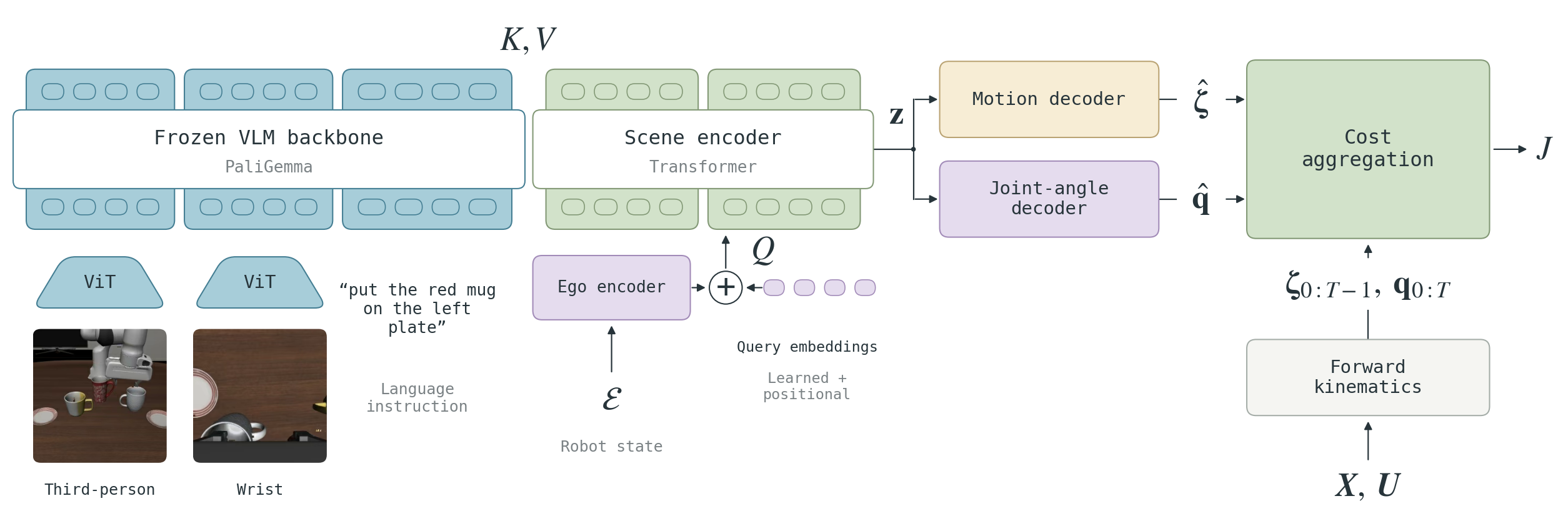}
    \caption{Multimodal objective for the manipulation tasks.}
    \label{fig:arm_model}
\end{figure*}

Fig.~\ref{fig:arm_model} shows the multimodal objective for manipulation. The Frozen VLM backbone uses the PaliGemma~\citep{beyer2024paligemma} vision-language backbone of $\pi_{0.5}$ to encode the third-person and wrist-camera images $\mathcal{I}$ and the language instruction $\mathcal{N}$. Its output tokens are linearly projected to width $d_p$.

The Ego encoder is a Multi-Layer Perceptron (MLP) that maps the current joint angles and gripper opening width in $\mathcal{E}$ to a $d$-dimensional vector. This vector is added to each query embedding at the plus node. The query embeddings combine learned vectors with positional encodings for the horizon steps.

The Scene encoder is a Transformer~\citep{vaswani2017attention} that takes the ego-conditioned embeddings as queries ($Q$) and the projected image-language tokens as keys and values ($K, V$). It produces scene tokens $\boldsymbol{z}\in\mathbb{R}^{T\times d}$, with one $d$-dimensional
token for each horizon step.

Two decoders (i.e., Motion decoder and Joint-angle decoder in Fig.\ref{fig:arm_model}) map the scene tokens to motion targets
$\hat{\boldsymbol{\zeta}}\in\mathbb{R}^{T\times7}$ and joint-angle targets
$\hat{\boldsymbol{q}}\in\mathbb{R}^{T\times 7}$ at each horizon step, respectively.
The motion decoder consists of a multilayer perceptron $\mathrm{MLP}_{\zeta}$ followed by a scaled hyperbolic tangent.
The joint-angle decoder consists of a multilayer perceptron $\mathrm{MLP}_{q}$ followed by a sigmoid and a mapping to the joint limits. The two decoders are given by: 
\begin{equation}\label{eq:arm_targets}
\begin{aligned}
    \hat{\boldsymbol{\zeta}}
    &= c_{\zeta} \cdot \tanh\big(\mathrm{MLP}_{\zeta}(\boldsymbol{z})\big),\\
    \hat{\boldsymbol{q}}
    &= \boldsymbol{q}_{\min}+(\boldsymbol{q}_{\max}-\boldsymbol{q}_{\min})\odot
       \mathrm{sigmoid}\big(\mathrm{MLP}_{q}(\boldsymbol{z})\big),
\end{aligned}
\end{equation}
where $c_{\zeta}>1$ is a fixed scaling factor.
The cost aggregation compares ($\boldsymbol{\zeta}_t$ and
$\boldsymbol{q}_t$) from the forward kinematics with the learned targets
$\hat{\boldsymbol{\zeta}}_t$ and $\hat{\boldsymbol{q}}_t$, encourages smooth movement in joint angles. The objective is 
\begin{align}
    J(\boldsymbol{\theta},\boldsymbol{U})
    ={}& \sum_{t=0}^{T-1}\Big(\omega_{\zeta}\big\|\boldsymbol{\zeta}_t-\hat{\boldsymbol{\zeta}}_t\big\|_2^2
    + \omega_{a}\big\|\boldsymbol{q}_{t}-\hat{\boldsymbol{q}}_t\big\|_2^2 \nonumber\\
    &+ \omega_{e}\big\|\boldsymbol{q}_{t+1}-\boldsymbol{q}_{t}\big\|_2^2\Big),
    \label{eq:armcost}
\end{align}
where $\omega_{\zeta},\omega_a,\omega_e>0$ are given weights; $\boldsymbol{\zeta}_t-\hat{\boldsymbol{\zeta}}_t$ measures
deviation from the learned motion increment target; $\boldsymbol{q}_t-\hat{\boldsymbol{q}}_t$
measures deviation from the learned joint-angle target; and $\boldsymbol{q}_{t+1}-\boldsymbol{q}_t$
is the joint angle change in two consecutive time steps.

\subsection{Normalized Control Sampling}
\label{sec:arm_norm}
To ensure comparable sampling scales across control inputs with different
physical units and admissible ranges, we sample the controls in normalized
coordinates.
At optimization step $i$, the $j$th normalized candidate control is sampled as
\begin{equation}\label{eq:arm_norm_sample}
    \hat{\boldsymbol{u}}_{j,t}^{(i)}
    =\operatorname{clip}_{[-1,1]^8}\left(
    \frac{\hat{\boldsymbol{u}}_t^{(i)}}{\sqrt{\bar{\alpha}_i}}
    +(1-\bar{\alpha}_i)\boldsymbol{\varepsilon}_{j,t}^{(i)}
    \right),
\end{equation}
where $\boldsymbol{\varepsilon}_{j,t}^{(i)}
\sim\mathcal{N}(\boldsymbol{0},\boldsymbol{I}_8)$,
$j=1,\ldots,N_s$, and $t=0,\ldots,T-1$.
Each normalized sample is converted to the physical control:
\begin{equation}\label{eq:arm_norm_map}
    \tilde{\boldsymbol{u}}_{j,t}^{(i)}
    =
    \frac{\boldsymbol{u}_{\max}+\boldsymbol{u}_{\min}}{2}
    +
    \frac{\boldsymbol{u}_{\max}-\boldsymbol{u}_{\min}}{2}
    \odot\hat{\boldsymbol{u}}_{j,t}^{(i)},
\end{equation}
where $\boldsymbol{u}_{\min},\boldsymbol{u}_{\max}\in\mathbb{R}^{8}$
are the lower and upper control limits, respectively; $\odot$ is the element-wise multiplication. For the manipulation system, the constraints in
\eqref{eq:arm_constraints} give
\[
    \boldsymbol{u}_{\min}
    =\col\{-\dot{\boldsymbol{q}}_{\max},-1\},
    \qquad
    \boldsymbol{u}_{\max}
    =\col\{\dot{\boldsymbol{q}}_{\max},1\}.
\]

\subsection{Training Setup}
The parameter $\boldsymbol{\theta}$ of objective function is trained by Algorithm~\ref{alg:training} with the
approximated gradient \eqref{eq:last_step_loss_gradient_expanded},
using AdamW~\citep{loshchilov2018decoupled}.

The loss in \eqref{eq:loss} is defined as
\begin{align}
    \ell^{(s)}(\boldsymbol{\theta})
    ={}& \frac{1}{T}\sum_{t=0}^{T-1}\Big(
    \big\|\boldsymbol{\zeta}_t-\boldsymbol{\zeta}^*_t\big\|_2
    + \nu_q\big\|\boldsymbol{q}_{t+1}-\boldsymbol{q}^*_{t+1}\big\|_2\Big),
    \label{eq:armloss}
\end{align}
where $\nu_q>0$ is a fixed weight,
$\boldsymbol{q}^*_{t}$ is the demonstrated joint angle from dataset, and
$\boldsymbol{\zeta}^*_t$ is computed from the demonstration by \eqref{eq:zeta}. $\boldsymbol{\zeta}_t-\boldsymbol{\zeta}_t^*$ and
$\boldsymbol{q}_{t+1}-\boldsymbol{q}_{t+1}^*$
measure motion increment error and joint-angle error relative to
the demonstration, respectively. 
Detailed settings are listed in Appendix~\ref{app:arm_params}.

\subsection{Closed-Loop Run-time Inference and
Execution}
\label{sec:arm_execution}

\begin{figure}
    \centering
    \includegraphics[width=\columnwidth]
        {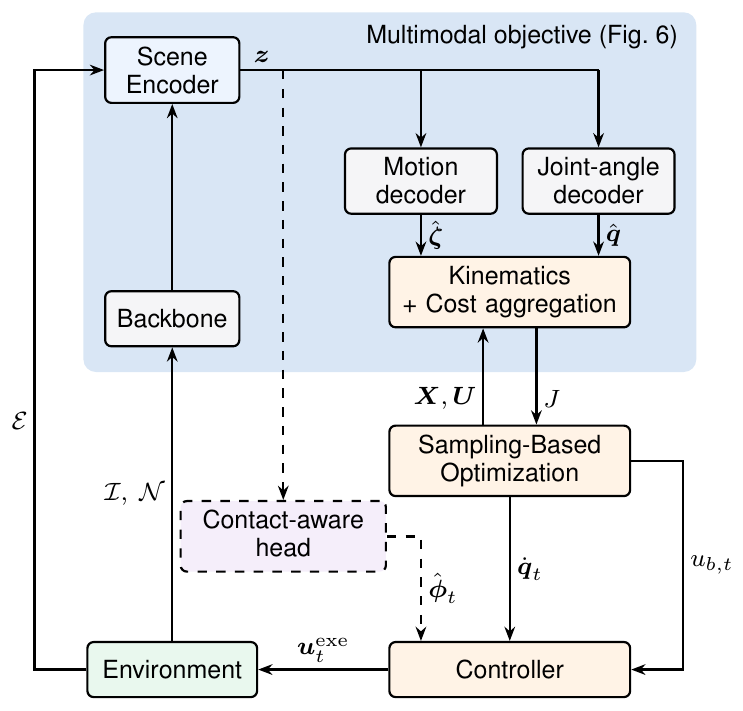}
    \caption{Closed-loop execution. The dashed branch is activated for contact-aware scenarios only. The blue dashed box encloses the multimodal objective of Fig.~\ref{fig:arm_model}. Sampling-Based Optimization evaluates each candidate through the Kinematics + Cost aggregation block.}
    \label{fig:arm_loop}
\end{figure}

\begin{figure}
    \centering
    \includegraphics[
        width=0.75\columnwidth,
        trim={31bp 25bp 13bp 11bp},
        clip
    ]{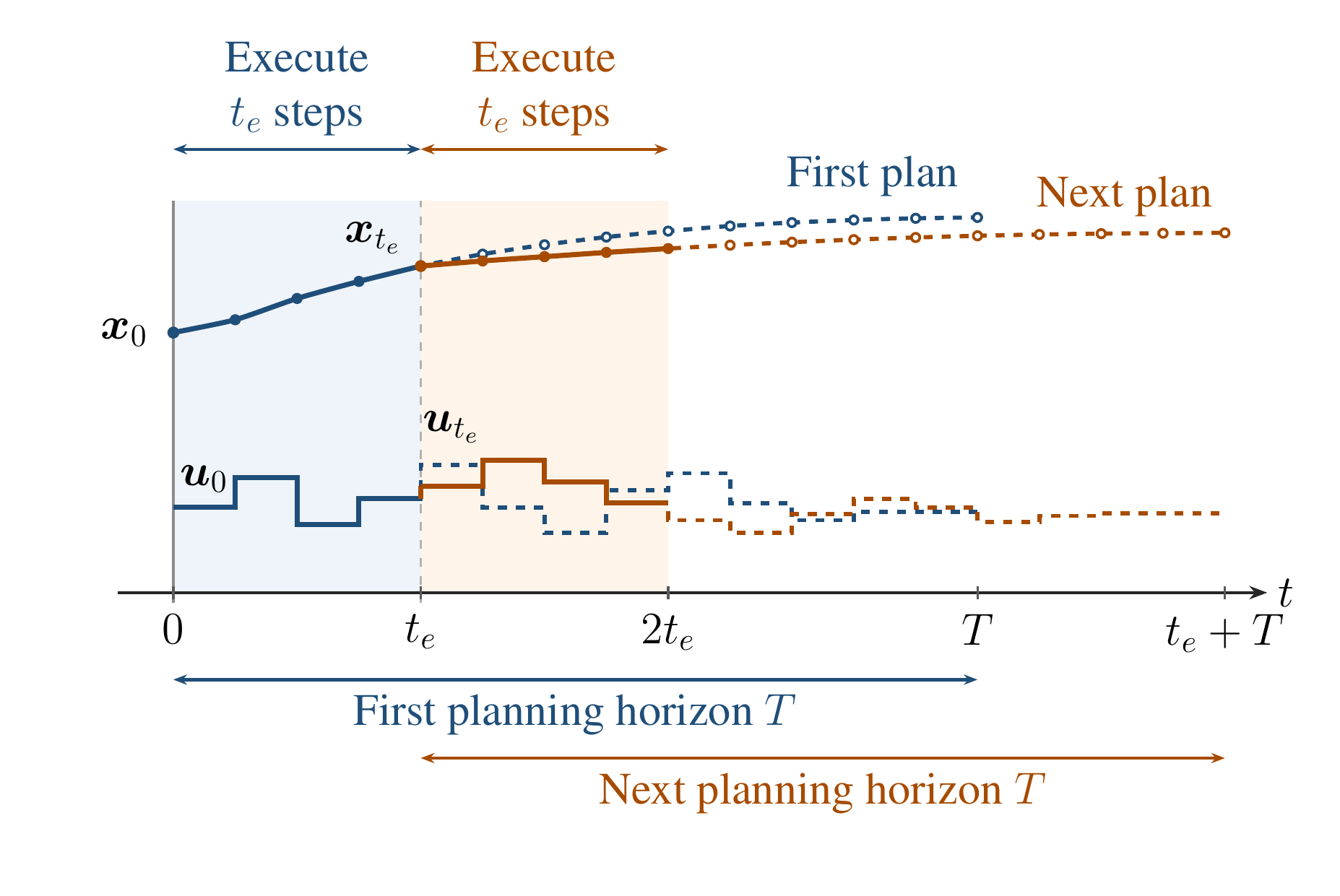}
    \caption{Closed-loop execution. Starting from $\boldsymbol{x}_0$,
    Sampling-Based Optimization plans a control trajectory of horizon $T$,
    and the first $t_e$ controls are executed. New observations are then
    collected at time $t_e$, and the measured state $\boldsymbol{x}_{t_e}$
    becomes the initial state for the next optimization.}
    \label{fig:receding_horizon_execution}
\end{figure}

Fig.~\ref{fig:arm_loop} shows the closed-loop execution of CAMEO.
At each planning update, the current camera images $\mathcal{I}$,
ego-information  $\mathcal{E}$, and context input $\mathcal{N}$ are encoded into
the scene tokens $\boldsymbol{z}$, and the motion and joint-angle decoders give
$\hat{\boldsymbol{\zeta}}$ and $\hat{\boldsymbol{q}}$ (Fig.~\ref{fig:arm_model}). Sampling-Based Optimization in Algorithm~\ref{alg:oc_solver} solves \eqref{eq:optiOC} to obtain joint-velocity and gripper control inputs. 
Fig.~\ref{fig:receding_horizon_execution} shows the robot executing the first $t_e<T$ control inputs in sequence through the controller until the next inference. After executing these controls, the camera images and ego information
are refreshed, and the next trajectory optimization starts from the newly
measured state.

The arm is driven by the joint torques
$\boldsymbol{\tau}_t\in\mathbb{R}^{7}$. A proportional--integral--derivative (PID) controller generates these torques from the joint-velocity tracking error,
\begin{equation}\label{eq:arm_pd}
\begin{aligned}
\boldsymbol{\tau}_t
={}&\boldsymbol{K}_{\mathrm{P},t}\big(\dot{\boldsymbol{q}}^{\mathrm{r}}_t-\dot{\boldsymbol{q}}^{\mathrm
{m}}_t\big)
+\boldsymbol{K}_{\mathrm{I}}\int_{\tilde{t} = 0}^{t}\big(\dot{\boldsymbol{q}}^{\mathrm{r}}_{\tilde{t}}-\dot{\boldsymbol{q}
}^{\mathrm{m}}_{\tilde{t}}\big)\,\mathrm{d}\tilde{t}\\
&+\boldsymbol{K}_{\mathrm{D}}\frac{\mathrm{d}}{\mathrm{d}t}\big(\dot{\boldsymbol{q}}^{\mathrm{r}}_t-\do
t{\boldsymbol{q}}^{\mathrm{m}}_t\big)
+\boldsymbol{\tau}^{\mathrm{g}}_t,
\end{aligned}
\end{equation}
where $\dot{\boldsymbol{q}}^{\mathrm{r}}_t$ and $\dot{\boldsymbol{q}}^{\mathrm{m}}_t$ are the reference
and measured joint velocities,
$\boldsymbol{K}_{\mathrm{P},t}$, $\boldsymbol{K}_{\mathrm{I}}$, and $\boldsymbol{K}_{\mathrm{D}}$ are
diagonal positive gain matrices, and $\boldsymbol{\tau}^{\mathrm{g}}_t$ is the gravity and Coriolis
compensation torque computed by the simulator from the measured joint state.
The integral starts at the beginning of each episode and is paused while $\boldsymbol{\tau}_t$ is clipped
to the actuator torque limits.
The proportional gain $\boldsymbol{K}_{\mathrm{P},t}$ takes a larger value near contact, as described
below;
$\boldsymbol{K}_{\mathrm{I}}$ and $\boldsymbol{K}_{\mathrm{D}}$ are fixed.
The joint-velocity controller used here generates tracking torque from
the velocity error. When contact blocks the gripper, the demonstrated joint velocities can be close to zero even though the arm is exerting force. Using these velocities directly as references yields a small velocity error and therefore insufficient torque to maintain contact.
The kinematic model~\eqref{eq:armdyn} captures the arm motion but
omits this contact effort.
We therefore construct the reference joint velocities
$\dot{\boldsymbol{q}}^{\mathrm{r}}_t$ from two components: 1) the joint velocities planned by the sampling-based optimizer to track the desired arm configuration, 2) a learned velocity correction that accounts for the effort needed to maintain contact, as shown by the dashed branch in Fig.~\ref{fig:arm_loop}.

A contact-aware head, i.e., $\gamma \cdot \mathrm{MLP}_{\phi}$, where $\gamma>0$ is a given gain, is added to provide joint-velocity control corrections. With the objective parameters $\boldsymbol{\theta}$
fixed, this decoder is trained by minimizing
\begin{equation}\label{eq:arm_phi_loss}
    \ell_{\phi}^{(s)}
    =\frac{1}{|\mathcal{M}|}
    \sum_{t\in\mathcal{M}}
    \left\|
    \mathrm{MLP}_{\phi}(\boldsymbol{z})_t
    -\boldsymbol{\phi}^{*}_t
    \right\|^2_2,
\end{equation}
where $\boldsymbol{z}$ denotes the scene tokens from the multimodal objective; $\mathrm{MLP}_{\phi}(\boldsymbol{z})_t$ predicts additional joint-velocity control; and $\mathcal{M}$ contains the demonstration.
$\boldsymbol{\phi}^{*}_t$ is training target of the additional joint-velocity control computed from
\begin{equation}\label{eq:arm_phi}
    \boldsymbol{\phi}^*_t
    =\beta\,
    \frac{\boldsymbol{q}^{\mathrm{free}}_{t+1}
          -\boldsymbol{q}^*_{t+1}}{\Delta t}.
\end{equation}
where $\Delta t$ is the time step; $\beta>0$ is a fixed prescribed
scaling coefficient; $\boldsymbol{q}^*_{t+1}$ is the joint angles at
time $t+1$ in the demonstration, with contacts present.
To obtain $\boldsymbol{q}^{\mathrm{free}}_{t+1}$, we start from the same
state at time $t$ and apply the same control over $\Delta t$ with
contacts disabled. Their difference represents the additional joint angle displacement needed to generate force during contact.

During execution, SBO generates the planned control
$\dot{\boldsymbol{q}}_t$ and $u_{b,t}$.
The contact-aware layer provides the correction $\hat{\boldsymbol{\phi}}_t$. 
This raises the velocity reference so that, when contact slows the
arm, the velocity error in \eqref{eq:arm_pd} and hence the torque are larger.
The controller adds the two and clips the sum to the joint velocity limit in Table~\ref{tab:arm_params}, which gives the
reference joint velocity of \eqref{eq:arm_pd},
\begin{equation}\label{eq:arm_qexe}
  \dot{\boldsymbol{q}}^{\mathrm{r}}_t
  =\operatorname{clip}_{[-\dot{\boldsymbol{q}}_{\max},\dot{\boldsymbol{q}}_{\max}]}\big(\dot{\boldsymbol{q}}_t+\hat{
\boldsymbol{\phi}}_t\big),
\end{equation}
converts it into the joint torques $\boldsymbol{\tau}_t$ by \eqref{eq:arm_pd},
with $\boldsymbol{q}^{\mathrm{d}}_t$ its time integral from the initial joint
angles, and maps the gripper control input:
\begin{equation}\label{eq:arm_exec}
  \boldsymbol{u}^{\mathrm{exe}}_t
  =\col\big\{\boldsymbol{\tau}_t,\ \operatorname{sign}(u_{b,t})\big\},
\end{equation}
where
$\operatorname{sign}(u_{b,t})$ opens ($-1$) or closes ($+1$) the gripper.
During contact, contact forces can resist the robot's planned motion. The joint-velocity controller generates tracking torques from the difference between the commanded and measured joint velocities, scaled by its proportional gain. With a small gain, these torques may be insufficient to follow the planned motion against contact forces, causing the gripper to deviate from the planned trajectory during grasping or pushing.
We therefore activate a larger gain $\boldsymbol{K}_{\mathrm{P},t}$ in \eqref{eq:arm_pd} using two indicators of possible contact. The first is a change in $\operatorname{sign}(u_{b,t})$, indicating a switch between opening and closing the gripper. The larger gain is used at that step and for a fixed number of subsequent steps. The second is a predicted correction $\hat{\boldsymbol{\phi}}_t$ with at least one component whose magnitude exceeds a prescribed threshold. 
The controller gains, the number of subsequent steps, and the threshold are listed in Table~\ref{tab:arm_params}.

\subsection{Training convergence}
\begin{figure}
    \centering
    \includegraphics[width=\columnwidth]{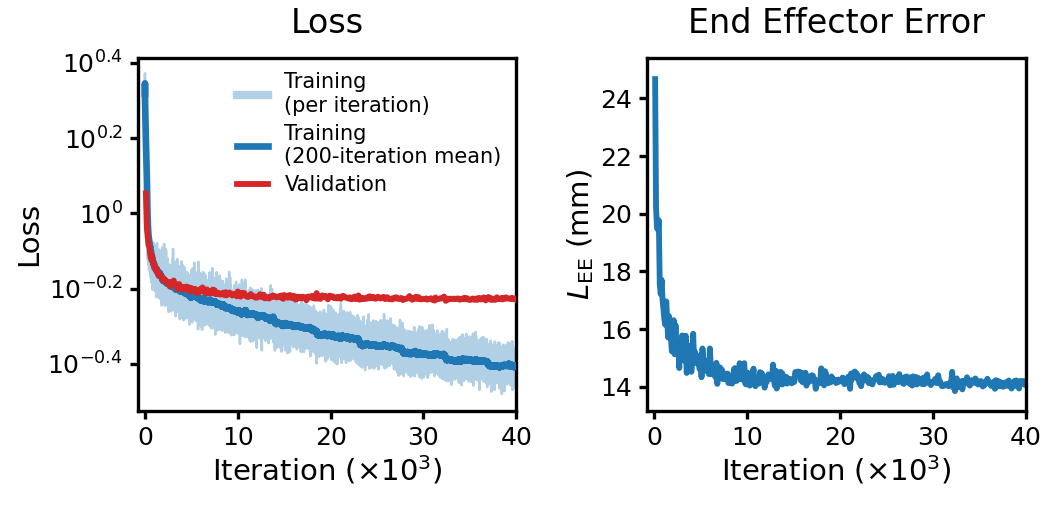}
    \caption{Training/Validation Loss and end-effector error.}
    \label{fig:arm_curve}
\end{figure}

Fig.~\ref{fig:arm_curve} shows the loss and the end-effector error over the training. Two sets of frames are used: the
mini-batch $\mathcal{B}_k$ of $B=64$ training frames drawn at iteration $k$,
and a fixed validation set $\mathcal{V}$ of $2{,}560$ frames, $64$ per task
drawn once from the validation demonstrations $48$--$49$. 

The training loss is the average of mini-batch loss $L_{\mathcal{B}_k}$ over the most recent $200$ iterations:
\begin{equation}\label{eq:arm_trailing_mean}
    \bar{L}_k=\frac{1}{m_k}\sum_{j=k-m_k+1}^{k}L_{\mathcal{B}_j},
    \quad m_k=\min(k,200).
\end{equation}
The validation loss is the same expression
\eqref{eq:minibatch_loss} with the mini-batch $\mathcal{B}_k$ replaced by
$\mathcal{V}$, i.e.\ the average of \eqref{eq:armloss} over the $2{,}560$
validation frames, computed every $100$ iterations without the initial-state
noise used in training. 

The end-effector error is computed on the validation set $\mathcal{V}$ every $100$ iterations. It compares the planned and demonstrated end-effector position. The end-effector error is computed as:
\begin{equation}\label{eq:arm_ee}
    L_{\mathrm{EE}}(\boldsymbol{\theta})
    =\frac{1}{|\mathcal{V}|}\sum_{s\in\mathcal{V}}\frac{1}{T}\sum_{t=1}^{T}
    \big\|\boldsymbol{p}_{E}(\boldsymbol{q}^{(s)}_t)
    -\boldsymbol{p}_{E}(\boldsymbol{q}^{*(s)}_t)\big\|_2.
\end{equation}

\subsection{Experiment Results}

\subsubsection{Success Rate}
Table~\ref{tab:arm_compare} compares the results of CAMEO with and without the contact-aware head. It shows that adding the contact-aware head increases the overall success rate from $91.10\%$ to $96.75\%$. This result supports the benefit of using the contact-aware head to provide additional torque to maintain contact for manipulation tasks. For example, when opening a drawer in LIBERO-Goal, the contact-aware head helps maintain contact with the handle and generate the pulling force needed to overcome resistance.
Fig.~\ref{fig:arm_keyframes} shows examples from different LIBERO datasets.

\begin{table}[t]
\centering
\begin{threeparttable}
\caption{Effect of the contact-aware head on CAMEO's LIBERO success rates}
\label{tab:arm_compare}
\small
\setlength{\tabcolsep}{6pt}
\renewcommand{\arraystretch}{1.15}
\begin{tabular}{lcc}
\toprule
\textbf{Suite} & \textbf{Without head}
               & \textcolor{cameoblue}{\textbf{With head}} \\
\midrule
\multicolumn{3}{l}{\emph{Success rate (\%)}} \\
LIBERO-Spatial & 98.0 & \textbf{98.4} \\
LIBERO-Object  & 97.8 & \textbf{98.4} \\
LIBERO-Goal    & 75.8 & \textbf{95.2} \\
LIBERO-10      & 92.8 & \textbf{95.0} \\
\midrule
\rowcolor{cameotint}
Overall           & 91.10 & \textbf{96.75} \\
\midrule
Tunable params.$^{\dagger}$ & 28.9M & 33.1M \\
\bottomrule
\end{tabular}
\begin{tablenotes}[flushleft]
\footnotesize
\item[$\dagger$] Excludes the frozen backbone.
\end{tablenotes}
\end{threeparttable}
\end{table}

\begin{figure*}
    \centering
    \setlength{\tabcolsep}{2pt}
    \begin{tabular}{@{}r@{\hspace{4pt}}c@{}}
    \rotatebox{90}{\parbox{2.3cm}{\centering\scriptsize (a) LIBERO-Spatial}} &
    \includegraphics[width=0.8\textwidth]{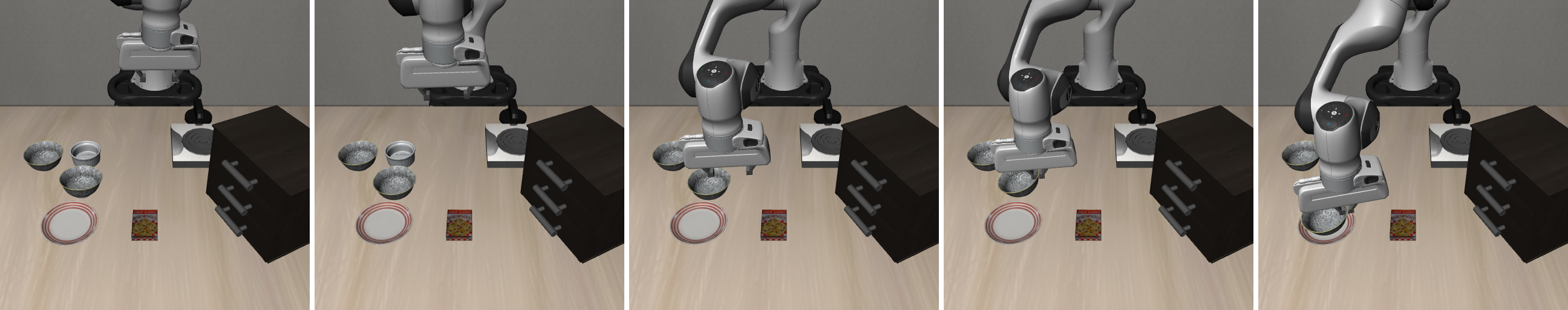}\\
    \rotatebox{90}{\parbox{2.3cm}{\centering\scriptsize (b) LIBERO-Object}} &
    \includegraphics[width=0.8\textwidth]{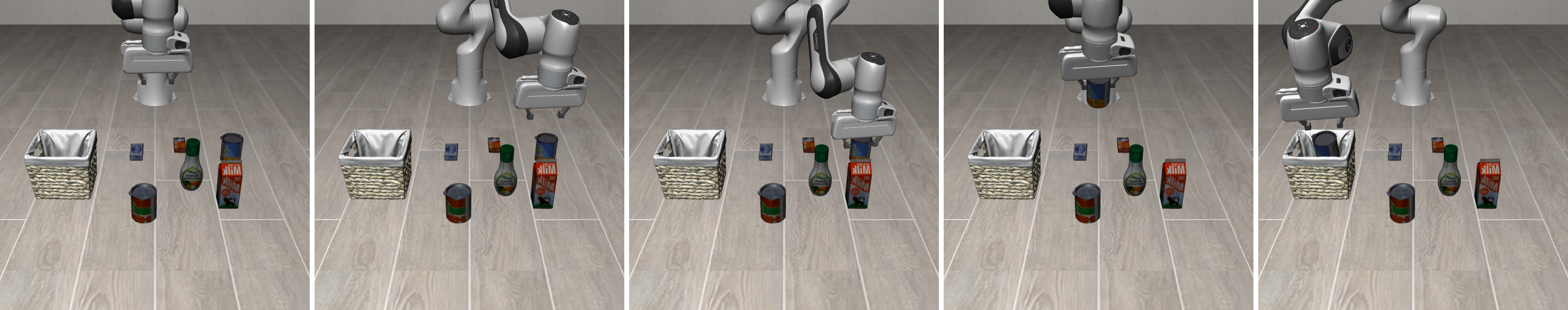}\\
    \rotatebox{90}{\parbox{2.3cm}{\centering\scriptsize (c) LIBERO-Goal}} &
    \includegraphics[width=0.8\textwidth]{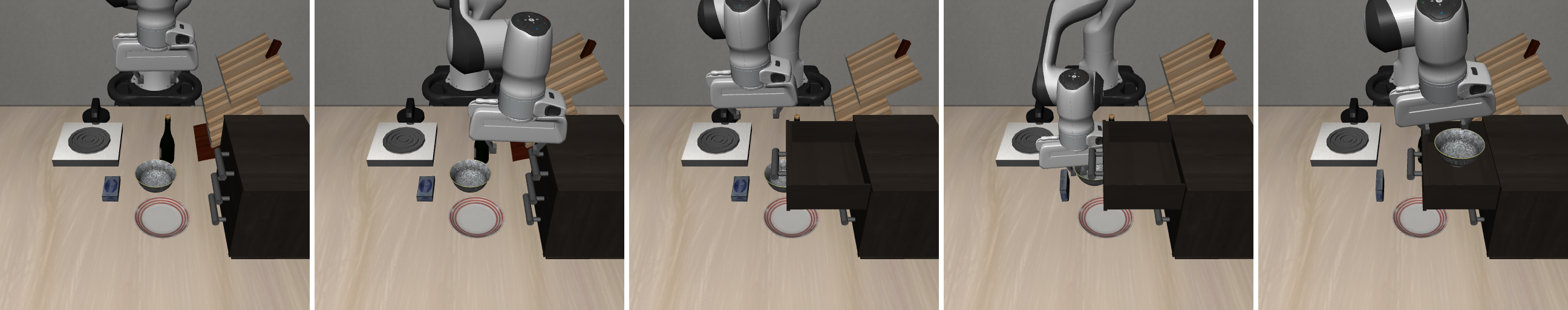}\\
    \rotatebox{90}{\parbox{2.3cm}{\centering\scriptsize (d) LIBERO-10}} &
    \includegraphics[width=0.8\textwidth]{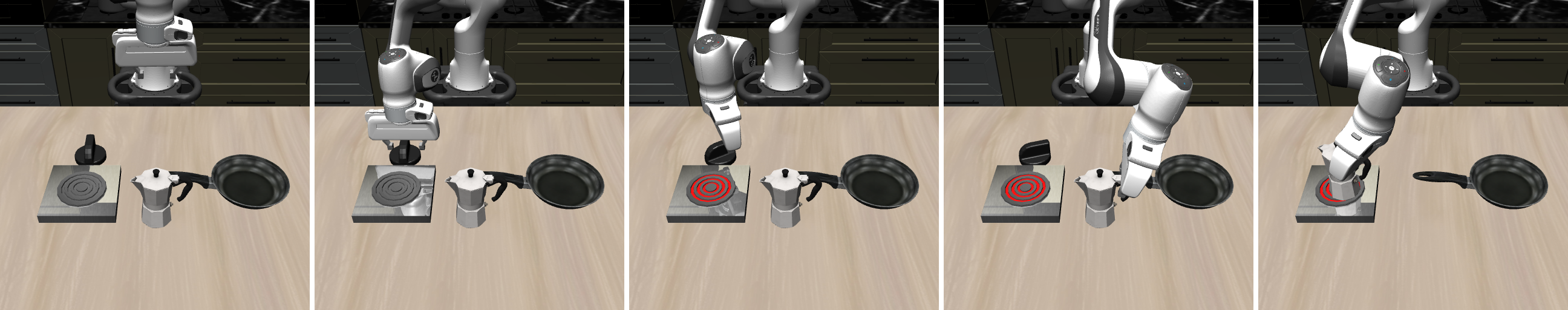}
    \end{tabular}
    \caption{Key frames of successful closed-loop episodes of CAMEO with
    contact-aware execution. (a)~``pick up the black bowl
    between the plate and the ramekin and place it on the plate''. (b)~``pick up
    the alphabet soup and place it in the basket''. (c)~``open the top drawer and
    put the bowl inside''. (d)~``turn on the stove and put the moka pot on it''.}
    \label{fig:arm_keyframes}
\end{figure*}

Table~\ref{tab:arm_vla} compares the success rate of CAMEO with two well-known methods, $\pi_{0.5}$ \citep{black2025pi05} and OpenVLA-OFT \citep{kim2025fine}. Each method runs
the same $2{,}000$ episodes across four LIBERO datasets. CAMEO achieves a mean success rate comparable to (slightly above) those of $\pi_{0.5}$ and
OpenVLA-OFT with a significantly smaller number of parameters (7.7\% of $\pi_{0.5}$ and 19.7\% of OpenVLA-OFT) and additional benefits, such as better constraint compliance, greater computational efficiency, and zero-shot adaptability to varying constraints, which will be further discussed in the following sections.

\begin{table}
\centering
\begin{threeparttable}
\caption{Success rates on the LIBERO benchmark. Bold indicates
the best result on each row}
\label{tab:arm_vla}
\small
\setlength{\tabcolsep}{4pt}
\renewcommand{\arraystretch}{1.15}
\begin{tabular}{@{}l >{\columncolor{cameotint}}c cc@{}}
\toprule
\textbf{Suite}
  & \textcolor{cameoblue}{\textbf{CAMEO}}
  & $\pi_{0.5}$ & OpenVLA-OFT \\
\midrule
\multicolumn{4}{@{}l}{\emph{Success rate (\%)}} \\
LIBERO-Spatial & \textbf{98.4}  & 97.6          & 97.0  \\
LIBERO-Object  & \textbf{98.4}           & 98.2 & 97.4  \\
LIBERO-Goal    & 95.2           & \textbf{98.4} & 97.8  \\
LIBERO-10      & \textbf{95.0}  & 90.4          & 94.4  \\
\midrule
Mean           & \textbf{96.75} & 96.15         & 96.65 \\
\midrule
Tunable params.$^{\dagger}$ & \textbf{33.1M} & 430M & 168M \\
\bottomrule
\end{tabular}
\begin{tablenotes}[flushleft]
\footnotesize
\item[$\dagger$] Excludes the frozen backbone.
\end{tablenotes}
\end{threeparttable}
\end{table}

\subsubsection{Constraint Compliance}
We evaluate constraint compliance using the Franka Panda end-effector
velocity and acceleration limits \citep{franka_fci} in Table~\ref{tab:arm_params} of Appendix~\ref{app:arm_params}.
$\pi_{0.5}$ and OpenVLA-OFT produce end-effector pose increments, while CAMEO produces joint velocities. We convert them to end-effector velocities and accelerations before checking these limits.
The end-effector velocity of a joint-velocity control input is given by the Jacobian of
the forward kinematics \eqref{eq:fk}. Let $\dot{\boldsymbol{p}}_t,\boldsymbol{\omega}_t\in\mathbb{R}^{3}$
denote the end-effector linear and angular velocities, respectively. The end-effector motion is given by
\begin{equation}\label{eq:arm_twist}
    \col\{\dot{\boldsymbol{p}}_t,\boldsymbol{\omega}_t\}
    =\boldsymbol{\mathcal{J}}(\boldsymbol{q}_t)\,\dot{\boldsymbol{q}}^{\mathrm{r}}_t,
\end{equation}
where $\boldsymbol{\mathcal{J}}=\col\{\boldsymbol{\mathcal{J}}_p,\boldsymbol{\mathcal{J}}_r\}\in\mathbb{R}^{6\times7}$ is the end-effector Jacobian. $\boldsymbol{\mathcal{J}}_p \in\mathbb{R}^{3\times7}$ maps joint velocities to the end-effector linear velocity and $\boldsymbol{\mathcal{J}}_r \in\mathbb{R}^{3\times7}$ map joint velocities to the end-effector angular velocity. Both are computed from the forward kinematics in \eqref{eq:fk}. $\pi_{0.5}$ and OpenVLA-OFT produce end-effector pose increments, which are tracked by the operational-space controller in robosuite~\citep{zhu2020robosuite}. Their control inputs lie in $[-1,1]$ and are scaled to a position increment $\Delta\boldsymbol{p}_t$ and a rotation-vector increment $\Delta\boldsymbol{r}_t$, where $\dot{\boldsymbol{p}}_t=\Delta\boldsymbol{p}_t/\Delta t$ and $\boldsymbol{\omega}_t=\Delta\boldsymbol{r}_t/\Delta t$. For all three methods, the accelerations are computed as $\ddot{\boldsymbol{p}}_t=(\dot{\boldsymbol{p}}_t-\dot{\boldsymbol{p}}_{t-1})/\Delta t$ and $\dot{\boldsymbol{\omega}}_t=(\boldsymbol{\omega}_t-\boldsymbol{\omega}_{t-1})/\Delta t$.

Table~\ref{tab:arm_feasible} reports the feasibility of the same episodes reported in Table~\ref{tab:arm_vla}, with respect to the end-effector velocity and acceleration limits, which reflects how well the planned trajectories consider the robot's physical execution capability.
For each inference (per inference), we check the end-effector velocity and acceleration along the inferred trajectory before controller execution. The inference is feasible only if both remain within their limits at every time step. An episode (per episode) is feasible when all of its time steps are feasible. CAMEO keeps every inferred trajectory within the limits, whereas the inferred trajectories of $\pi_{0.5}$ and OpenVLA-OFT exceed them in $35.60\%$ and $25.25\%$ of the episodes, respectively.
The two methods' infeasible trajectories indicate that their planning doesn't consider the robot's physical capability and kinematic limitations. Therefore, this phenomenon leads to mismatches between the planned and executed trajectories, which are reflected in Table~\ref{tab:arm_plan_meas}.

\begin{table}[t]
\centering
\begin{threeparttable}
\caption{Kinematic feasibility of inferred trajectories (\%).}
\label{tab:arm_feasible}
\small
\setlength{\tabcolsep}{4pt}
\renewcommand{\arraystretch}{1.12}
\begin{tabular}{lcc}
\toprule
\textbf{Method} & \textbf{Per inference} & \textbf{Per episode} \\
\midrule
\rowcolor{cameotint}
\textcolor{cameoblue}{\textbf{CAMEO}}
  & \textbf{100.00} & \textbf{100.00} \\
$\pi_{0.5}$ & 96.19 & 64.40 \\
OpenVLA-OFT & 96.64 & 74.75 \\
\bottomrule
\end{tabular}
\end{threeparttable}
\end{table}

\begin{table}
\centering
\begin{threeparttable}
\caption{Executed end-effector motion relative to the plan per
control step (mean $\pm$ STD)}
\label{tab:arm_plan_meas}
\footnotesize
\setlength{\tabcolsep}{2pt}
\renewcommand{\arraystretch}{1.18}
\newcommand{\msd}[2]{#1\mathord{\pm}#2}
\begin{tabular}{lcccc}
\toprule
& \multicolumn{2}{c}{\textbf{Translation}}
& \multicolumn{2}{c}{\textbf{Rotation}} \\
\cmidrule(lr){2-3}\cmidrule(lr){4-5}
\textbf{Method} & \begin{tabular}{@{}c@{}}Difference\\(\% of plan) $\downarrow$\end{tabular} & Offset (mm)
$\downarrow$
              & \begin{tabular}{@{}c@{}}Difference\\(\% of plan) $\downarrow$\end{tabular} & Offset
($^\circ$) $\downarrow$ \\
\midrule
\rowcolor{cameotint}
\textcolor{cameoblue}{\textbf{CAMEO}}
& $\mathbf{\msd{13.7}{19.3}}$ & $\mathbf{\msd{0.8}{0.9}}$
& $\mathbf{\msd{21.1}{22.8}}$ & $\mathbf{\msd{0.16}{0.19}}$ \\
$\pi_{0.5}$
& $\msd{78.8}{9.3}$  & $\msd{24.3}{11.3}$
& $\msd{81.0}{11.7}$ & $\msd{1.99}{1.60}$ \\
OpenVLA-OFT
& $\msd{78.4}{9.1}$  & $\msd{24.1}{11.1}$
& $\msd{81.3}{12.7}$ & $\msd{1.77}{1.50}$ \\
\bottomrule
\end{tabular}
\end{threeparttable}
\end{table}

Table~\ref{tab:arm_plan_meas} evaluates how closely the measured
end-effector motion follows the motion predicted by CAMEO or requested
by the baselines at each control step. Translation and rotation are
evaluated separately using the $2$-norm of the motion difference,
normalized by the $2$-norm of the predicted or requested motion and
expressed as a percentage. CAMEO has mean relative errors of $13.7\%$
in translation and $21.1\%$ in rotation, compared with approximately
$79\%$ and $81\%$, respectively, for $\pi_{0.5}$ and OpenVLA-OFT.
For the baselines, the end-effector travels less than $25\%$ of the
requested distance on average, indicating that the requested motion
substantially exceeds the motion realized during execution.
These results show better alignment between CAMEO's kinematic rollout
and the measured motion, allowing its plan to provide a more reliable
estimate of how far the end-effector will move over each control
interval.

\begin{figure}
    \centering
    \includegraphics[width=\columnwidth]{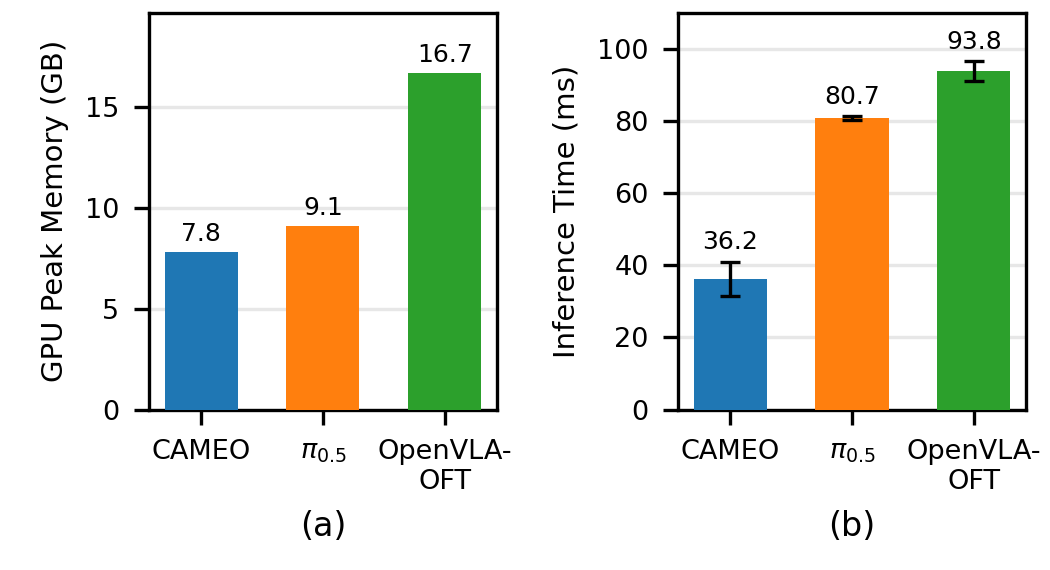}
    \caption{Peak memory usage and computation time comparison. The error bars indicate the standard deviation.}
    \label{fig:arm_compute}
\end{figure}

\subsubsection{Computation Cost}
Fig.~\ref{fig:arm_compute} lists the computational cost of one inference at deployment, tested on an NVIDIA RTX~4090 GPU. The memory is the peak GPU memory in use during inference. The inference time is the average over $1{,}000$ inferences.
In all 3 methods, CAMEO requires the least memory and the smallest inference time. 
CAMEO’s mean inference time of $36.2$ ms is equivalent to an inference frequency of $27.6$ Hz, which is $2.2$ and $2.6$ times faster than those of $\pi_{0.5}$ and OpenVLA-OFT, and it uses $14\%$ and $53\%$ less memory.

The existing hybrid method PDP~\citep{jin2020pontryagin} uses mixed second derivatives of the Hamiltonian with respect to the state or control and the objective parameters. Explicitly storing these derivatives can be costly for a multimodal objective function. For the multimodal objective with $28.9$ million parameters, the corresponding dense derivative blocks contain approximately $7.4$ billion entries and require $59.2$~GB of memory per training frame in double precision. 
For training with one batch of $64$ frames, PDP would require approximately $3.79$~TB of memory in double precision, not to mention the remaining gradient computations. Thus, PDP's paradigm makes it infeasible to adopt a multimodal objective function in the training stage.
CAMEO avoids forming these dense blocks through the proposed Gradient Generator, and only requires $5.75$~GB of GPU memory.
The combination of SBO and Gradient Generator makes offline training and online inference computationally efficient.

\subsubsection {Zero-shot Adaptability to Varying Constraints without Retraining}

To verify CAMEO's adaptability, we evaluate CAMEO with varying constraints, including different control limits and obstacle avoidance, without retraining the multimodal objective function and vision-language backbone.

\begin{figure}
    \centering
    \includegraphics[width=\columnwidth]
        {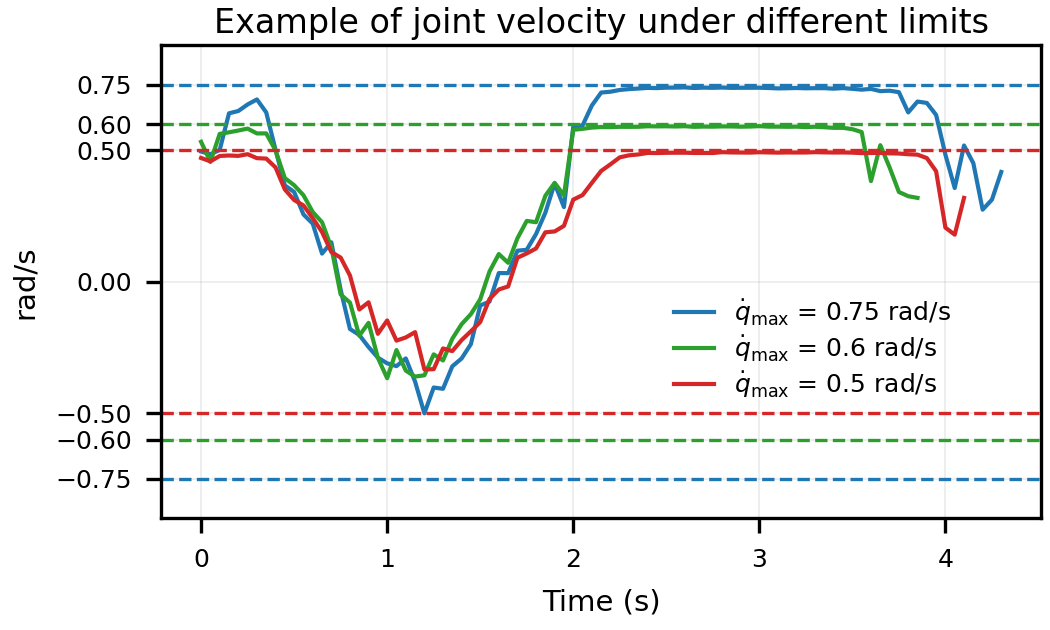}
    \caption{Example of measured joint velocity under different limits. The dashed lines represent the limits.}
    \label{fig:arm_vlim_case}
\end{figure}

\textbf{Different Control Limits:}
We conduct the experiment with different joint-velocity limits $\dot{\boldsymbol{q}}_{\max}$ in \eqref{eq:arm_constraints}.
Table~\ref{tab:arm_vlim} shows the percentage of  trajectories that satisfy constraints or succeed in the $2{,}000$ episodes of
Table~\ref{tab:arm_vla}. All three cases yield 100\%
constraint compliance, with similar success rates between $96.20\%$ and
$96.75\%$, using the same trained objective function. Figure.~\ref{fig:arm_vlim_case} shows an example of measured joint velocity under different limits.

\begin{table}
\centering
\begin{threeparttable}
\caption{Planned trajectories with different joint-velocity limits}
\label{tab:arm_vlim}
\small
\setlength{\tabcolsep}{4pt}
\renewcommand{\arraystretch}{1.15}
\begin{tabular}{lccc}
\toprule
\textbf{Joint-velocity limit}
& \textbf{0.75 rad/s} & \textbf{0.6 rad/s}
& \textbf{0.5 rad/s} \\
\midrule
Constraint compliance (\%) & 100 & 100 & 100 \\
Success rate (\%)             & 96.75 & 96.20 & 96.55 \\
\bottomrule
\end{tabular}
\end{threeparttable}
\end{table}

\textbf{Obstacle avoidance:} 
A thin wall, which never appears during training, is placed as an obstacle in $50$ LIBERO-Object scenes.
The wall’s pose
is given to SBO, which adds a barrier penalty to the candidate weights in \eqref{eq:weights}.
For candidate $j$ at step $i$, let $d_{j,t}^{(i)}$ be the smallest distance at time $t$ between the wall and the arm, the gripper, and the held object, computed by the forward kinematics \eqref{eq:fk} from the joint angles of its rolled-out trajectory; $d_{j,t}^{(i)} \leq 0$ when there is a collision.
The barrier penalty is defined as
\begin{equation}\label{eq:arm_obs}
  P_j^{(i)}=\sum_{t=1}^{T}\rho\log\Big(1+\exp\big((d_{\mathrm{m}}-d_{j,t}^{(i)})/\rho\big)\Big).
\end{equation}
Note that $\rho\log\Big(1+\exp\big((d_{\mathrm{m}}-d_{j,t}^{(i)})/\rho\big)\Big)$ is a smooth approximation of the distance indicator function $\max(0,d_{\mathrm{m}}-d_{j,t}^{(i)})$.
$P_j^{(i)}$ increases as the robot approaches the wall, and $P_j^{(i)}$ is near zero when the distance exceeds the margin $d_{\mathrm{m}}$. $\rho>0$ defines the shape of the smooth approximation.
The multimodal objective function $J_j^{(i)}(\boldsymbol{\theta})$ in \eqref{eq:weights} is replaced by a new cost function $\hat{J}_j^{(i)}$ with normalization and the additional barrier penalty:
\begin{equation}
\hat{J}_j^{(i)} \triangleq \mathcal{Z}_j(\{J_j^{(i)}\}_{j=1}^{N_s})+\mathcal{Z}_j(\{P_j^{(i)}\}_{j=1}^{N_s}),
\end{equation}
where $\mathcal{Z}_j(\{J_j^{(i)}\}_{j=1}^{N_s})$ and $\mathcal{Z}_j(\{P_j^{(i)}\}_{j=1}^{N_s})$ denotes the normalization of candidate $j$'s original cost $J_j^{(i)}$ and additional barrier penalty $P_j^{(i)}$ over the distribution $\{J_j^{(i)}\}_{j=1}^{N_s}$ and $\{P_j^{(i)}\}_{j=1}^{N_s}$, respectively.
Given an arbitrary set of sample candidates $\{J_j^{(i)}\}_{j=1}^{N_s}$ at optimization step $i$, the normalization for candidate $j$ is defined by
\begin{equation}\label{eq:zscore}
\begin{aligned}
&\mathcal{Z}_j(\{J_j^{(i)}\}_{j=1}^{N_s}) \triangleq \frac{J_j^{(i)}-\mu^{(i)}}{\sigma^{(i)}},\\
&\mu^{(i)} \triangleq \frac{1}{N_s}\sum_{k=1}^{N_s}J_k^{(i)}, \ 
\sigma^{(i)} \triangleq \sqrt{\frac{ \sum_{k=1}^{N_s} \big(J_k^{(i)}-\mu^{(i)}\big)^2 }{N_s-1}},
\end{aligned}
\end{equation}
where $\mu^{(i)}$ and $\sigma^{(i)}$ denote the mean and sample variance of the candidates $\{J_j^{(i)}\}_{j=1}^{N_s}$.
The values of $d_{\mathrm{m}}$ and $\rho$ are listed in Table~\ref{tab:arm_params}.

Table~\ref{tab:arm_obstacle} summarizes the comparison of three methods on the same $50$ scenes, where collision with the wall needs to be avoided. Given the proposed method but without the barrier penalty, the robot (or the object) hits the wall in $86.0\%$ of the episodes, with a success rate of $26.0\%$. 
After applying the barrier penalty as part of the objective function (without retraining), collisions drop to $6.0\%$, and the success rate rises to $92.0\%$. The success rates of $\pi_{0.5}$ and OpenVLA-OFT (both $40.0\%$) are lower than CAMEO's.
Fig.~\ref{fig:arm_obstacle} demonstrates an example of the same episode for all methods.
This result indicates good adaptability of CAMEO for new task specifications without retraining, by applying customized analytical terms to the trained multimodal objective function.

To summarize, across the four LIBERO datasets, CAMEO generates manipulation trajectories that satisfy the velocity and acceleration constraints in all $2{,}000$ episodes. In addition, the robot's measured translation and rotation at each control step follow CAMEO's plan more closely than those of $\pi_{0.5}$ and OpenVLA-OFT. Adding the contact-aware head during closed-loop execution improves CAMEO's overall success rate from $91.10\%$ to $96.75\%$. This success rate was comparable to those of $\pi_{0.5}$ and OpenVLA-OFT, while CAMEO uses fewer trainable parameters, runs inference faster, and requires less peak GPU memory. CAMEO also adapts zero-shot to new constraints at deployment without retraining the multimodal objective. It maintains a success rate above $96\%$ under tighter joint-velocity limits. In scenes with a new obstacle that doesn't exist during training, an analytical and interpretable barrier penalty is added to the trained multimodal objective function at deployment, and the robot can complete the tasks without colliding with the obstacle in 92\% of the scenes.

\begin{table}
\centering
\begin{threeparttable}
\caption{Effect of the collision penalty on LIBERO-Object}
\label{tab:arm_obstacle}
\small
\setlength{\tabcolsep}{2.5pt}
\renewcommand{\arraystretch}{1.15}
\begin{tabular}{lcc}
\toprule
\textbf{Method} & \textbf{Success (\%)} $\uparrow$
                & \textbf{Collision (\%)} $\downarrow$ \\
\midrule
CAMEO w/o barrier penalty & 26.0 & 86.0 \\
\rowcolor{cameotint}
\textcolor{cameoblue}{\textbf{CAMEO w/ barrier penalty}}
                      & \textbf{92.0} & \textbf{6.0} \\
\addlinespace[3pt]
$\pi_{0.5}$           & 40.0 & 76.0 \\
OpenVLA-OFT           & 40.0 & 82.0 \\
\bottomrule
\end{tabular}
\end{threeparttable}
\begin{tablenotes}[flushleft]
\footnotesize
\item Note that success rate and collision rate are not necessarily correlated.
\end{tablenotes}
\end{table}

\begin{figure*}
\centering
\setlength{\tabcolsep}{2pt}
\begin{tabular}{@{}r@{\hspace{4pt}}c@{}}
\rotatebox{90}{\parbox{2.3cm}{\centering\scriptsize (a) CAMEO w/o penalty}} &
\includegraphics[width=0.8\textwidth]{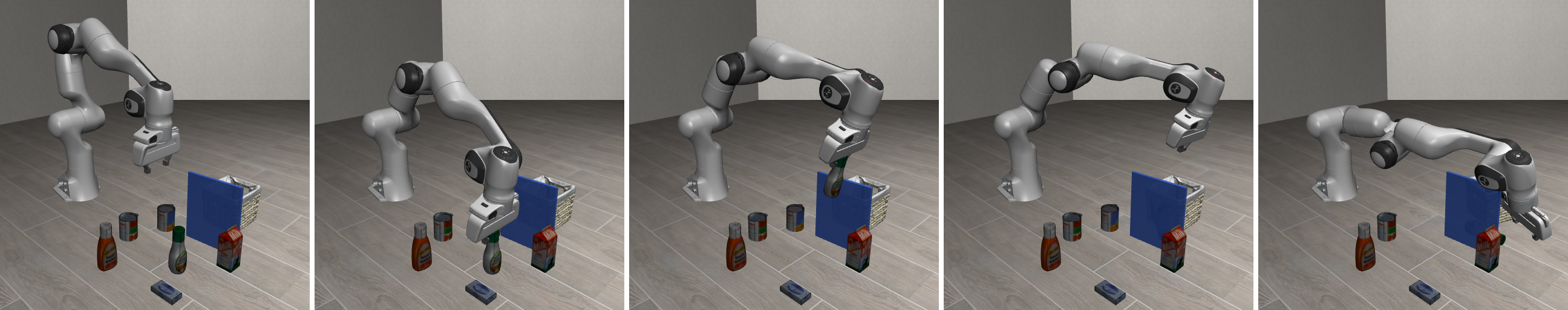}\\
\rotatebox{90}{\parbox{2.3cm}{\centering\scriptsize (b) \textbf{CAMEO w/ penalty}}} &
\includegraphics[width=0.8\textwidth]{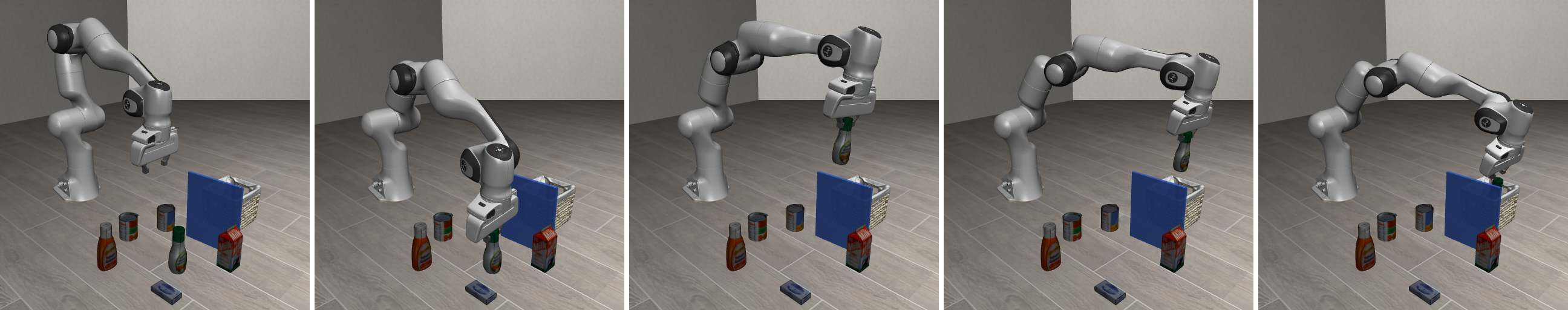}\\
\rotatebox{90}{\parbox{2.3cm}{\centering\scriptsize (c) $\pi_{0.5}$}} &
\includegraphics[width=0.8\textwidth]{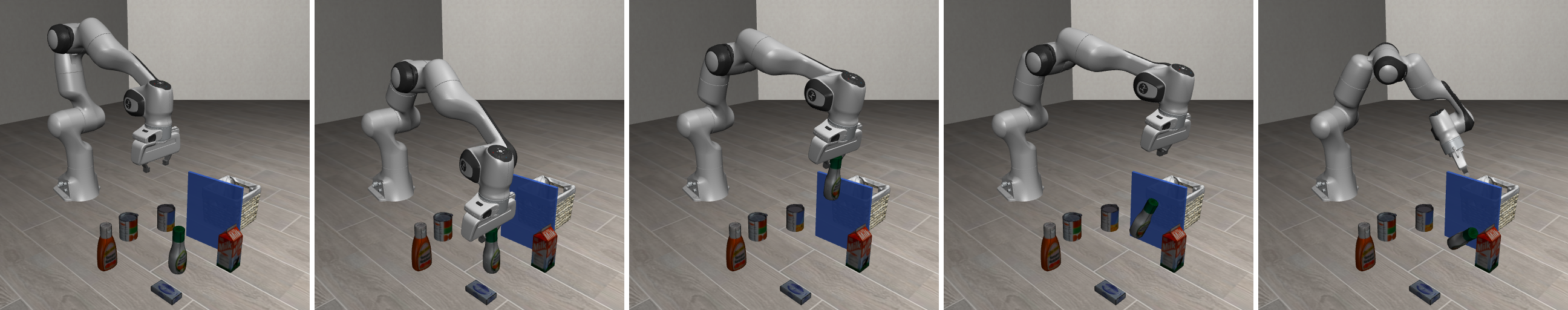}\\
\rotatebox{90}{\parbox{2.3cm}{\centering\scriptsize (d) OpenVLA-OFT}} &
\includegraphics[width=0.8\textwidth]{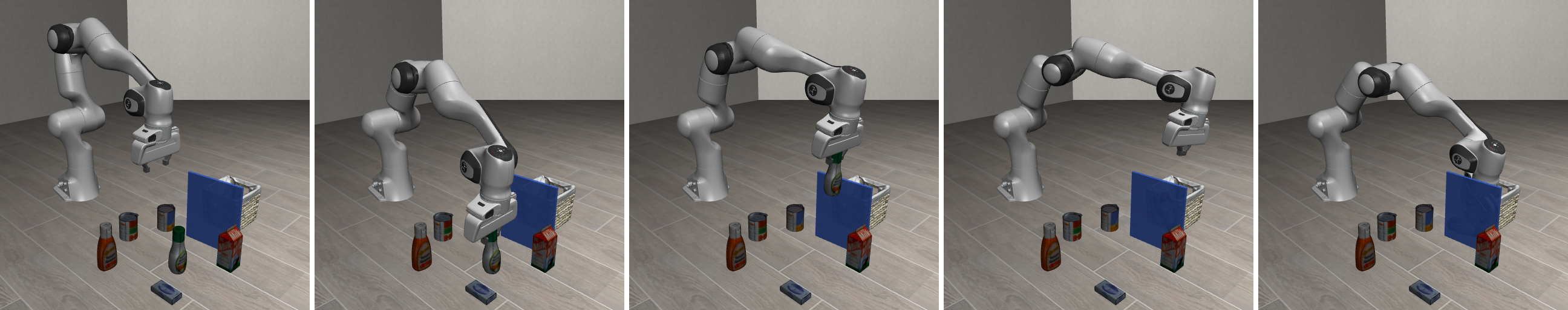}
\end{tabular}
\caption{Key frames of the same closed-loop episode for all methods on ``pick
up the salad dressing and place it in the basket'' with a wall across the
carry path. (a)~Without the obstacle penalty, the bottle hits the top of
the wall and fails. (b)~With the penalty, the arm lifts the bottle over
the wall and places it in the basket. (c)~$\pi_{0.5}$, the bottle hits
the wall and fails. (d)~OpenVLA-OFT, the bottle hits the wall and fails
behind the wall.}
\label{fig:arm_obstacle}
\end{figure*}

\section{Autonomous Driving}
\label{sec:app_driving}

This section presents the application of CAMEO to autonomous driving on the Waymo Open Dataset \citep{xu2026wod}.
All experiments run on a workstation with an Intel Core i9-14900K CPU and 64~GB of memory, with an RTX 5090 GPU.

\subsection{Experiment Setup}

We use the Waymo Open Dataset for end-to-end driving
(WOD-E2E)~\citep{xu2026wod} to train and evaluate CAMEO. The camera images $\mathcal{I}$ are three RGB views from the
front-left, front, and front-right cameras; the ego-information vector
$\mathcal{E}$ contains the past $16$ states, consisting of position,
velocity, and acceleration sampled at $4$~Hz; and the context input vector
$\mathcal{N}$ contains a route command (left, straight, or right)
together with the current velocity and acceleration.
Each demonstration provides the vehicle positions over the next $T=20$
steps with a control period
$\Delta t=0.25$~s, giving a $5$~s horizon.

\subsection{Optimal Control System Definition}
The following kinematic bicycle model is used for the vehicle. Let
$(p^x_t,p^y_t)$ be the vehicle position, $\psi_t$ the heading,
$v_t$ the longitudinal velocity, and $\delta_t$ the steering angle at time $t$.
Assuming zero-order-hold is applied to control with time interval $\Delta t$, the discrete-time dynamics in 
\eqref{eq:optiOC_dynamics} are
\begin{equation}\label{eq:bicycle}
\begin{gathered}
    \boldsymbol{x}_t=\col\{p^x_t,p^y_t,\psi_t,v_t,\delta_t\},
    \qquad
    \boldsymbol{u}_t=\col\{a_t,\dot{\delta}_t\},\\
    \boldsymbol{x}_{t+1}
    = \boldsymbol{x}_t + \Delta t
    \begin{bmatrix}
      v_t\cos\psi_t\\ v_t\sin\psi_t\\ (v_t/b)\tan\delta_t\\ a_t\\ \dot{\delta}_t
    \end{bmatrix},
\end{gathered}
\end{equation}
where $\boldsymbol{x}_t\in\mathbb{R}^{5}$ and
$\boldsymbol{u}_t\in\mathbb{R}^{2}$ are the state and control, respectively;
$a_t$ and $\dot{\delta}_t$ are the acceleration and steering-rate control inputs, respectively; and $b$ is the wheelbase. All states are expressed in the
vehicle frame at the current time. The initial state for OC system \eqref{eq:optiOC} is 
$\boldsymbol{x}_0=\col\{0,0,0,v_0,\delta_0\}$, where $v_0$ is the initial longitudinal velocity and $\delta_0$ is estimated from the initial velocity and
acceleration. This is an approximation of the vehicle model since the wheelbase $b$ and the initial steering angle $\delta_0$ are estimated
values. The constraints in
\eqref{eq:optiOC_constraints} are
\begin{equation}\label{eq:car_constraints}
\begin{gathered}
    a_{\min}\leq a_t\leq a_{\max},\qquad
    -\dot{\delta}_{\max}\leq\dot{\delta}_t\leq\dot{\delta}_{\max},\\
    t=0,\ldots,T-1,
\end{gathered}
\end{equation}
where $a_{\min},a_{\max}$ are the minimum and maximum acceleration limits,
respectively; and
$\dot{\delta}_{\max}$ is the steering-rate limit. These limits define
$\mathcal{U}$, and their values are listed in Appendix~\ref{app:ad_params}.
The similar normalized control sampling as in Section~\ref{sec:arm_norm} is applied, with
\eqref{eq:car_constraints} gives
\[
  \boldsymbol{u}_{\min}=\col\{a_{\min},-\dot{\delta}_{\max}\},\qquad
  \boldsymbol{u}_{\max}=\col\{a_{\max},\dot{\delta}_{\max}\}.
\]

\begin{figure*}
\centering
\includegraphics[width=0.9\textwidth]{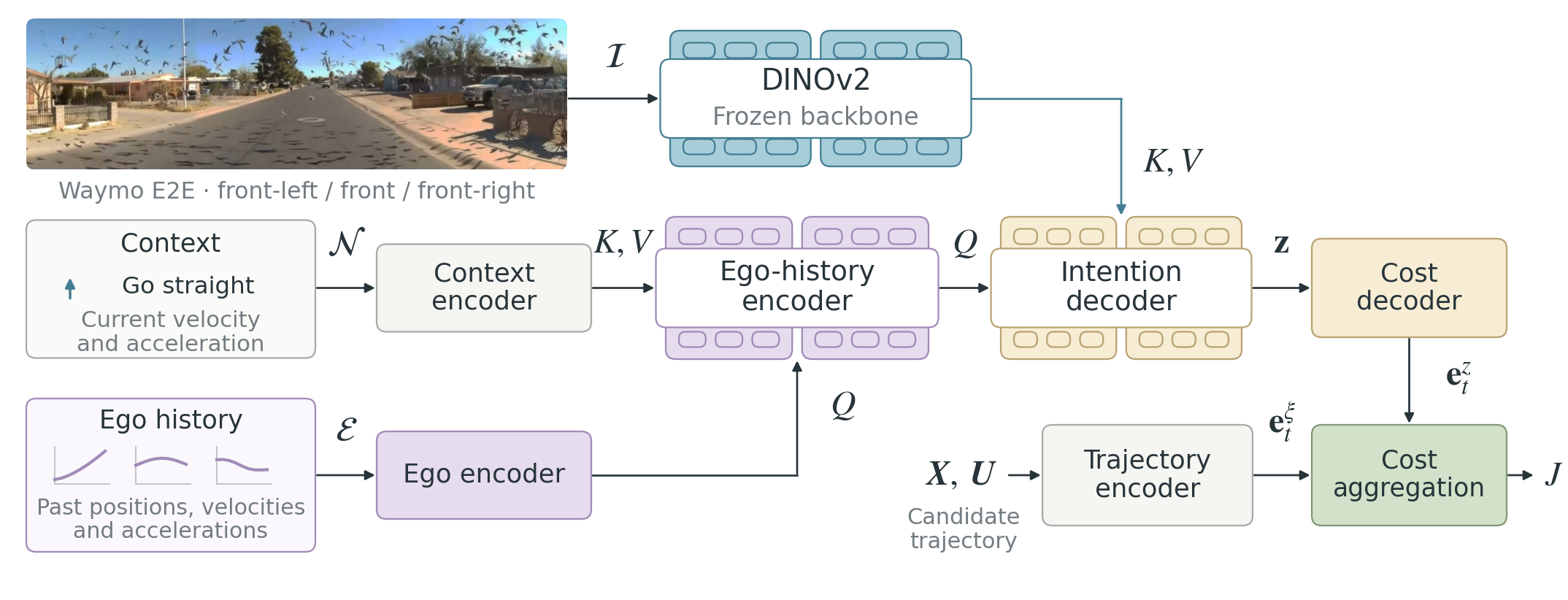}
\caption{Multimodal objective for autonomous driving.}
\label{fig:ad_model}
\end{figure*}

Fig.~\ref{fig:ad_model} shows the multimodal objective for autonomous
driving. The frozen DINOv2~\citep{oquab2024dinov2} backbone encodes the
stitched front-left, front, and front-right camera images $\mathcal{I}$
into image tokens. These tokens are linearly projected to width
$d_{\mathcal{I}}$ and supplied to the Intention decoder as keys and
values ($K, V$).

The Ego encoder is an MLP that maps the past positions, velocities,
and accelerations in $\mathcal{E}$ to $T$ query tokens of width
$d_{\mathcal{E}}$, one for each future horizon step. Positional
encodings are added to these tokens. The Context encoder is another
MLP that maps the route command and current velocity and acceleration
in $\mathcal{N}$ to a $d_{\mathcal{N}}$-dimensional context embedding,
shared across the horizon.

The Ego-history encoder uses residual cross-attention
blocks~\citep{vaswani2017attention}, with the ego-information tokens
as queries ($Q$) and the context embedding as keys and values ($K,V$).
The Intention decoder uses the same type of blocks, taking the
Ego-history encoder outputs as queries and the projected image tokens
as keys and values. It produces scene tokens
$\boldsymbol{z}\in\mathbb{R}^{T\times d_{\mathrm{scene}}}$, where
$d_{\mathrm{scene}}$ is the width of each scene token.

To make the objective reflect the driving task, we compare the candidate
trajectory with the scene information in a learned feature space. We define
$\boldsymbol{\xi}_t
=\col\{\boldsymbol{x}_{t+1},\boldsymbol{u}_t\}\in\mathbb{R}^{7}$.
The Trajectory encoder $\mathrm{MLP}_{\xi}$ and Cost decoder $\mathrm{MLP}_{z}$ are each followed
by layer normalization. Their outputs are the trajectory and scene
embeddings $\boldsymbol{e}^{\xi}_t,\boldsymbol{e}^{z}_t
\in\mathbb{R}^{d_z}$, respectively:
\[
\begin{aligned}
    \boldsymbol{e}^{\xi}_t
    &=\mathrm{LayerNorm}\big(\mathrm{MLP}_{\xi}(\boldsymbol{\xi}_{0:T-1})\big)_t,\\
    \boldsymbol{e}^{z}_t
    &=\mathrm{LayerNorm}\big(\mathrm{MLP}_{z}(\boldsymbol{z}_t)\big).
\end{aligned}
\]
Both embeddings are normalized before comparison.
The Cost aggregation block computes the cost
\begin{equation}\label{eq:carcost}
    J(\boldsymbol{\theta},\boldsymbol{U})
    =\sum_{t=0}^{T-1}\big\lVert\boldsymbol{e}^{\xi}_t-\boldsymbol{e}^{z}_t\big\rVert^2_2.
\end{equation}
Here, $\boldsymbol{e}^{\xi}_t-\boldsymbol{e}^{z}_t$ measures the difference
between the trajectory and scene embeddings at step $t$. 
Detailed settings are listed in Appendix~\ref{app:ad_params}.

\subsection{Training Setup}
The objective is trained by Algorithm~\ref{alg:training} with the approximated
gradient \eqref{eq:last_step_loss_gradient_expanded}, using
Adam~\citep{kingma2014adam}.
The loss in \eqref{eq:loss} is defined as
\begin{equation}\label{eq:carloss}
    \ell^{(s)}(\boldsymbol{\theta})
    =\frac{1}{T}\sum_{t=1}^{T}\big\lVert\boldsymbol{p}_t-\boldsymbol{p}^*_t\big\rVert_2,
\end{equation}
where $\boldsymbol{p}_t=\col\{p^x_t,p^y_t\}\in\mathbb{R}^{2}$ is the position
generated by the OC system and $\boldsymbol{p}^*_t$ is the ground truth. Their difference measures the position error relative to the
ground truth. This loss is the average displacement error (ADE) over
the $T$ horizon. Training uses mini-batches of $B=64$ frames, with
left-turn and right-turn frames oversampled to balance the route commands.
All settings are listed in Appendix~\ref{app:ad_params}.

\subsection{Run-time Inference and Trajectory Generation}
At each evaluated frame, the camera images $\mathcal{I}$, ego-information
vector $\mathcal{E}$, and context input vector $\mathcal{N}$ are encoded
into the scene tokens $\boldsymbol{z}$ in Fig.~\ref{fig:ad_model}.
Sampling-Based Optimization in Algorithm~\ref{alg:oc_solver} solves
\eqref{eq:optiOC} from the initial vehicle state $\boldsymbol{x}_0$.
Each candidate control sequence is rolled out through
\eqref{eq:bicycle}, and the multimodal objective \eqref{eq:carcost}
returns its cost $J$. The resulting control sequence is then rolled out through
the same model to obtain the future vehicle positions
$\boldsymbol{p}_{1:T}$. These positions are compared with the
ground truth using \eqref{eq:carloss}.

\subsection{Experiment Results}
\label{sec:ad_results}
\begin{figure}
    \centering
    \includegraphics[width=\columnwidth]{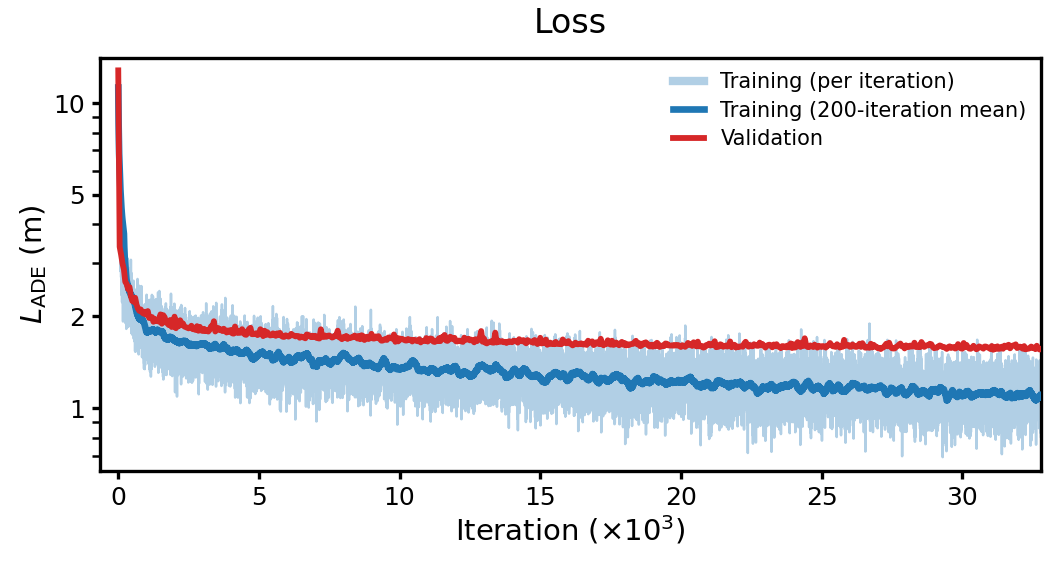}
    \caption{Training and validation loss of the autonomous driving tasks.}
    \label{fig:ad_curve}
\end{figure}

Fig.~\ref{fig:ad_curve} shows the loss over the training. The training loss (200-iteration mean) is the average of the mini-batch loss $L_{\mathcal{B}_k}$ over the most recent $200$ iterations, as in \eqref{eq:arm_trailing_mean}, using the loss \eqref{eq:carloss}.
The validation loss is computed by \eqref{eq:minibatch_loss} with the mini-batch $\mathcal{B}_k$ of $B=64$ validation frames. Both training loss and validation loss converge.

\begin{table}[t]
\centering
\begin{threeparttable}
\caption{Trajectory prediction error and constraint compliance
         for CAMEO on WOD-E2E.}
\label{tab:ad_main}
\small
\setlength{\tabcolsep}{3pt}
\renewcommand{\arraystretch}{1.15}
\begin{tabular}{ccccccc}
\toprule
\shortstack{\textbf{Training}\\\textbf{ADE (m)}}
& \multicolumn{5}{c}{\textbf{Validation ADE (m)}}
& \shortstack{\textbf{Constraint}\\\textbf{satisfaction}} \\
\cmidrule(lr){1-1}\cmidrule(lr){2-6}\cmidrule(lr){7-7}
5~s & 1~s & 2~s & 3~s & 4~s & 5~s & (\%) \\
\midrule
1.139 & 0.174 & 0.370 & 0.643 & 1.038 & 1.554
& \cellcolor{cameotint}\textcolor{cameoblue}{\textbf{100}} \\
\bottomrule
\end{tabular}
\end{threeparttable}
\end{table}

Table~\ref{tab:ad_main} reports the trajectory prediction results.
Over the full $5$~s horizon, CAMEO achieves a training ADE of
$1.139$~m and a validation ADE of $1.554$~m.
In practice, when receding-horizon planning is adopted for run-time deployment, short-horizon prediction accuracy is particularly important, rather than long-horizon prediction.
Because when the inference is running at a certain frequency (e.g., 10 Hz), only the initial portion of each planned trajectory will be executed before the next inference is ready.
CAMEO achieves a validation ADE of
$0.174$~m at $1$~s, indicating reasonable prediction for run-time deployment.

\begin{figure*}
    \centering
    \begin{minipage}{0.8\textwidth}
        \centering
        \includegraphics[
            width=\linewidth,
            trim={5bp 5bp 5bp 5bp},
            clip
        ]{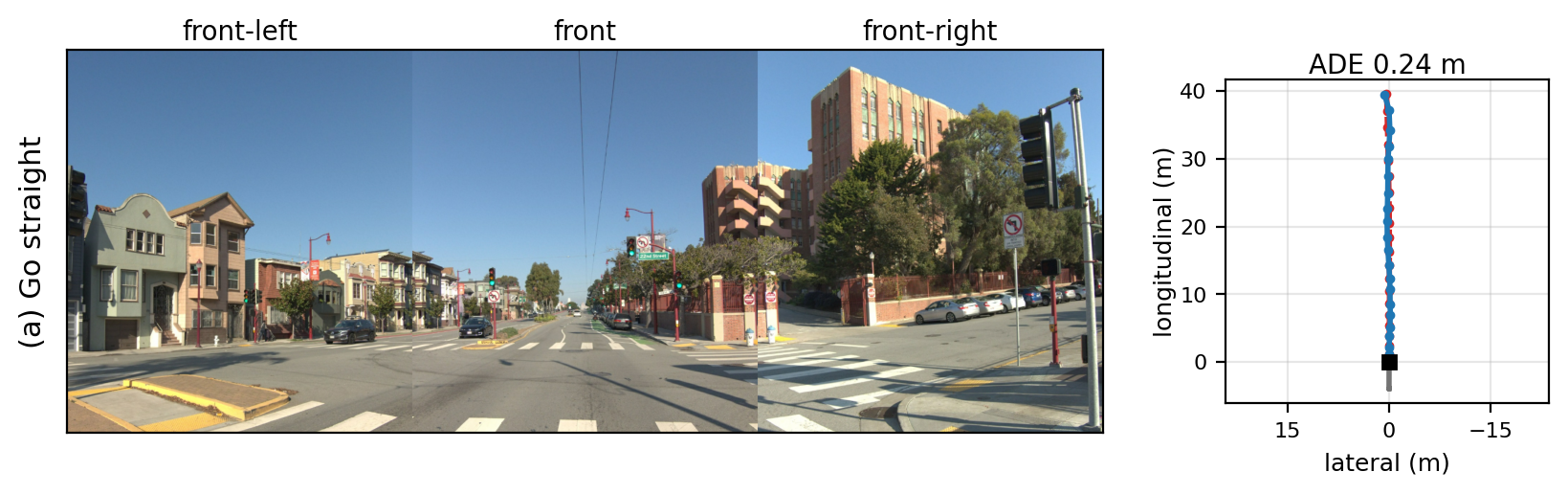}\par\vspace{1pt}
        \includegraphics[
            width=\linewidth,
            trim={5bp 5bp 5bp 5bp},
            clip
        ]{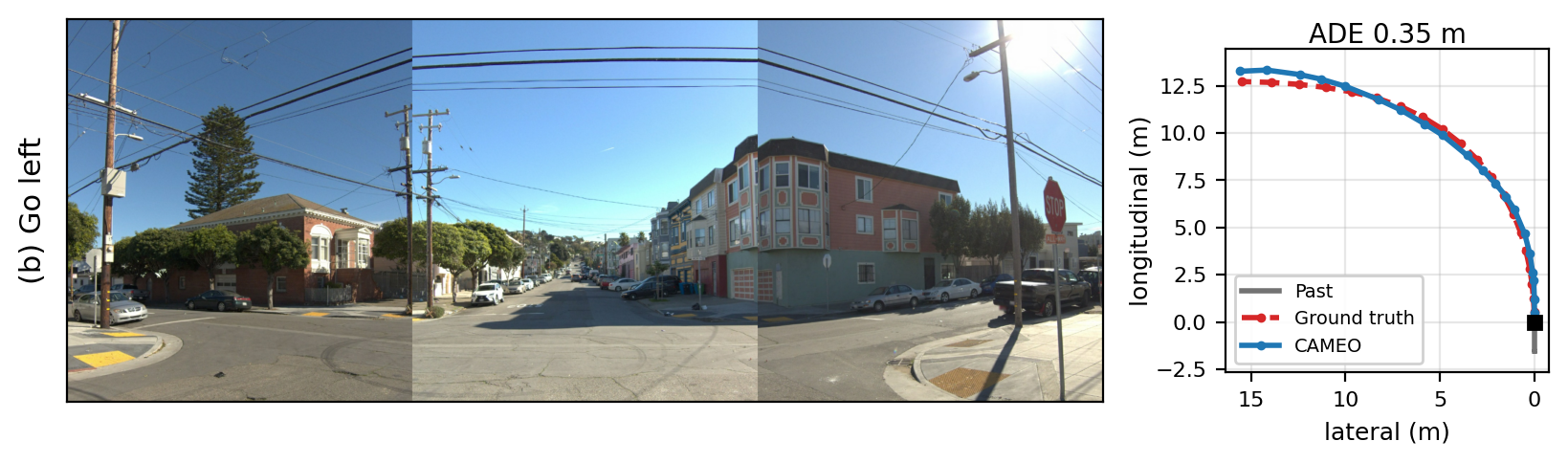}\par\vspace{1pt}
        \includegraphics[
            width=\linewidth,
            trim={5bp 5bp 5bp 5bp},
            clip
        ]{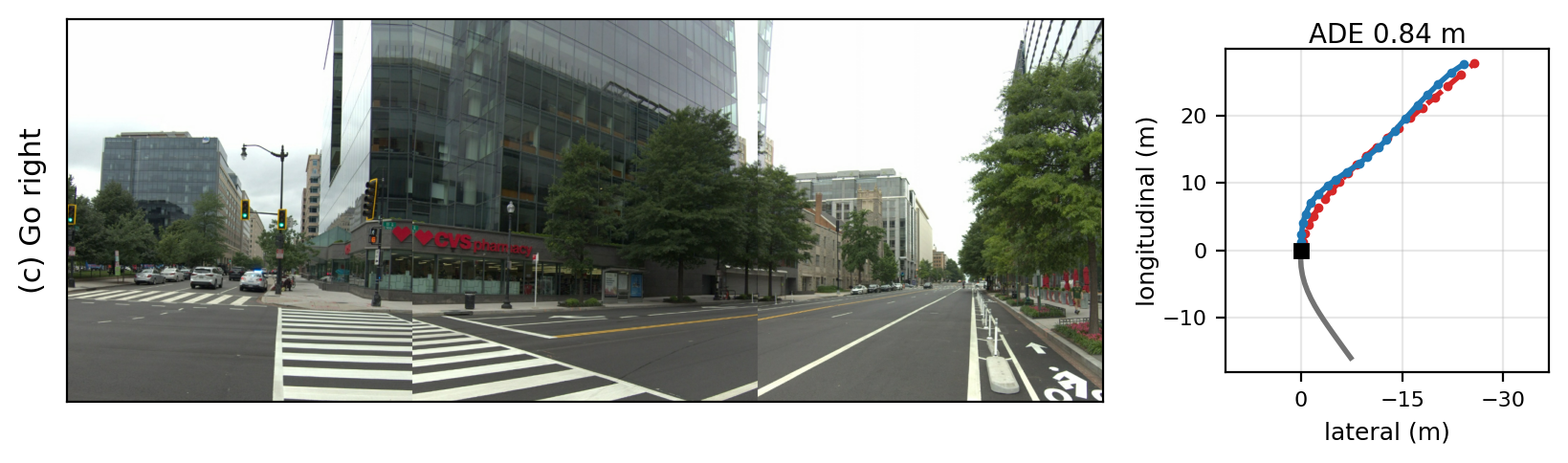}
    \end{minipage}
    \caption{Examples of CAMEO trajectories for
    (a) straight, (b) left, and (c) right route commands. Each shows camera images on the left, and the past, ground-truth, and CAMEO trajectories on the right.
    The black square represents the current position.}
    \label{fig:ad_cases}
\end{figure*}

The acceleration and steering-rate limits in \eqref{eq:car_constraints} are enforced during SBO. All CAMEO trajectories satisfy these limits in Table~\ref{tab:ad_main}. 
Fig.~\ref{fig:ad_cases} shows generated trajectories for the straight, left, and right commands.

\begin{figure}
    \centering
    \includegraphics[width=\columnwidth]{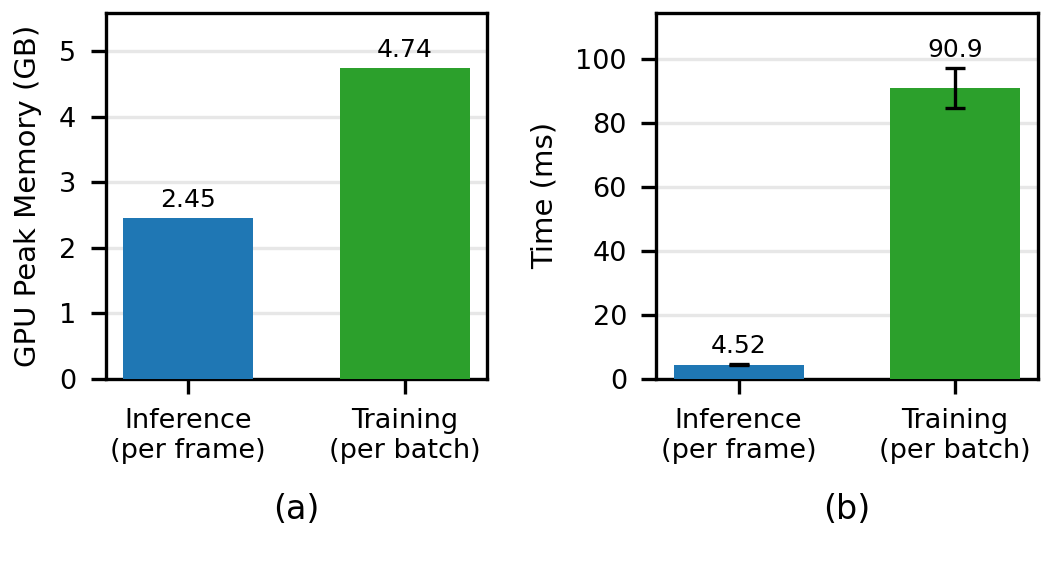}
    \caption{Peak GPU memory and computation time of one training iteration and of one inference. The error bars indicate the standard deviation.}
    \label{fig:ad_compute}
\end{figure}

The multimodal objective has $4.38$ million trainable parameters, excluding the frozen DINOv2 backbone.
Fig.~\ref{fig:ad_compute} reports its computation time and peak GPU memory. One training iteration with $B=64$ frames takes
$90.9\pm6.2$~ms. Single-frame inference takes $4.52\pm0.11$~ms,
corresponding to an inference
frequency of $221.2$~Hz. The settings are listed in Appendix~\ref{app:ad_params}.

Table~\ref{tab:ad_constraints} shows the ADE and constraint compliance of CAMEO under different constraints.
CAMEO was trained using the limits in the first column (Baseline), and the evaluation demonstrates 100\% constraint compliance.
In the second column (Tighter control limits), tighter control limits are applied to the same trained CAMEO for evaluation, which leads to 100\% constraint compliance. In the third column (Nonnegative velocity), a different constraint is applied to the previously trained model for evaluation, yielding 100\% constraint compliance.
Without retraining the model, all three cases achieve similar performance with 100\% constraint compliance. This indicates the adaptability of the proposed method to varying constraints that may appear during deployment.

\begin{figure}
    \centering
    \includegraphics[width=\columnwidth]{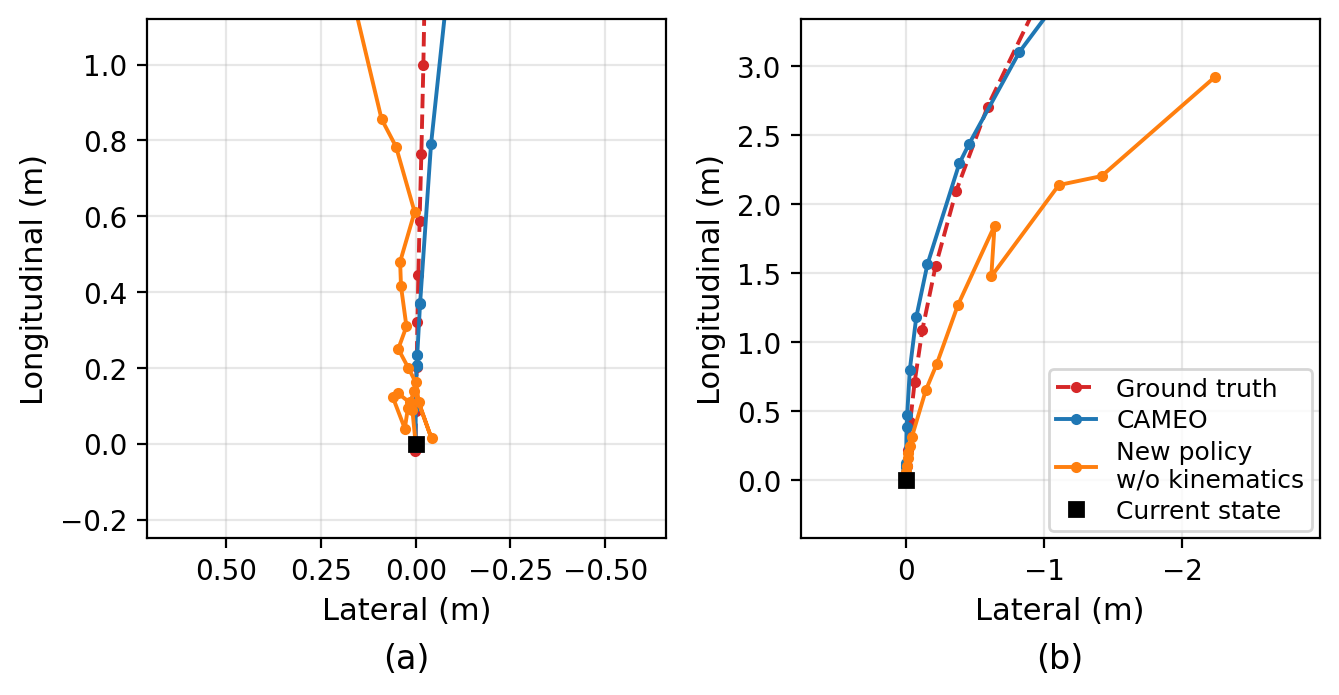}
    \caption{Comparison between the trajectories generated by CAMEO  and a new policy without kinematics constraints.}
    \label{fig:ad_kinematics}
\end{figure}

Fig.~\ref{fig:ad_kinematics} compares the trajectory generated by a new learned policy without the kinematic constraints used for CAMEO. Similarly to the existing literature on vision-language-action (VLA), the new policy adopts a trained MLP decoder to map the scene token $\boldsymbol{z}$ directly to trajectory waypoints. Thus, this decoder cannot consider kinematic constraints during waypoint generation, unlike CAMEO's trajectory rollout with kinematic constraints.

Even though the new policy reaches a similar performance of ADE compared to CAMEO. However, as shown in Fig.~\ref{fig:ad_kinematics}, the new policy generates a nonsmooth trajectory with zigzag behaviors, leading to physically infeasible trajectories to be executed at runtime.
In contrast, with a similar number of parameters, CAMEO generates smooth trajectories that are kinematically feasible.

To summarize, the driving experiments demonstrate that CAMEO can use context information (camera images,
vehicle information, and route commands) to generate trajectories that
satisfy vehicle kinematics and specified constraints. The same learned objective also accommodates
tighter acceleration and steering-rate limits and an additional
nonnegative-velocity constraint without retraining, achieving full
constraint compliance in all tested settings. Together with its
short-horizon prediction accuracy and measured inference frequency of
$221.2$~Hz, these results support CAMEO as an efficient and scalable approach to receding-horizon planning that can adapt to changing constraints.

\begin{table}
\centering
\begin{threeparttable}
\caption{CAMEO driving performance and constraint compliance under three constraint settings with the same learned objective.}
\label{tab:ad_constraints}
\small
\setlength{\tabcolsep}{3pt}
\renewcommand{\arraystretch}{1.15}
\begin{tabular}{lccc}
\toprule
\textbf{Metric}
& \textcolor{cameoblue}{\textbf{Baseline}}
& \textcolor{cameoblue}{\shortstack{\textbf{Tighter}\\\textbf{control limits}}}
& \textcolor{cameoblue}{\shortstack{\textbf{Nonnegative}\\\textbf{velocity}}} \\
\midrule
$a_{\max}$ (m/s$^2$)          & 10    & 7.5   & 10    \\
$\dot{\delta}_{\max}$ (rad/s) & 0.524 & 0.393 & 0.524 \\
$v_{\min}$ (m/s)\tnote{a}     & ---   & ---   & 0     \\
\midrule
ADE at 1~s (m)                & 0.174 & 0.213 & 0.173 \\
ADE at 5~s (m)                & 1.554 & 1.815 & 1.613 \\
\rowcolor{cameotint}
\textbf{constr. compliance (\%)}
                              & \textbf{100} & \textbf{100} & \textbf{100} \\
\bottomrule
\end{tabular}
\begin{tablenotes}[flushleft]
\footnotesize
\item[a] A dash indicates that no additional lower bound on velocity
was imposed. All settings use $a_{\min}=-a_{\max}$.
\end{tablenotes}
\end{threeparttable}
\end{table}

\section{Conclusion}

This paper presents Context-Aware Multimodal End-to-End Optimal Control (CAMEO), a framework that learns multimodal objectives from demonstrations while preserving analytical system dynamics and explicit constraints.
CAMEO contains two core components: a Sampling-Based Optimization module and a Gradient Generator. The former generates trajectories via forward rollouts and objective evaluations, avoiding repeated differentiation of the multimodal objective during online optimization. The latter enables end-to-end objective learning without costly Hessian computations or control-Hessian invertibility requirements.

Experiments on LIBERO and the Waymo Open Dataset validate CAMEO's effectiveness and efficiency across robotic manipulation and autonomous driving. In manipulation tasks, CAMEO matches the success rates of baseline policies while requiring fewer trainable parameters, lower inference latency, and reduced peak GPU memory. Furthermore, incorporating a learned contact-aware head yields closer alignment between planned and executed motion during contact-rich interactions. In autonomous driving, CAMEO achieves low short-horizon prediction error and fast inference while ensuring kinematic feasibility and constraint compliance. Finally, because analytical terms can be appended directly to the learned multimodal objective, CAMEO adapts zero-shot to new constraints without retraining.

\bibliographystyle{IEEEtran}
\bibliography{references}

@article{mayne2000constrained,
  title={Constrained model predictive control: Stability and optimality},
  author={Mayne, David Q and Rawlings, James B and Rao, Christopher V and Scokaert, Pierre OM},
  journal={Automatica},
  volume={36},
  number={6},
  pages={789--814},
  year={2000},
  publisher={Elsevier}
}

@inproceedings{tassa2014control,
  title={Control-limited differential dynamic programming},
  author={Tassa, Yuval and Mansard, Nicolas and Todorov, Emo},
  booktitle={2014 IEEE International Conference on Robotics and Automation (ICRA)},
  pages={1168--1175},
  year={2014},
  organization={IEEE}
}

@inproceedings{mellinger2011minimum,
  title={Minimum snap trajectory generation and control for quadrotors},
  author={Mellinger, Daniel and Kumar, Vijay},
  booktitle={2011 IEEE International Conference on Robotics and Automation},
  pages={2520--2525},
  year={2011},
  organization={Ieee}
}

@article{posa2014direct,
  title={A direct method for trajectory optimization of rigid bodies through contact},
  author={Posa, Michael and Cantu, Cecilia and Tedrake, Russ},
  journal={The International Journal of Robotics Research},
  volume={33},
  number={1},
  pages={69--81},
  year={2014},
  publisher={Sage Publications Sage UK: London, England}
}

@article{hewing2020learning,
  title={Learning-based model predictive control: Toward safe learning in control},
  author={Hewing, Lukas and Wabersich, Kim P and Menner, Marcel and Zeilinger, Melanie N},
  journal={Annual Review of Control, Robotics, and Autonomous Systems},
  volume={3},
  number={1},
  pages={269--296},
  year={2020},
  publisher={Annual Reviews}
}

@article{ravichandar2020recent,
  title={Recent advances in robot learning from demonstration},
  author={Ravichandar, Harish and Polydoros, Athanasios S and Chernova, Sonia and Billard, Aude},
  journal={Annual Review of Control, Robotics, and Autonomous Systems},
  volume={3},
  number={1},
  pages={297--330},
  year={2020},
  publisher={Annual Reviews}
}

@inproceedings{finn2016guided,
  title={Guided cost learning: Deep inverse optimal control via policy optimization},
  author={Finn, Chelsea and Levine, Sergey and Abbeel, Pieter},
  booktitle={International Conference on Machine Learning},
  pages={49--58},
  year={2016},
  organization={PMLR}
}

@article{black2024pi_0,
  title = {{$\pi_0$}: A Vision-Language-Action Flow Model for General Robot Control},
  author={Black, Kevin and Brown, Noah and Driess, Danny and Esmail, Adnan and Equi, Michael Robert and Finn, Chelsea and Fusai, Niccolo and Groom, Lachy and Hausman, Karol and Ichter, Brian and Jakubczak, Szymon and Jones, Tim and Ke, Liyiming and Levine, Sergey and Li-Bell, Adrian and Mothukuri, Mohith and Nair, Suraj and Pertsch, Karl and Shi, Lucy Xiaoyang and Smith, Laura and Tanner, James and Vuong, Quan and Walling, Anna and Wang, Haohuan and Zhilinsky, Ury},
  journal={arXiv preprint arXiv:2410.24164},
  year={2024}
}

@article{kim2024openvla,
  title={Openvla: An open-source vision-language-action model},
  author={Kim, Moo Jin and Pertsch, Karl and Karamcheti, Siddharth and Xiao, Ted and Balakrishna, Ashwin and Nair, Suraj and Rafailov, Rafael and Foster, Ethan and Lam, Grace and Sanketi, Pannag and others},
  journal={arXiv preprint arXiv:2406.09246},
  year={2024}
}

@article{kim2025fine,
  title={Fine-tuning vision-language-action models: Optimizing speed and success},
  author={Kim, Moo Jin and Finn, Chelsea and Liang, Percy},
  journal={arXiv preprint arXiv:2502.19645},
  year={2025}
}

@article{chi2025diffusion,
  title={Diffusion policy: Visuomotor policy learning via action diffusion},
  author={Chi, Cheng and Xu, Zhenjia and Feng, Siyuan and Cousineau, Eric and Du, Yilun and Burchfiel, Benjamin and Tedrake, Russ and Song, Shuran},
  journal={The International Journal of Robotics Research},
  volume={44},
  number={10-11},
  pages={1684--1704},
  year={2025},
  publisher={Sage Publications Sage UK: London, England}
}

@article{ye2026world,
  title={World action models are zero-shot policies},
  author={Ye, Seonghyeon and Ge, Yunhao and Zheng, Kaiyuan and Gao, Shenyuan and Yu, Sihyun and Kurian, George and Indupuru, Suneel and Tan, You Liang and Zhu, Chuning and Xiang, Jiannan and Malik, Ayaan and Lee, Kyungmin and Liang, William and Ranawaka, Nadun and Gu, Jiasheng and Xu, Yinzhen and Wang, Guanzhi and Hu, Fengyuan and Narayan, Avnish and Bjorck, Johan and Wang, Jing and Kim, Gwanghyun and Niu, Dantong and Zheng, Ruijie and Xie, Yuqi and Wu, Jimmy and Wang, Qi and Julian, Ryan and Xu, Danfei and Du, Yilun and Chebotar, Yevgen and Reed, Scott and Kautz, Jan and Zhu, Yuke and Fan, Linxi Jim and Jang, Joel},
  journal={arXiv preprint arXiv:2602.15922},
  year={2026}
}

@article{zhang2025vla,
  title={Vla-arena: An open-source framework for benchmarking vision-language-action models},
  author={Zhang, Borong and Li, Jiahao and Shen, Jiachen and Zhang, Yuhao and Cai, Yishuai and Liu, Lu and Ji, Hailu and Chen, Yuanpei and Dai, Juntao and Ji, Jiaming and others},
  journal={arXiv preprint arXiv:2512.22539},
  year={2025}
}

@article{romer2024diffusion,
  title={Diffusion predictive control with constraints},
  author={R{\"o}mer, Ralf and von Rohr, Alexander and Schoellig, Angela P},
  journal={arXiv preprint arXiv:2412.09342},
  year={2024}
}

@article{jin2020pontryagin,
  title={Pontryagin differentiable programming: An end-to-end learning and control framework},
  author={Jin, Wanxin and Wang, Zhaoran and Yang, Zhuoran and Mou, Shaoshuai},
  journal={Advances in Neural Information Processing Systems},
  volume={33},
  pages={7979--7992},
  year={2020}
}

@article{jin2021safe,
  title={Safe pontryagin differentiable programming},
  author={Jin, Wanxin and Mou, Shaoshuai and Pappas, George J},
  journal={Advances in Neural Information Processing Systems},
  volume={34},
  pages={16034--16050},
  year={2021}
}

@article{liang2024online,
  title={Online control-informed learning},
  author={Liang, Zihao and Zhou, Tianyu and Lu, Zehui and Mou, Shaoshuai},
  journal={arXiv preprint arXiv:2410.03924},
  year={2024}
}

@article{zhou2025safe,
  author={Zhou, Tianyu and Liang, Zihao and Lu, Zehui and Mou, Shaoshuai},
  journal={IEEE Control Systems Letters}, 
  title={Safe Online Control-Informed Learning}, 
  year={2025},
  volume={9},
  number={},
  pages={3083-3088},
  doi={10.1109/LCSYS.2025.3648637}}

@inproceedings{pan2024mbd,
  author = {Pan, C. and Yi, Z. and Shi, G. and Qu, G.},
  title = {Model-Based Diffusion for Trajectory Optimization},
  booktitle = {Advances in Neural Information Processing Systems},
  volume = {37},
  pages = {57914--57943},
  year = {2024}
}

@inproceedings{liu2023libero,
  author = {Liu, B. and Zhu, Y. and Gao, C. and Feng, Y. and Liu, Q. and Zhu, Y. and Stone, P.},
  title = {{LIBERO}: Benchmarking Knowledge Transfer for Lifelong Robot Learning},
  booktitle = {Advances in Neural Information Processing Systems, Datasets and Benchmarks Track},
  volume = {36},
  pages = {44776--44791},
  year = {2023}
}

@book{spong2020robot,
  title={Robot modeling and control},
  author={Spong, Mark W and Hutchinson, Seth and Vidyasagar, Mathukumalli},
  volume={2},
  year={2020},
  publisher={Wiley New York}
}

@article{
oquab2024dinov2,
title={{DINO}v2: Learning Robust Visual Features without Supervision},
author={Maxime Oquab and Timoth{\'e}e Darcet and Th{\'e}o Moutakanni and Huy V. Vo and Marc Szafraniec and Vasil Khalidov and Pierre Fernandez and Daniel HAZIZA and Francisco Massa and Alaaeldin El-Nouby and Mido Assran and Nicolas Ballas and Wojciech Galuba and Russell Howes and Po-Yao Huang and Shang-Wen Li and Ishan Misra and Michael Rabbat and Vasu Sharma and Gabriel Synnaeve and Hu Xu and Herve Jegou and Julien Mairal and Patrick Labatut and Armand Joulin and Piotr Bojanowski},
journal={Transactions on Machine Learning Research},
issn={2835-8856},
year={2024}
}

@article{black2025pi05,
  title   = {$\pi_{0.5}$: a Vision-Language-Action Model with Open-World Generalization},
  author  = {{Physical Intelligence} and Black, Kevin and Brown, Noah and others},
  journal = {arXiv preprint arXiv:2504.16054},
  year    = {2025}
}

@article{beyer2024paligemma,
  title={Paligemma: A versatile 3b vlm for transfer},
  author={Beyer, Lucas and Steiner, Andreas and Pinto, Andr{\'e} Susano and Kolesnikov, Alexander and Wang, Xiao and Salz, Daniel and Neumann, Maxim and Alabdulmohsin, Ibrahim and Tschannen, Michael and Bugliarello, Emanuele and others},
  journal={arXiv preprint arXiv:2407.07726},
  year={2024}
}

@article{zhu2020robosuite,
  title={robosuite: A modular simulation framework and benchmark for robot learning},
  author={Zhu, Yuke and Wong, Josiah and Mandlekar, Ajay and Mart{\'\i}n-Mart{\'\i}n, Roberto and Joshi, Abhishek and Lin, Kevin and Maddukuri, Abhiram and Nasiriany, Soroush and Zhu, Yifeng},
  journal={arXiv preprint arXiv:2009.12293},
  year={2020}
}

@inproceedings{todorov2012mujoco,
  title={Mujoco: A physics engine for model-based control},
  author={Todorov, Emanuel and Erez, Tom and Tassa, Yuval},
  booktitle={2012 IEEE/RSJ International Conference on Intelligent Robots and Systems},
  pages={5026--5033},
  year={2012},
  organization={IEEE}
}

@inproceedings{
loshchilov2018decoupled,
title={Decoupled Weight Decay Regularization},
author={Ilya Loshchilov and Frank Hutter},
booktitle={International Conference on Learning Representations},
year={2019},
}

@inproceedings{xue2025full,
  title={Full-order sampling-based mpc for torque-level locomotion control via diffusion-style annealing},
  author={Xue, Haoru and Pan, Chaoyi and Yi, Zeji and Qu, Guannan and Shi, Guanya},
  booktitle={2025 IEEE International Conference on Robotics and Automation (ICRA)},
  pages={4974--4981},
  year={2025},
  organization={IEEE}
}

@article{vaswani2017attention,
  title={Attention is all you need},
  author={Vaswani, Ashish and Shazeer, Noam and Parmar, Niki and Uszkoreit, Jakob and Jones, Llion and Gomez, Aidan N and Kaiser, {\L}ukasz and Polosukhin, Illia},
  journal={Advances in Neural Information Processing Systems},
  volume={30},
  year={2017}
}

@article{kingma2014adam,
  title={Adam: A method for stochastic optimization},
  author={Kingma, Diederik P and Ba, Jimmy},
  journal={arXiv preprint arXiv:1412.6980},
  year={2014}
}

@InProceedings{xu2026wod,
    author    = {Xu, Runsheng and Lin, Hubert and Jeon, Wonseok and Feng, Hao and Zou, Yuliang and Sun, Liting and Gorman, John and Tolstaya, Kate and Tang, Sarah and White, Brandyn and Sapp, Ben and Tan, Mingxing and Hwang, Jyh-Jing and Anguelov, Dragomir},
    title     = {WOD-E2E: Waymo Open Dataset for End-to-End Driving in Challenging Long-tail Scenarios},
    booktitle = {Proceedings of the IEEE/CVF Conference on Computer Vision and Pattern Recognition (CVPR)},
    month     = {June},
    year      = {2026},
    pages     = {3709-3718}
}

@article{wachter2006implementation,
  title={On the implementation of an interior-point filter line-search algorithm for large-scale nonlinear programming},
  author={W{\"a}chter, Andreas and Biegler, Lorenz T},
  journal={Mathematical Programming},
  volume={106},
  number={1},
  pages={25--57},
  year={2006},
  publisher={Springer}
}

@misc{franka_fci,
  author = {{Franka Robotics GmbH}},
  title  = {Control Interface Specification and Robot Limits, {Franka} Control Interface documentation},
  url = {https://frankarobotics.github.io/docs/robot_specifications.html#limits-for-franka-emika-robot-fer},
  year = {2026},
  note   = {Accessed: Oct. 22, 2026}
}

\appendix
\let\section\subsection
\label{app:sbo}
\section{Noise Schedule}
\label{app:noise_schedule}

The coefficients $\alpha_i$ and $\bar{\alpha}_i$ determine the
sampling-noise schedule in \eqref{eq:unclipped_u_sample}.
We use a prescribed coefficient $0<\kappa<1$, with
$\bar{\alpha}_0=1$ and
$\alpha_i=\bar{\alpha}_i/\bar{\alpha}_{i-1}$:
\begin{equation}
\label{eq:app_schedule}
\begin{aligned}
&\alpha_1=(1-\kappa)^2,\ \ 
\alpha_i=1-\kappa,\ \  i=2,\ldots,N_d-1,\\
&\bar{\alpha}_i=(1-\kappa)^{i+1},
\ \  i=1,\ldots,N_d-1.
\end{aligned}
\end{equation}
The additive Gaussian perturbation in
\eqref{eq:unclipped_u_sample} has scale $1-\bar{\alpha}_i$.
As the optimization proceeds from $i=N_d-1$ to $i=1$,
this scale decreases, allowing larger perturbations initially
and smaller refinements near the final step.
At a given step $i$, a larger $\kappa$ produces larger
perturbations. The values of $\kappa$ and $N_d$ are specified
in the corresponding experiment setups in this appendix.

\section{Derivation of Remark~\ref{remark:exact_grad}}
\label{app:remark2}

This section derives  \eqref{eq:dFdtheta} and \eqref{eq:dFdU} in Remark~\ref{remark:exact_grad}, respectively.
The following derivations hold the initial state, multimodal inputs, dynamics, sampled noise, control bounds, noise schedule, and temperature $\lambda$ fixed.

\paragraph{Parameter gradient \eqref{eq:dFdtheta}}
For the partial derivative with respect to
$\boldsymbol{\theta}$, the current control sequence
$\boldsymbol{U}^{(i)}(\boldsymbol{\theta})$ is also held fixed. The sampled
controls and their dynamics rollouts are therefore fixed, while the
objective values and their weights depend on $\boldsymbol{\theta}$.
Substituting \eqref{eq:sbo_score} into \eqref{eq:sbo_score_ascent} gives
$\boldsymbol{U}^{(i-1)}=\sqrt{\bar{\alpha}_i/\alpha_i}\,
\bar{\boldsymbol{U}}^{(i)}$. Differentiating this weighted update gives
\begin{equation}
\label{eq:app_dFdtheta_start}
\frac{\partial\boldsymbol{U}^{(i-1)}(\boldsymbol{\theta})}
{\partial\boldsymbol{\theta}}
=
\sqrt{\frac{\bar{\alpha}_i}{\alpha_i}}
\sum_{j=1}^{N_s}
\tilde{\boldsymbol{U}}_j^{(i)}(\boldsymbol{\theta})
\frac{\partial w_j^{(i)}(\boldsymbol{\theta})}
{\partial\boldsymbol{\theta}}.
\end{equation}
The normalized exponential weights in \eqref{eq:weights} satisfy
\begin{equation}
\label{eq:weight_cost_gradient}
\frac{\partial w_j^{(i)}(\boldsymbol{\theta})}
{\partial J_r^{(i)}(\boldsymbol{\theta})}
=
-\frac{w_j^{(i)}(\boldsymbol{\theta})}{\lambda}
\bigl(\delta_{j,r}-w_r^{(i)}(\boldsymbol{\theta})\bigr),
\end{equation}
where $\delta_{j,r}$ is the Kronecker delta. Applying the chain rule over
the sample costs yields
\begin{equation}
\label{eq:app_softmax_derivative_theta}
\begin{aligned}
&\frac{\partial w_j^{(i)}(\boldsymbol{\theta})}
{\partial\boldsymbol{\theta}}
=
\sum_{r=1}^{N_s}
\frac{\partial w_j^{(i)}(\boldsymbol{\theta})}
{\partial J_r^{(i)}(\boldsymbol{\theta})}
\frac{\partial J_r^{(i)}(\boldsymbol{\theta})}
{\partial\boldsymbol{\theta}}\\
&=
-\frac{w_j^{(i)}(\boldsymbol{\theta})}{\lambda}
\left(
\frac{\partial J_j^{(i)}(\boldsymbol{\theta})}
{\partial\boldsymbol{\theta}}
-
\sum_{r=1}^{N_s}
w_r^{(i)}(\boldsymbol{\theta})
\frac{\partial J_r^{(i)}(\boldsymbol{\theta})}
{\partial\boldsymbol{\theta}}
\right).
\end{aligned}
\end{equation}
Substituting \eqref{eq:app_softmax_derivative_theta} into
\eqref{eq:app_dFdtheta_start} gives
\begin{equation*}
\begin{aligned}
&\frac{\partial\boldsymbol{U}^{(i-1)}(\boldsymbol{\theta})}
{\partial\boldsymbol{\theta}}\\
&=
-\frac{1}{\lambda}
\sqrt{\frac{\bar{\alpha}_i}{\alpha_i}}
\sum_{j=1}^{N_s}
w_j^{(i)}(\boldsymbol{\theta})
\tilde{\boldsymbol{U}}_j^{(i)}(\boldsymbol{\theta})
\frac{\partial J_j^{(i)}(\boldsymbol{\theta})}
{\partial\boldsymbol{\theta}}\\
&\quad+
\frac{1}{\lambda}
\sqrt{\frac{\bar{\alpha}_i}{\alpha_i}}
\bar{\boldsymbol{U}}^{(i)}(\boldsymbol{\theta})
\sum_{r=1}^{N_s}
w_r^{(i)}(\boldsymbol{\theta})
\frac{\partial J_r^{(i)}(\boldsymbol{\theta})}
{\partial\boldsymbol{\theta}}.
\end{aligned}
\end{equation*}
Renaming the summation index in the second term and collecting terms gives
\begingroup
\predisplaypenalty=0
\begin{equation}
\label{eq:app_parameter_gradient}
\begin{aligned}
&\frac{\partial\boldsymbol{U}^{(i-1)}(\boldsymbol{\theta})}
{\partial\boldsymbol{\theta}}=
-\frac{1}{\lambda}
\sqrt{\frac{\bar{\alpha}_i}{\alpha_i}} \cdot \\
&
\sum_{j=1}^{N_s}
w_j^{(i)}(\boldsymbol{\theta})
\bigl(
\tilde{\boldsymbol{U}}_j^{(i)}(\boldsymbol{\theta})
-
\bar{\boldsymbol{U}}^{(i)}(\boldsymbol{\theta})
\bigr)
\frac{\partial J_j^{(i)}(\boldsymbol{\theta})}
{\partial\boldsymbol{\theta}},
\end{aligned}
\end{equation}
\endgroup
which is \eqref{eq:dFdtheta}. Here,
$\frac{\partial J_j^{(i)}(\boldsymbol{\theta})}
{\partial\boldsymbol{\theta}}$
differentiates all trainable components of the objective with the sampled
trajectory held fixed.

\paragraph{Control gradient \eqref{eq:dFdU}}
For the partial derivative with respect to
$\boldsymbol{U}^{(i)}(\boldsymbol{\theta})$, the objective parameters are
held fixed. Varying the current control sequence
$\boldsymbol{U}^{(i)}(\boldsymbol{\theta})$ changes both the sampled
controls and their weights. Applying the product rule to the weighted
form of \eqref{eq:sbo_score_ascent} gives
\begin{equation}
\label{eq:app_dFdU_start}
\begin{aligned}
\frac{\partial\boldsymbol{U}^{(i-1)}(\boldsymbol{\theta})}
{\partial\boldsymbol{U}^{(i)}(\boldsymbol{\theta})}
={}&
\sqrt{\frac{\bar{\alpha}_i}{\alpha_i}}
\sum_{j=1}^{N_s}
w_j^{(i)}(\boldsymbol{\theta})
\frac{\partial\tilde{\boldsymbol{U}}_j^{(i)}(\boldsymbol{\theta})}
{\partial\boldsymbol{U}^{(i)}(\boldsymbol{\theta})}\\
&+
\sqrt{\frac{\bar{\alpha}_i}{\alpha_i}}
\sum_{j=1}^{N_s}
\tilde{\boldsymbol{U}}_j^{(i)}(\boldsymbol{\theta})
\frac{\partial w_j^{(i)}(\boldsymbol{\theta})}
{\partial\boldsymbol{U}^{(i)}(\boldsymbol{\theta})}.
\end{aligned}
\end{equation}
The objective depends on the current control sequence through the sampled
controls and their corresponding dynamics rollouts. Hence,
\begin{equation}
\label{eq:app_cost_U_derivative}
\frac{\partial J_j^{(i)}(\boldsymbol{\theta})}
{\partial\boldsymbol{U}^{(i)}(\boldsymbol{\theta})}
=
\frac{\partial J_j^{(i)}(\boldsymbol{\theta})}
{\partial\tilde{\boldsymbol{U}}_j^{(i)}(\boldsymbol{\theta})}
\frac{\partial\tilde{\boldsymbol{U}}_j^{(i)}(\boldsymbol{\theta})}
{\partial\boldsymbol{U}^{(i)}(\boldsymbol{\theta})}.
\end{equation}
Here, the derivative with respect to
$\tilde{\boldsymbol{U}}_j^{(i)}(\boldsymbol{\theta})$ includes the change
in the rollout states as well as any direct dependence of the objective
on the controls. The sampled-control derivative
$\frac{\partial\tilde{\boldsymbol{U}}_j^{(i)}(\boldsymbol{\theta})}
{\partial\boldsymbol{U}^{(i)}(\boldsymbol{\theta})}$
is obtained directly from \eqref{eq:small_u_sample}.
With the sampled noise fixed, differentiating the unclipped control in
\eqref{eq:unclipped_u_sample} gives
$\boldsymbol{I}_m/\sqrt{\bar{\alpha}_i}$ at each time step.
Clipping acts independently on every control component and time step,
so the stacked derivative is diagonal. Its entries are
$1/\sqrt{\bar{\alpha}_i}$ when the corresponding unclipped control
lies strictly inside its bounds, and zero when it lies outside.
At a clipping boundary, the ordinary derivative does not exist;
we use a backward value of $1$ for the clipping operation, giving
$1/\sqrt{\bar{\alpha}_i}$ for the corresponding diagonal entry.
Using \eqref{eq:weight_cost_gradient} and
\eqref{eq:app_cost_U_derivative}, the weight derivative becomes
\begin{equation}
\label{eq:app_weight_U_derivative}
\begin{aligned}
\frac{\partial w_j^{(i)}(\boldsymbol{\theta})}
{\partial\boldsymbol{U}^{(i)}(\boldsymbol{\theta})}
={}&
-\frac{w_j^{(i)}(\boldsymbol{\theta})}{\lambda}
\Biggl(
\frac{\partial J_j^{(i)}(\boldsymbol{\theta})}
{\partial\tilde{\boldsymbol{U}}_j^{(i)}(\boldsymbol{\theta})}
\frac{\partial\tilde{\boldsymbol{U}}_j^{(i)}(\boldsymbol{\theta})}
{\partial\boldsymbol{U}^{(i)}(\boldsymbol{\theta})}\\
&-
\sum_{r=1}^{N_s}
w_r^{(i)}(\boldsymbol{\theta})
\frac{\partial J_r^{(i)}(\boldsymbol{\theta})}
{\partial\tilde{\boldsymbol{U}}_r^{(i)}(\boldsymbol{\theta})}
\frac{\partial\tilde{\boldsymbol{U}}_r^{(i)}(\boldsymbol{\theta})}
{\partial\boldsymbol{U}^{(i)}(\boldsymbol{\theta})}
\Biggr).
\end{aligned}
\end{equation}
Inserting this expression into \eqref{eq:app_dFdU_start} and collecting
the weight-derivative terms using \eqref{eq:mean} gives
\begin{equation}
\label{eq:app_control_gradient}
\begin{aligned}
&\frac{\partial\boldsymbol{U}^{(i-1)}(\boldsymbol{\theta})}
{\partial\boldsymbol{U}^{(i)}(\boldsymbol{\theta})}
=\sqrt{\frac{\bar{\alpha}_i}{\alpha_i}}
\sum_{j=1}^{N_s}
w_j^{(i)}(\boldsymbol{\theta})
\frac{\partial\tilde{\boldsymbol{U}}_j^{(i)}(\boldsymbol{\theta})}
{\partial\boldsymbol{U}^{(i)}(\boldsymbol{\theta})}\\
&-
\frac{1}{\lambda}
\sqrt{\frac{\bar{\alpha}_i}{\alpha_i}}
\sum_{j=1}^{N_s}
w_j^{(i)}(\boldsymbol{\theta})
\bigl(
\tilde{\boldsymbol{U}}_j^{(i)}(\boldsymbol{\theta})
-
\bar{\boldsymbol{U}}^{(i)}(\boldsymbol{\theta})
\bigr)\\
&\times
\frac{\partial J_j^{(i)}(\boldsymbol{\theta})}
{\partial\tilde{\boldsymbol{U}}_j^{(i)}(\boldsymbol{\theta})}
\frac{\partial\tilde{\boldsymbol{U}}_j^{(i)}(\boldsymbol{\theta})}
{\partial\boldsymbol{U}^{(i)}(\boldsymbol{\theta})},
\end{aligned}
\end{equation}
which is \eqref{eq:dFdU}.

\section{Approximated Gradient in
\eqref{eq:last_step_loss_gradient_expanded}}
\label{app:final_step}

This section derives the approximated gradient $\widehat{\frac{d\ell(\boldsymbol{\theta)}}{d\boldsymbol{\theta}}}$ in \eqref{eq:last_step_loss_gradient_expanded}.
At the final optimization step, $\bar{\alpha}_1=\alpha_1$, so
\eqref{eq:sbo_score_ascent} reduces to
\begin{equation}
\boldsymbol{U}^{(0)}(\boldsymbol{\theta})
=\bar{\boldsymbol{U}}^{(1)}(\boldsymbol{\theta})
=\sum_{j=1}^{N_s}w_j^{(1)}(\boldsymbol{\theta})
 \tilde{\boldsymbol{U}}_j^{(1)}(\boldsymbol{\theta}).
\end{equation}
The exact gradient recursion \eqref{eq:G_recursion} at this step is
\begin{equation}
\label{eq:app_final_total_gradient}
\begin{aligned}
\frac{d\boldsymbol{U}^{(0)}(\boldsymbol{\theta})}
 {d\boldsymbol{\theta}}
=\frac{\partial\boldsymbol{U}^{(0)}(\boldsymbol{\theta})}
 {\partial\boldsymbol{\theta}}+\frac{\partial\boldsymbol{U}^{(0)}(\boldsymbol{\theta})}
 {\partial\boldsymbol{U}^{(1)}(\boldsymbol{\theta})}
 \frac{d\boldsymbol{U}^{(1)}(\boldsymbol{\theta})}
 {d\boldsymbol{\theta}}.
\end{aligned}
\end{equation}
The approximated gradient omits the second term. It holds
$\boldsymbol{U}^{(1)}(\boldsymbol{\theta})$ and the final sampled candidates
fixed when differentiating with respect to the objective parameters.
The final output $\boldsymbol{U}^{(0)}(\boldsymbol{\theta})$ still depends on
$\boldsymbol{\theta}$ through the candidate weights. Setting $i=1$ in
\eqref{eq:dFdtheta} gives
\begin{equation}
\label{eq:sens_std}
\begin{aligned}
\frac{\partial\boldsymbol{U}^{(0)}(\boldsymbol{\theta})}
 {\partial\boldsymbol{\theta}}=-\frac{1}{\lambda}\sum_{j=1}^{N_s}w_j^{(1)}(\boldsymbol{\theta})
 \bigl(\tilde{\boldsymbol{U}}_j^{(1)}(\boldsymbol{\theta})
       -\boldsymbol{U}^{(0)}(\boldsymbol{\theta})\bigr)
 \frac{\partial J_j^{(1)}(\boldsymbol{\theta})}
 {\partial\boldsymbol{\theta}}.
\end{aligned}
\end{equation}
Using this partial gradient in the loss chain rule defines the
approximated gradient:
\begin{equation}
\label{eq:app_final_loss_gradient}
\begin{aligned}
&\widehat{\frac{d\ell(\boldsymbol{\theta)}}{d\boldsymbol{\theta}}}
=-\frac{1}{\lambda}
 \frac{\partial \ell(\boldsymbol{\theta})}{\partial\boldsymbol{\xi}(\boldsymbol{\theta})}
 \frac{\partial\boldsymbol{\xi}(\boldsymbol{\theta})}
 {\partial\boldsymbol{U}^{(0)}(\boldsymbol{\theta})} \cdot \\
&\ \sum_{j=1}^{N_s}w_j^{(1)}(\boldsymbol{\theta})
 \bigl(\tilde{\boldsymbol{U}}_j^{(1)}(\boldsymbol{\theta})
       -\boldsymbol{U}^{(0)}(\boldsymbol{\theta})\bigr)
 \frac{\partial J_j^{(1)}(\boldsymbol{\theta})}
 {\partial\boldsymbol{\theta}},
\end{aligned}
\end{equation}
which is \eqref{eq:last_step_loss_gradient_expanded}. Its difference from the
exact gradient is the omitted gradient propagated through
$\boldsymbol{U}^{(1)}(\boldsymbol{\theta})$ in
\eqref{eq:app_final_total_gradient}. The loss derivative and the final
rollout derivative are retained. In particular, \eqref{eq:sens_std} is the
partial derivative of $\boldsymbol{U}^{(0)}$, with
$\boldsymbol{U}^{(1)}$ held fixed.

\section{Gradient Comparison Setup}
\label{app:grad_check}
The tests use the manipulation setup in Appendix~\ref{app:arm_params} with $N_s=1{,}024$ and $\kappa=2.5\times10^{-4}$.
The parameters are trained for $1{,}000$ iterations by
\eqref{eq:gradient_descent} with the exact gradient and
$\eta_k=3.16\times10^{-3}$.  $64$ frames are used for each mini-batch.
The Gradient Generator in Algorithm~\ref{alg:gradient_generator} is computed on an RTX 5090 GPU.

\section{Manipulation Settings}
\label{app:arm_params}

Table~\ref{tab:arm_params} lists the settings of the manipulation
application in Section~\ref{sec:app_manip}.
The training by Algorithm~\ref{alg:training} runs for $40{,}000$ iterations and saves $\boldsymbol{\theta}_k$ every $100$ iterations. The $101$ checkpoints from iteration $30{,}000$ to $40{,}000$ are averaged to obtain the final checkpoint.
The optimization in Algorithm~\ref{alg:oc_solver} either starts from zero (cold start) or uses the previous solution, shifted by $t_e$, as a warm start. A cold start uses the full optimization steps, while a warm start uses fewer optimization steps.

\section{Autonomous Driving Setup}
\label{app:ad_params}
Table~\ref{tab:ad_params} lists the settings of the driving application in
Section~\ref{sec:app_driving}.

\begin{table*}
\centering
\begin{threeparttable}
\caption{Manipulation Experiment Setup}
\label{tab:arm_params}
\footnotesize
\setlength{\tabcolsep}{4pt}
\renewcommand{\arraystretch}{1.08}
\begin{tabular}{@{}p{0.19\textwidth}p{0.42\textwidth}p{0.34\textwidth}@{}}
\toprule
\textbf{Component} & \textbf{Setting} & \textbf{Value} \\
\midrule

Kinematic model
& Planning horizon $T$, control interval $\Delta t$
& $16$ steps, $0.05$~s \\
& Joint-velocity limit $\dot{\boldsymbol{q}}_{\max}$
& $0.75\cdot\boldsymbol{1}_7$~rad/s \\
& Maximum gripper width $b_{\max}$, gripper motion gain $c_b$
& $0.08$~m, $7.64\times10^{-4}$~m \\
& Offset from link~7 to the grasp point
& $0.2035$~m \\
\midrule

Objective network
& Token projection width $d_p$, scene encoder width $d$
& $d_p=d=512$ \\
\midrule

Objective and loss
& Translation normalization gains $\boldsymbol{c}_p$
& $\col\{10.6,13.1,12.0\}$~mm \\
& Rotation normalization gains $\boldsymbol{c}_r$
& $\col\{0.109,0.05,0.05\}$~rad \\
& Motion-target scale $c_\zeta$
& $1.1$ \\
& Cost weights $(\omega_\zeta,\omega_a,\omega_e)$
& $(5.0,\,0.72,\,340.3)$ \\
& Joint-angle error weight $\nu_q$ in the training loss
& $2.58$ \\
\midrule

Sampling-Based Optimization
& Candidates per step $N_s$, optimization steps $N_d$
& $1{,}024$, $160$ \\
& Optimization steps with a warm start
& $80$ \\
& Cost-weighting temperature $\lambda$, noise-schedule coefficient $\kappa$
& $0.5$, $1.25\times10^{-3}$ \\
\midrule

Objective training
& Learning rate $\eta_k$, weight decay & $10^{-4}$, $10^{-3}$ \\
& Training time and GPU
& $5.6$~h, one RTX~5090 \\
\midrule

Joint-velocity controller\tnote{a}
& Proportional gain $\boldsymbol{K}_{\mathrm{P},t}$ away from contact
& $(480,\,72)$~N$\cdot$m$\cdot$s/rad \\
& Proportional gain $\boldsymbol{K}_{\mathrm{P},t}$ near contact
& $(1600,\,240)$~N$\cdot$m$\cdot$s/rad \\
& Integral gain $\boldsymbol{K}_{\mathrm{I}}$
& $(1200,\,180)$~N$\cdot$m/rad \\
& Derivative gain $\boldsymbol{K}_{\mathrm{D}}$
& $(9.6\times10^{-4},\,1.44\times10^{-4})$~N$\cdot$m$\cdot$s$^2$/rad \\
\midrule

Contact-aware head
& Training-target scale $\beta$, execution correction gain $\gamma$
& $0.2$, $2$ \\
& Learning rate, weight decay
& $3\times10^{-4}$, $10^{-4}$ \\
& Training time and GPU
& $30$~min, one RTX~5090 \\
\midrule

End-effector motion limits
& Maximum linear and angular velocities
& $1.7$~m/s, $2.5$~rad/s \\
& Maximum linear and angular accelerations
& $13$~m/s$^2$, $25$~rad/s$^2$ \\
\midrule

Obstacle avoidance
& Distance margin $d_{\mathrm m}$ in \eqref{eq:arm_obs}
& $3$~cm \\
& Obstacle penalty smoothness $\rho$
& Half the standard deviation of $d_{j,t}^{(i)}$ across all candidates
  and time steps at optimization step $i$ \\
\bottomrule
\end{tabular}
\begin{tablenotes}[flushleft]\footnotesize
\item[a] In each pair of controller gains, the first value applies to
joints~1--5 and the second to joints~6--7.
\end{tablenotes}
\end{threeparttable}
\end{table*}

\begin{table*}
\centering
\caption{Autonomous Driving Setup}
\label{tab:ad_params}
\footnotesize
\setlength{\tabcolsep}{4pt}
\renewcommand{\arraystretch}{1.08}
\begin{tabular}{@{}p{0.19\textwidth}p{0.42\textwidth}p{0.34\textwidth}@{}}
\toprule
\textbf{Component} & \textbf{Setting} & \textbf{Value} \\
\midrule

Kinematic model
& Planning horizon $T$, control interval $\Delta t$
& $20$ steps, $0.25$~s \\
& Wheelbase $b$
& $2.8$~m \\
& Acceleration limits $(a_{\min},a_{\max})$
& $(-10,\,10)$~m/s$^2$ \\
& Maximum steering rate $\dot{\delta}_{\max}$
& $0.524$~rad/s \\
\midrule

Objective network
& Token widths $d_{\mathcal I},d_{\mathcal E},d_{\mathcal N},
  d_{\mathrm{scene}}$
& $256$ each \\
& Trajectory and scene embedding width $d_z$
& $64$ \\
\midrule

Sampling-Based Optimization
& Candidates per step $N_s$, optimization steps $N_d$
& $1{,}024$, $40$ \\
& Cost-weighting temperature $\lambda$, noise-schedule coefficient $\kappa$
& $0.5$, $0.025$ \\
\midrule

Objective training
& Learning rate $\eta$, weight decay
& $10^{-5}$, $10^{-3}$ \\
& Training time and GPU
& $0.83$~h, one RTX~5090 \\
\bottomrule
\end{tabular}
\end{table*}

\end{document}